\documentclass{article}
\PassOptionsToPackage{numbers,sort&compress}{natbib}
\usepackage[main,final]{neurips_2026}
\usepackage[T1]{fontenc}
\makeatletter
\renewcommand{\section}{%
  \@startsection{section}{1}{\z@}%
    {-2.0ex \@plus -0.5ex \@minus -0.2ex}%
    { 1.5ex \@plus  0.3ex \@minus  0.2ex}%
    {\large\bfseries\raggedright}}
\renewcommand{\subsection}{%
  \@startsection{subsection}{2}{\z@}%
    {-1.8ex \@plus -0.5ex \@minus -0.2ex}%
    { 0.8ex \@plus  0.2ex}%
    {\normalsize\bfseries\raggedright}}
\renewcommand{\subsubsection}{%
  \@startsection{subsubsection}{3}{\z@}%
    {-1.5ex \@plus -0.5ex \@minus -0.2ex}%
    { 0.5ex \@plus  0.2ex}%
    {\normalsize\bfseries\raggedright}}
\renewcommand{\paragraph}{%
  \@startsection{paragraph}{4}{\z@}%
    {1.5ex \@plus 0.5ex \@minus 0.2ex}%
    {-1em}%
    {\normalsize\bfseries}}
\renewcommand{\subparagraph}{%
  \@startsection{subparagraph}{5}{\z@}%
    {1.5ex \@plus 0.5ex \@minus 0.2ex}%
    {-1em}%
    {\normalsize\bfseries}}
\makeatother
\usepackage{amsmath,amssymb,amsthm}
\usepackage{dsfont}
\usepackage{graphicx}
\usepackage{hyperref}
\usepackage{natbib}
\usepackage{booktabs}
\usepackage{xcolor}

\graphicspath{{./}{../}}

\newcommand{\vx}{\boldsymbol{x}}
\newcommand{\vy}{\boldsymbol{y}}
\newcommand{\vh}{\boldsymbol{h}}
\newcommand{\vz}{\boldsymbol{z}}
\newcommand{\vb}{\boldsymbol{b}}
\newcommand{\vu}{\boldsymbol{u}}
\newcommand{\vw}{\boldsymbol{w}}
\newcommand{\ve}{\boldsymbol{e}}
\newcommand{\va}{\boldsymbol{\alpha}}

\newcommand{\mA}{\mathbf{A}}
\newcommand{\mB}{\mathbf{B}}
\newcommand{\mW}{\mathbf{W}}
\newcommand{\mG}{\mathbf{G}}
\newcommand{\mS}{\mathbf{S}}
\newcommand{\mD}{\mathbf{D}}
\newcommand{\mI}{\mathbf{I}}
\newcommand{\R}{\mathbb{R}}

\newcommand{\diag}{\operatorname{Diag}}

\newcommand{\Fro}[1]{\left\|#1\right\|_F}
\newcommand{\twonorm}[1]{\left\|#1\right\|_2}

\DeclareMathOperator{\E}{\mathbb{E}}

\newcommand{\BdComp}{\Gamma}
\newcommand{\Cell}{\mathcal{C}}

\newcommand{\varwone}[1]{\sigma^2_{w,#1}}

\newcommand{\varbone}[1]{\sigma^2_{b,#1}}

\newtheorem{theorem}{Theorem}[section]
\newtheorem{lemma}[theorem]{Lemma}
\newtheorem{proposition}[theorem]{Proposition}
\newtheorem{corollary}[theorem]{Corollary}
\theoremstyle{definition}

\theoremstyle{remark}
\newtheorem{remark}[theorem]{Remark}

\usepackage[normalem]{ulem}
\newif\ifrvbefore
\newif\ifrvfinalonly
\rvfinalonlytrue%
\newcommand{\rvbar}{\rule[0.5ex]{0.4\textwidth}{0.4pt}}

\NewDocumentEnvironment{workingzone}{+b}{%
  \ifrvfinalonly
    \begingroup\rvbeforefalse #1\par\endgroup
  \else
    \par\medskip\noindent\rvbar\ \textbf{BEFORE}\ \rvbar\par\medskip
    \begingroup\rvbeforetrue #1\par\endgroup
    \par\medskip\noindent\rvbar\ \textbf{AFTER}\ \rvbar\par\medskip
    \begingroup\rvbeforefalse #1\par\endgroup
    \par\medskip\noindent\hrulefill\par\medskip
  \fi
}{}

\newif\ifarxiv
\arxivtrue
\newcommand{\arxivnote}[1]{\ifarxiv\footnote{#1}\fi}

\newif\ifrevdelhide
\colorlet{revdelcolor}{red!80!black}
\DeclareRobustCommand{\rdtag}[1]{%
  \ifmmode\text{\rdtagtext{#1}}\else\rdtagtext{#1}\fi}
\newcommand{\rdtagtext}[1]{\textsuperscript{\hyperref[rd:#1]{%
  \textcolor{revdelcolor}{\sffamily\scriptsize[#1]}}}}

\NewDocumentEnvironment{revdel}{m +b}{%
  \ifrevdelhide\else
    {\color{revdelcolor}#2}\rdtag{#1}%
  \fi}{}

\colorlet{propdelcolor}{orange!85!black}
\colorlet{layerrevcolor}{violet!85!black}

\NewDocumentEnvironment{propdel}{+b}{%
  \ifrevdelhide\else{\color{propdelcolor}#1}\fi}{}

\usepackage{tikz}
\usetikzlibrary{decorations.pathreplacing}
\title{Tropical Boundary Complexity of Deep ReLU Binary Classifiers}
\author{%
  Jun Li \\
  School of Computer Science, Australian Artificial Intelligence Institute, \\
  Faculty of Engineering and IT, University of Technology Sydney \\
  \texttt{Jun.Li@uts.edu.au}
}

\begin{document}

\maketitle

\begin{abstract}
We derive a recursion in depth for
the distribution of the squared
Frobenius norm of the zonotope generator matrices that
govern the decision boundary of a random Gaussian deep
ReLU binary classifier.
For a network of depth $L$,
let $\BdComp_L=\mathbb E[Z_L]$ be
the expectation of the squared norm $Z_L$
over the distribution of the network parameters.
We show that for weight variances
$(\sigma_l^2)_{l=1}^{L}$,
$\BdComp_L = 8(1+1/\pi)\prod_{l=1}^{L} \sigma_l^2/2$,
which holds at
finite width and for any bias variance.
Our computation of $\mathrm{Var}({Z_L})$
shows that $Z_L$ of a single
network concentrates around $\BdComp_L$ when
the hidden widths are large compared with
the depth.
Via Rice's formula, $\BdComp_L$ and the
variance of the network output give an
estimate of how often a great
circle on the input sphere crosses the
decision boundary.
The estimate approaches the exact crossing rate, with a
relative gap of the order of the sum of the reciprocal
hidden widths.
Monte Carlo experiments agree with the analysis.
\end{abstract}

\section{Introduction}

A central theoretical question about deep neural networks is the
expressivity of the function space they span, and how depth shapes it.
A single perceptron computes a
globally affine function, producing a flat decision boundary, and
fails on simple patterns like XOR.
One hidden layer changes the model qualitatively: the activation
pattern of the hidden units partitions the input space into cells, on
each of which the network acts as a distinct affine map, and the
decision boundary becomes piecewise-linear with arbitrarily many
pieces.
A natural way to quantify the gain from depth is to count the linear regions
a network can produce. For a piecewise-linear network with input dimension
$n_0$ and $n$ hidden units in total, hyperplane-arrangement counting
\citep{Zaslavsky1975} yields the upper bound $O(n^{n_0})$
\citep{Bartlett1999}.
\citet{Montufar2014} showed the number of linear regions can grow
exponentially with depth, but a region count is a proxy for input
processing and does not see the decision boundary.
\citet{Zhang2018tropical, Alfarra2022} characterized the boundary
algebraically through tropical geometry, but the explicit zonotope
description is confined to depth two.
\citet{Poole2016, Schoenholz2017} push ensemble averages through
arbitrary depth using mean-field tools, but the observables they
track are pre-activation moments, not boundary geometry.

This work computes a
geometric observable
of the binary classification boundary%
for ReLU networks of arbitrary depth.%
The observable is determined by a ratio.
The numerator is derived from the zonotope generators
with which tropical geometry describes the decision
boundary of 2-layer ReLU networks \citep{Alfarra2022}.
For a multi-layer network, we
consider the squared
norm of the zonotope generators and take
expectation over random networks and inputs.
We call the quantity the {\em expected generator energy},
$\BdComp_L$.
The denominator is the output variance $q^{(L)}$
given by the mean-field recursion of
\citet{Poole2016, Schoenholz2017}.

Specifically,
the scalar $\BdComp_L$ is computed as follows.
For a ReLU network with $L$ layers,
the activation pattern of the lower $L-2$ layers
partitions the input space into cells, and
when restricted to one cell, the network acts as
a 2-layer effective ReLU network applied to a {\em linear}
function of the input.
We construct the 2-layer ReLU generators
as in \citet{Alfarra2022}
on the effective network and take
expectation over the inputs and random Gaussian
weights of the lower layers.
We show that $\BdComp_L$
satisfies a one-step recursion in depth: prepending
a layer multiplies $\BdComp_L$ by a factor
proportional to the weight variance of the new layer.

\begin{figure}[t]
\centering
\includegraphics[width=\linewidth]{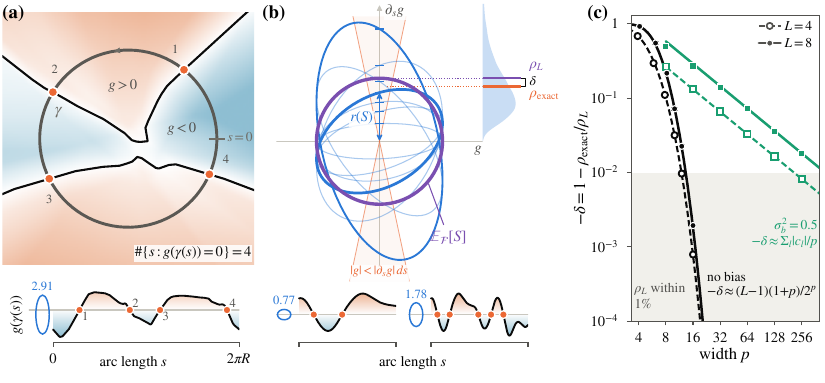}
\caption{
Complexity measured by zero-crossings.
(a) A great circle $\gamma$ in the input space of a
random ReLU network. Colours show the log-odds
$g = f_1 - f_2$ between the two classes, and the
black line is the decision
boundary $g = 0$.
(b) The plane of $g$ and its rate $\partial_s g$ along
the arc. A large rate relative to $|g|$ makes a zero
crossing nearby more likely (orange cone). Given the
weights below the output layer, the pair
$(g, \partial_s g)$ is Gaussian over the output-layer
parameters, and each blue ellipse is its covariance
for one network.
$r(\cdot)$ measures the ratio
$|\frac{\partial_s g}{g}|$ within a Gaussian and
determines the density of zero crossings on the arc.
Estimating the mean of $r$ over the lower layers by
$r$ of the averaged ellipse (purple) has an error
$\delta$ that vanishes as the network width grows (c).
See Theorem~\ref{thm:crossing} and
Figures~\ref{fig:app_inst_a} and~\ref{fig:app_inst_b}
in the Appendix for more details.
}
\label{fig:main_crossing}
\end{figure}

The ratio measures the complexity of the decision
boundary as follows.
Take two points of equal norm $\vx, \vx'$ in the input
space, and let $\gamma(\vx, \vx')$ be the great-circle arc
joining the points.
We show that
the expected number
of times $\gamma$ crosses the decision boundary per unit
length is linked to $\sqrt{\BdComp_L / q^{(L)}}$
by
relating the ratio to
Rice's formula \citep{Rice1944,Rice1945}
(Figure~\ref{fig:main_crossing}).

Using the fourth moments of the generators
in the tropical construction,
we show that
the variance of the generator energy
can be
controlled by the width-to-depth ratio,
so the generator energy of an individual network
concentrates around $\BdComp_L$.

The multi-layer development of the
zonotope generator study of \citet{Alfarra2022}%
in this work also connects to existing analyses of ReLU
networks.
Under the initialization of \citet{He2015},
with all weight variances $\sigma_w^2=2$, $\BdComp_L$
stays the same for arbitrary $L$. The setting also
keeps the gradients from exploding or vanishing
as in \citet{Schoenholz2017}.
The concentration result
in this work
extends the properties
from ensemble analysis to
individual networks.

\section{Related work}

The decision boundary of a piecewise-linear network is a tropical
hypersurface \citep{Zhang2018tropical}; for depth-two networks
with two outputs, \citet{Alfarra2022} showed it lies in the normal
fan of the convex hull of two zonotopes whose generators
are given explicitly by the weights. Generalizing this explicit form to
$L > 2$ is non-trivial: composing further ReLU layers turns the
generators into piecewise functions of the input on the
arrangement induced by the lower layers. Other tropical-geometric
studies of neural networks are surveyed and extended in
\citet{MaragosCharisopoulos2021, BrandenburgLohoMontufar2024}.
Our contribution is to extract an averaged generator-Frobenius
quantity $\BdComp_L$ from the piecewise picture and compute
its mean and variance for any $L$.

Random feedforward networks with i.i.d.\ Gaussian weights behave,
in the wide-network limit, layerwise as Gaussian processes
\citep{Neal1996, Lee2018, Matthews2018}, enabling layerwise
recursions for the moments of pre-activations. \citet{Poole2016}
derived recursions for the per-neuron variance $q^{(l)}$ and the
dual correlation between two inputs; \citet{Schoenholz2017} read
off depth scales $\xi_q, \xi_c$ and showed the trainability
boundary for tanh networks coincides with $L = 6\xi_c$. The same
toolset underlies the dynamical-isometry analysis of
\citet{PenningtonSchoenholzGanguli2017} and recent quantitative
refinements of the wide-network Gaussian-process limit
\citep{MosigAgazziTrevisan2025}. We apply expectation recursions
to the second moment of the input
gradient, which is proportional to $\BdComp_L$
\eqref{eq:rice_bridge}.

A separate line measures expressivity by the number of affine
pieces of the network function: constructive lower bounds
exponential in depth \citep{Montufar2014}, sharper upper and
lower bounds via mixed-integer programming \citep{Serra2018},
and average-case results showing that the expected number of
pieces along a line is proportional to the total neuron count
$N$, with the distance from an input to the nearest piece
boundary staying of order $1/N$ throughout MNIST training
\citep{HaninRolnick2019}. Recent work
refines local complexity \citep{PatelMontufar2025} and settles
the computational complexity of counting itself
\citep{StargallaHertrichReichman2025}. The boundary
$\{f_1 = f_2\}$ studied here is a
codimension-one set that crosses the interiors of
these pieces, and $\BdComp_L$ together with $q^{(L)}$
gives the estimate \eqref{eq:rhoL_thm} of how often a
great circle crosses it.

A third line studies wide networks through their infinite-width
limit. With appropriate parametrization and
$\min_l p_l \to \infty$, gradient descent becomes linear in the
parameters and is governed by a deterministic neural tangent
kernel \citep{Jacot2018}; subsequent work extends the analysis
to training dynamics, the regime in which the linearization is
exact, and finite-width corrections \citep{LeeXiao2019,
ChizatBach2019, GuillenMisofGerken2025}. Our results are of a different kind: $\BdComp_L$ is a
finite-width ensemble average of a geometric quantity
at initialization. Rice's formula does not need the
Gaussian-process limit either: given the parameters
below the output layer, $g$ along a great circle is a
Gaussian process at every width, and the estimate
$\rho_L \propto \sqrt{\BdComp_L / q^{(L)}}$ approaches
the exact crossing rate as the hidden widths grow.

On the relationship between init-time quantities and trained
networks, \citet{Schoenholz2017} predict a binary trainability
outcome from the init-time depth scale alone;
\citet{HaninRolnick2019} report a continuous quantity (piece
count and distance to nearest piece boundary, normalized by $N$)
that stays in a fixed band throughout MNIST training.
Our experiments target a continuous boundary observable
defined by Rice's formula, and Monte Carlo measurements
at initialization agree with the closed-form prediction.

\section{Boundary complexity of deep ReLU ensembles}\label{sec:result}
\paragraph{Random ReLU ensembles.}
We consider the random ensemble of depth-$L$ fully connected
ReLU binary classifiers. A network in the ensemble has $L-1$
ReLU hidden layers followed by a linear two-dimensional output
layer. Writing $\vh^{(0)} := \vx \in \R^{p_0}$ for the input
and $\vh^{(l)}$ for the post-activation at layer $l$,
\begin{align}\label{eq:layer}
h^{(l)}_i =  \max\!\bigg(
  \sum_{j=1}^{p_{l-1}} W^{(l)}_{ij} h^{(l-1)}_j
    + b^{(l)}_i,\;\;
   0
  \bigg),
\qquad
l = 1,\, \ldots,\, L-1, \,\,\,
i = 1,\, \ldots,\, p_l,
\end{align}
and the output layer is linear,
\begin{align}\label{eq:output}
f_k(\vx) \;=\; \sum_{j=1}^{p_{L-1}} W^{(L)}_{kj}\, h^{(L-1)}_j + b^{(L)}_k,
\qquad k = 1,\, 2.
\end{align}
The widths are $p_0,\, p_1,\, \ldots,\, p_{L-1}$, with
$p_L = 2$ fixed by the binary-classification setup, as in
\citet{Alfarra2022}.
The parameters of the network
follow independent centered Gaussian distributions.
\begin{align}\label{eq:init}
W^{(l)}_{ij} \;\overset{\text{iid}}{\sim}\;
  \mathcal{N}\!\left(0,\; \frac{\sigma_l^2}{p_{l-1}}\right),
\qquad
b^{(l)}_i \;\overset{\text{iid}}{\sim}\;
  \mathcal{N}\!\left(0,\; \sigma_{b,l}^2\right).
\end{align}
A network ensemble is parameterized by the per-layer variance
of the parameters,
$(\sigma_l,\, \sigma_{b,l})_{l=1}^{L}$.
The variance scaling $\sigma_l^2/p_{l-1}$ is the standard
fan-in normalization.

\paragraph{Decision
boundary in tropical geometry.}
We first introduce necessary notions related to
the decision boundary of a ReLU binary classifier
from a tropical geometry perspective.
For an individual network,
the decision boundary is the point set in the input space
where the two output units have the same value
\begin{align}\label{eq:boundary}
\mathcal{B} \;:=\;
\{\,\vx \in \R^{p_0} \,:\, f_1(\vx) = f_2(\vx)\,\},
\end{align}
which is piecewise linear.
For a two-layer network ($L = 2$),
the linear pieces of $\mathcal B$
have a geometric characterization.
\citet{Zhang2018tropical, Alfarra2022}
formulate $f_{1,2}$ in terms of
tropical polynomials where the $\max$ operator
corresponds to the tropical sum and the weights become
tropical exponents.
They show that
every linear piece of
the boundary is orthogonal to an edge of the convex hull
of two {\em zonotopes}, where the {\em generators}
of the zonotopes are the rows of two matrices
$\mG_1, \mG_2 \in \R^{p_1 \times p_0}$,
constructed
from $\mA := \mW^{(1)} \in \R^{p_1 \times p_0}$ and
$\mB := \mW^{(2)} \in \R^{2 \times p_1}$
(shorthand for the penultimate and output layer weights):
\begin{align}
(\mG_k)_{ji} &= \beta_{k,j}\, A_{ji}, \label{eq:G_def} \\
\beta_{1,j} &:= (B_{1j})^{+} + (B_{2j})^{-}, \notag \\
\beta_{2,j} &:= (B_{2j})^{+} + (B_{1j})^{-}, \label{eq:G2_def}
\end{align}
where $a^{+} := \max(a,\,0)$ and $a^{-} := \max(-a,\,0)$.
It is helpful to associate each row with one neuron
in the penultimate layer.

We call $\Fro{\mG_1}^2 + \Fro{\mG_2}^2$, the sum of
squared lengths of the generators, the generator energy.
Several quantities are functions of the network
parameters or of the input; e.g., $\beta_{k,j}$ depends on
$\mB$. We sometimes present the dependence
explicitly, e.g. as $\beta_{k,j}(\mB)$ for clarity.

\paragraph{Expected generator energy of random ReLU ensembles.}
In the random ensemble \eqref{eq:init},
the generator energy
$\Fro{\mG_1}^2 + \Fro{\mG_2}^2$ depends on the
stochastic weights through $\mG_1, \mG_2$ as
defined by \eqref{eq:G_def}--\eqref{eq:G2_def},
and is therefore a random variable.
We define the expected generator energy of the ensemble as its
expectation:
\begin{align}\label{eq:Gamma_def}
\BdComp_{2} \;:=\; \E_{\mA, \mB}\!\left[\,\Fro{\mG_1}^2
   + \Fro{\mG_2}^2\,\right].
\end{align}
The expectation is taken over the parameters of the network.
$\BdComp_{2}$ depends on the ensemble parameters
$\varwone{1}, \varwone{2}$ (not on
the bias variances
$\varbone{1}, \varbone{2}$).

\paragraph{Expected generator energy at depth $L > 2$.}
For $L > 2$, the input space is partitioned by the bottom $L-2$
hidden layers into open regions. On each of these regions,
the network is a depth-$2$ network applied to a linear function
of the input.
Fix a sign pattern of the pre-activations on layers
$1,\,\ldots,\,L-2$, and let $\Cell \subset \R^{p_0}$ be the open
set of inputs realizing it (when $L=2$, $\Cell = \R^{p_0}$).
On $\Cell$, the activation indicators of these layers are constant;
the network therefore restricts to the depth-$2$ network with weights
$(\mA, \mB) := (\mW^{(L-1)},\, \mW^{(L)})$ acting on
$\Phi^{(L-2)}_\Cell\, \vx$,
with depth-$2$ generators $\mG_k(\mA, \mB)$ as in
\eqref{eq:G_def}--\eqref{eq:G2_def}, where
$\Phi^{(L-2)}_\Cell \in \R^{p_{L-2} \times p_0}$
is the linear map realized by these layers on $\Cell$.
The generators inherited on $\Cell$ are
\begin{align}\label{eq:Gtilde_def}
  \tilde\mG^{(L)}_{k,\Cell} \;:=\;
  \mG_k(\mA, \mB)\, \Phi^{(L-2)}_\Cell,
  \qquad k = 1,\, 2,
\end{align}
which depend on $\Cell$ through $\Phi^{(L-2)}_\Cell$.
We define the generator energy of one network and its
expectation at depth $L$ as
\begin{align}
  Z_L \;&:=\;
    \Fro{\tilde\mG^{(L)}_{1,\Cell}}^2
  + \Fro{\tilde\mG^{(L)}_{2,\Cell}}^2,
  \label{eq:ZL_def}\\
  \BdComp_L \;&:=\; \E_{\Cell, \mA, \mB}\,[Z_L],
  \label{eq:GammaL_def}
\end{align}
where the expectation is over the random initialization
and the cells.
The cell $\Cell$ is determined
by the lower-layer weights $\mW^{(1)},\,\ldots,\,\mW^{(L-2)}$ and
the input $\vx$; $\E_\Cell$ marginalizes over both.
The $\vx$-contribution further drops out
in the proof of Theorem~\ref{thm:main}.
We therefore omit the cell subscript and
write $\tilde\mG^{(L)}_k$ in expressions of $\BdComp_L$.
For $L=2$ the only cell is
$\R^{p_0}$, $\Phi^{(0)}_\Cell$ is the identity, and
\eqref{eq:GammaL_def} reduces to \eqref{eq:Gamma_def}.

\paragraph{$\Fro{\tilde\mG^{(L)}_k}$ and expressivity}\label{par:why_frobenius}
Fix a cell $\Cell$, on which
$\tilde\mG^{(L)}_{k,\Cell} = \mG_k\, \Phi^{(L-2)}_\Cell$
(\eqref{eq:Gtilde_def}).
The depth-$2$ generator $\mG_k = \mG_k(\mA, \mB)$ of
\eqref{eq:G_def} is built from $\mA := \mW^{(L-1)}$ and
$\mB := \mW^{(L)}$;
its $p_{L-1}$ rows are indexed by the
neurons of the last hidden layer, the $j$-th row encoding how
neuron $j$ contributes to $f_1 - f_2$ via its ReLU toggle.
Concretely, $(\mG_k)_{j,:} = \beta_{k,j}\,
\mA_{j,:}$, where $\beta_{k,j}$ is a scalar built from $\mB$;
right-multiplication by $\Phi^{(L-2)}_\Cell$ propagates this to
$(\tilde\mG^{(L)}_{k,\Cell})_{j,:} = \beta_{k,j}\,
(\mA\, \Phi^{(L-2)}_\Cell)_{j,:}$.

The Frobenius
norm therefore decomposes into per-neuron contributions,
\begin{align}\label{eq:kink_decomp}
\Fro{\tilde\mG^{(L)}_{k,\Cell}}^2
\;=\; \sum_{j=1}^{p_{L-1}} \beta_{k,j}^2\,
       \twonorm{(\mA\, \Phi^{(L-2)}_\Cell)_{j,:}}^2.
\end{align}
The two factors of the $j$-th summand admit separate readings:
$|\beta_{k,j}|$ is the jump that neuron $j$'s ReLU toggle contributes
to $f_1 - f_2$, and
$\twonorm{(\mA\, \Phi^{(L-2)}_\Cell)_{j,:}}$ is
the rate at which its pre-activation varies as $\vx$ moves
within $\Cell$.

\begin{figure}[t]
\centering
\includegraphics[width=0.6\textwidth]{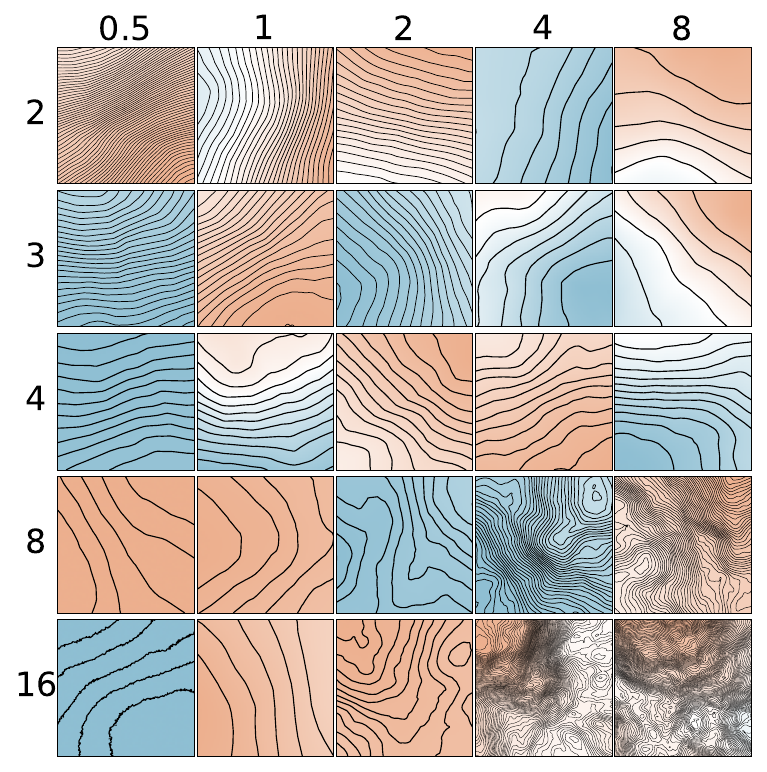}
\caption{
Level curves of $g(\vx) := f_1(\vx) - f_2(\vx)$ on
a 2D patch from a sphere $\mathbb S^{49}$.
Rows: depth $L$; columns: weight variance $\sigma_w^2$.
Shade is $g$: peach for $g>0$, blue for $g<0$, white
at $g=0$, with one colour scale per panel.
Contour spacing fixed
per column, calibrated to $L = 4$ for visual clarity.
}
\label{fig:patch_demo}
\end{figure}

Fig.~\ref{fig:patch_demo} illustrates the level curves
of $g$. Each panel represents a random ReLU
classifier, with depth $L \in \{2, 3, 4, 8, 16\}$ (rows) and
weight variance $\sigma_w^2 \in \{0.5, 1, 2, 4, 8\}$ (columns),
evaluated on the same fixed 2D patch from $\mathbb S^{49}$.
For visual clarity, a per-column scaling is used in the figure so that
at $L = 4$ the panel contains about a dozen contour lines. Reading
down a column shows how $\sigma_w^2$ controls the depth scaling of
the expected generator energy; reading along the $L = 4$ row shows how it
controls the contour shape.

We now compute the depth dependence of $\BdComp_L$ given the
ensemble parameters. It has a closed form at $L = 2$ and obeys
a one-step recursion for $L > 2$, as the theorem below states.

\begin{theorem}\label{thm:main}
For the ensemble defined by \eqref{eq:layer}--\eqref{eq:init}
with weight-variance $(\sigma_l)_{l=1}^{L}$,
$\sigma_l > 0$,
\begin{align}\label{eq:main_base}
\BdComp_2
\;=\; 2\,\sigma_1^2\, \sigma_2^2\,
  \big(1 + \tfrac{1}{\pi}\big),
\end{align}
and, extending to networks of depth $L+1$,
\begin{align}\label{eq:main_step}
\BdComp_{L+1}
\;=\; \frac{\sigma_{\text{New}}^2}{2}\, \BdComp_L
\qquad (L \geq 2).
\end{align}
\end{theorem}
$\BdComp_L$ is the ensemble expectation defined in
\eqref{eq:GammaL_def}, and \eqref{eq:main_step} relates
its values when the network depth increases by one.
As the theorem states, $\BdComp_L$
is invariant to the bias variances
$(\sigma_{b,l}^2)$.
The quantity is defined for finite network widths.
A brief derivation is provided in \S\ref{sec:proofs}
and the detailed proof is in Appendix~\ref{app:proof}
\footnote{The new layer carries variance $\sigma_{\text{New}}^2$ rather
than $\sigma_{L+1}^2$ because the derivation in
\S\ref{sec:proofs} prepends the new layer at the input, which
shifts every original $\sigma_l$ to $\sigma_{l+1}$; the added
layer is the new index~$1$, not the new index~$L+1$.
}.
Iterating \eqref{eq:main_step} from \eqref{eq:main_base} gives
$\BdComp_L$ in terms of the per-layer weight variances:
\begin{align}\label{eq:main_closed}
\BdComp_L
\;=\; 8\!\left(1 + \tfrac{1}{\pi}\right)
  \prod_{l=1}^{L} \frac{\sigma_l^2}{2}.
\end{align}

\begin{corollary}\label{cor:uniform}
If $\sigma_l \equiv \sigma_w$ for all $l$, then
\begin{align}\label{eq:main_uniform}
\BdComp_L
\;=\; 8\!\left(1 + \tfrac{1}{\pi}\right)
  \left(\frac{\sigma_w^2}{2}\right)^{\!L}.
\end{align}
\end{corollary}
This follows from \eqref{eq:main_closed} by setting $\sigma_l \equiv \sigma_w$.

\paragraph{Remark.}

Under uniform weight variance, \eqref{eq:main_step} reads
$\BdComp_{L+1} = (\sigma_w^2/2)\,\BdComp_L$, so $\BdComp_L$ is
geometric in depth with ratio $\sigma_w^2/2$.
When $\sigma_w^2 = 2$, the quantity
becomes depth-invariant: $\BdComp_L = 8(1+1/\pi)$ for all $L \geq 2$.
The value $\sigma_w^2 = 2$ is the variance prescribed by
\citet{He2015} for ReLU networks. The factor $1/2$ in the
recursion is the probability that a ReLU unit is active under a
symmetric pre-activation distribution.

Theorem~\ref{thm:main} gives the expectation of
$Z_L$ over the network ensemble.
Next, we consider the variance.
\begin{theorem}[Variance of the generator
energy]\label{thm:var_closed}
Let $L \geq 2$, let the widths be arbitrary, and let
$\vx \neq \boldsymbol 0$.
\begin{enumerate}
\item[(a)] $\mathrm{Var}(Z_L)$ depends on the weight
variances $\sigma_1^2, \ldots, \sigma_L^2$ and the widths
$p_0, \ldots, p_{L-1}$. It depends neither on $\vx$ nor
on the bias variances
$\sigma_{b,1}^2, \ldots, \sigma_{b,L}^2$.
\item[(b)] At depth two,
\begin{align}\label{eq:app_var_L2}
\mathrm{Var}(Z_2)
\;=\; \frac{2\,\sigma_1^4\,\sigma_2^4}{p_0\, p_1}
\left[\left(5 + \frac{8}{\pi}\right)(p_0 + 2)
- 2\left(1 + \frac{1}{\pi}\right)^{\!2} p_0\right].
\end{align}
\item[(c)] At depth $L$,
$\mathrm{Var}(Z_L) = \E[Z_L^2] - \BdComp_L^2$, where
$\BdComp_L$ is the closed form \eqref{eq:main_closed}
and $\E[Z_L^2]$ is the combination
\eqref{eq:app_var_assembly} of three pairs of scalars
$(P^{(L)}, Q^{(L)})$. Each pair starts from its
depth-two value in \eqref{eq:app_var_base}. Each of the
layers $L-2, L-3, \ldots, 1$, taken in this order, with
fan-in $n'$, fan-out $n$ and weight variance $\sigma^2$,
maps the pair $(P, Q)$ to
\begin{align}\label{eq:app_var_rec_gen}
P' \;=\; \varsigma^2\Big(\frac{n^2 + n}{4}\, P
   + n\, Q\Big),
\qquad
Q' \;=\; \varsigma^2\Big(\frac{n}{2}\, P
   + \frac{n^2 + 3n}{4}\, Q\Big),
\qquad
\varsigma \;:=\; \frac{\sigma^2}{n'}.
\end{align}
\end{enumerate}
\end{theorem}
The proof is in Appendix~\ref{app:variance}.

We measure the complexity of the decision boundary
by its size on the input sphere per unit area of the
sphere. By Crofton's formula \citep{Santalo1976}, this
density is proportional to the expected number of times
a great circle crosses the boundary per unit length.
$\BdComp_L$ is proportional to the mean squared gradient
of $g := f_1 - f_2$ over random networks
\eqref{eq:rice_bridge}, so it measures how fast $g$
changes along a great circle. The variance $q^{(L)}$ of
each output unit measures how far $g$ is from zero. The
crossing density depends on the ratio of the two.
The following
theorem
provides an estimation of the
crossing density in terms of $\BdComp_L$ with
an error bound that vanishes as the hidden widths
grow.

\begin{theorem}\label{thm:crossing}
Let $g := f_1 - f_2$, let $\gamma$ be a great circle of
radius $R$ in $\R^{p_0}$ parametrized by arc length $s$,
and let $\lambda_0 := \mathrm{Var}\big(g(\gamma(s))\big)$
and $\lambda_2 := \mathrm{Var}\big(\tfrac{d}{ds}
g(\gamma(s))\big)$ over all weights and biases. At every
finite width the following hold.
\begin{enumerate}
\item[(a)]
Let $I$ be an arc of $\gamma$. The expected number of
crossings of the decision boundary per unit length
along $I$ is
\begin{align}\label{eq:density-exact}
\rho_{\mathrm{exact}}(I) :=
\frac{1}{|I|}\,
\E_{\mW^{(1\dots L)}, \vb^{(1\dots L)}}\,
\big[
  \#\{s \in I : g(\gamma(s)) = 0\}
\big]
= \frac{1}{\pi}
\E_{\mathcal F}\big[r(\mS)\big],
\end{align}
where $\mathcal F := (\mW^{(1)}, \ldots,
\mW^{(L-1)}, \vb^{(1)}, \ldots, \vb^{(L-1)})$ denotes the
weights and biases below the output layer.
Given $\mathcal F$, $g(\gamma(s))$ is a Gaussian process.
Let
$\mS := \operatorname{Cov}_{\mW^{(L)}, \vb^{(L)}}\Big(
\begin{bmatrix} g(\gamma(s)) \\ \tfrac{d}{ds}g(\gamma(s))
\end{bmatrix}\Big)$
be the covariance matrix of the value and the derivative
at arc parameter $s$.
$r(\cdot)$ is a matrix function:
$r(\mS) := \sqrt{\det \mS}/S_{11}$.
Note that as a function of the random $\mathcal F$, $\mS$ is a
random matrix whose distribution does not depend on $s$ or $\gamma$
via rotation invariance.
Hence $s$ is dropped off from the r.h.s. of
\eqref{eq:density-exact}.
\arxivnote{For each value of $\mathcal F$, $\mS$ is a
matrix-valued function of $s$, and different values of
$\mathcal F$ give different functions. As $\mathcal F$
is random, $\mS$ at each $s$ is a random matrix, and its
distribution is the same at every $s$. Hence
$\E_{\mathcal F}[r(\mS)]$ does not depend on $s$.}
\item[(b)] We estimate $\rho_{\mathrm{exact}}$ by moving the
expectation in \eqref{eq:density-exact} inside $r$,
\begin{align}\label{eq:rhoL_thm}
\rho_L := \frac{1}{\pi}
r\big(\E_{\mathcal F}[\mS]\big)
= \frac{1}{2\pi}\sqrt{\frac{1}{(1+1/\pi)p_0}}
\sqrt{\frac{\BdComp_L}{q^{(L)}}},
\end{align}
where $q^{(l)}$ is the per-neuron pre-activation variance
at layer $l$ \citep{Poole2016},
\begin{align}\label{eq:q_recursion}
q^{(1)} = \frac{\sigma_w^2 R^2}{p_0} + \sigma_b^2,
\qquad
q^{(l)} = \frac{\sigma_w^2}{2}\, q^{(l-1)} + \sigma_b^2,
\quad l = 2, \ldots, L.
\end{align}
\item[(c)] Consider the relative error of this estimate,
\begin{align}\label{eq:delta_def}
\delta \;:=\; \frac{\rho_{\mathrm{exact}}}{\rho_L} - 1 .
\end{align}
When all biases are zero, $\rho_L = 1/(\pi R)$ and
\begin{align}\label{eq:delta_zero_thm}
\delta \;=\; \prod_{l=1}^{L-1}
\Big(1 - \frac{1 + p_l}{2^{p_l}}\Big) - 1 .
\end{align}
With Gaussian biases, to first order in
$1/\min_l p_l$,
$\delta = \sum_{l=1}^{L-1} c_l/p_l$ with constants
$c_l \in [-\tfrac56, 0]$ given in
Proposition~\ref{prop:cr_bias}.
\end{enumerate}
\end{theorem}
The proofs are in Appendix~\ref{app:crossing}.
Figure~\ref{fig:main_crossing} illustrates the three
parts of the theorem in panels (a)--(c).

\begin{figure}[ht]
\centering
\includegraphics[width=0.8\linewidth]{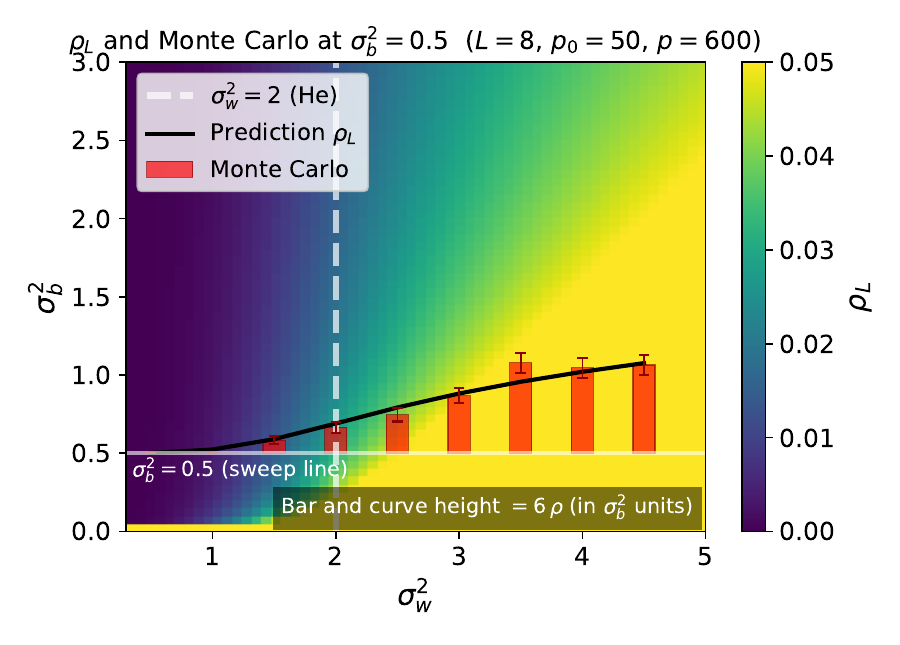}
\caption{Phase diagram of
$\rho_L$ in \eqref{eq:rhoL_thm} on the $(\sigma_w^2, \sigma_b^2)$ plane,
with Monte Carlo measurement along the slice $\sigma_b^2 = 0.5$.
\textbf{Heat map:} $\rho_L$ of predicted
crossing density.
\textbf{Bar and black curve overlay:} theoretical
prediction and Monte Carlo measurement of the crossing density.
\textbf{White dashed line:} marks $\sigma_w^2 = 2$, the initialization of \citet{He2015}.
}
\label{fig:rice_phase}
\end{figure}
\section{Derivation}\label{sec:proofs}

Theorems~\ref{thm:main} and~\ref{thm:var_closed}
are proved by induction on the depth $L$. In each
step, a new layer is {\em prepended} as the first
transform step of the input space.%
We consider the statistics of interest of
$Z_L$ \eqref{eq:ZL_def}. It is
computed by first fixing the new layer's parameters
and the input,
and taking expectation over the
existing network parameters with fixed feed-in
via the inductive hypothesis.
The result is symmetric w.r.t. the feed-in.
Hence the induction is completed by taking
expectation over the new weights.
We sketch Theorem~\ref{thm:main} as an example.
We first consider the bias-free case and later show
that the result is invariant with bias.
Detailed proofs are provided in
Appendices~\ref{app:proof} and~\ref{app:variance}.

At $L = 2$ the only cell is $\R^{p_0}$ and
$\tilde\mG^{(2)}_{k,\Cell} = \mG_k(\mA, \mB)$, with
\begin{align}\label{eq:base_result}
\E_{\mA, \mB} \left[ (\mG_k)_{ji} (\mG_k)_{ji'} \right]
= c^{(2)}_{k,j} \delta_{i i'},
\quad
c^{(2)}_{k,j} = \frac{\sigma_1^2 \sigma_2^2 (1 + 1/\pi)}{p_0 p_1},
\qquad
\BdComp_2 = 2 \sigma_1^2 \sigma_2^2 \left(1 + \frac{1}{\pi}\right),
\end{align}
Note that the positive and negative parts of the
elements of $\mB$
used to define $\mG$ (see \eqref{eq:G_def}--\eqref{eq:G2_def})
have mean $\sigma_2 / \sqrt{2 \pi p_1}$.

\paragraph{Inductive step ($L \to L+1$).}
Consider a depth-$(L+1)$ network of widths $p_0, p_1, \ldots,
p_{L+1} = 2$ and weight variances $(\sigma_l)_{l=1}^{L+1}$. Its
layer-$1$ weight matrix is $\mW_E := \mW^{(1)} \in \R^{p_1
\times p_0}$ with entries $(\mW_E)_{a s} \overset{\text{iid}}{\sim}
\mathcal{N}(0, \sigma_1^2/p_0)$. For input $\vx \in \R^{p_0}$,
write $z_a := (\mW_E)_{a,:}\cdot \vx$, $d_a := \mathbf{1}\{z_a >
0\}$, $\mD := \diag(d_1, \ldots, d_{p_1})$. Layers $2, \ldots,
L+1$ form a depth-$L$ \emph{sub-network} (last two layers $\mA
= \mW^{(L)}$, $\mB = \mW^{(L+1)}$, generators $\mG_k(\mA,
\mB)$, variances $(\sigma_l)_{l=2}^{L+1}$) fed input $\mD\,
\mW_E\, \vx$, with cell-aware depth-$L$ generator
$\tilde\mG^{(L)}_{\mathrm{sub},\, k,\, \Cell_{\mathrm{sub}}}
\in \R^{p_L \times p_1}$.

Layers $1, \ldots, L-1$ of the depth-$(L+1)$ network factor
through layer~$1$ followed by layers $2, \ldots, L-1$ (which
are the first $L-2$ layers of the sub-network). Within a cell
$\Cell'$ this gives
$\Phi^{(L-1)}_{\Cell'} = \Phi^{(L-2)}_{\mathrm{sub},\,
\Cell_{\mathrm{sub}}}\, \mD\, \mW_E$ and therefore
\begin{align}\label{eq:Gtilde}
\tilde\mG^{(L+1)}_{k,\Cell'}
\;=\; \mG_k\, \Phi^{(L-1)}_{\Cell'}
\;=\; \tilde\mG^{(L)}_{\mathrm{sub},\, k,\, \Cell_{\mathrm{sub}}}
       \cdot \mD\, \mW_E.
\end{align}
\eqref{eq:Gtilde} is the recursion for cell-aware generators:
the depth-$(L+1)$ generator equals the sub-network's depth-$L$
generator right-multiplied by the layer-$1$ affine map.
Conditional on $(\mW_E, \vx)$, the sub-network's input
$\mD\, \mW_E\, \vx$ is fixed; the sub-network's weights are
independent of $\mW_E$, so $\tilde\mG^{(L)}_{\mathrm{sub}}
\perp (\mW_E, \mD)$ conditionally.

For $j \in \{1, \ldots, p_L\}$ and $t, t' \in \{1, \ldots,
p_0\}$, expand
$\tilde\mG^{(L+1)}_{k,\Cell';\, j t} = \sum_{a=1}^{p_1}
\tilde\mG^{(L)}_{\mathrm{sub},\, k;\, j a}\, d_a\, (\mW_E)_{a t}$
and take expectation:
\begin{align}\label{eq:one_step_pair}
\E_{\mW_E, \Theta_{\mathrm{sub}}} \left[
   \tilde\mG^{(L+1)}_{k,\Cell'; j t}
   \tilde\mG^{(L+1)}_{k,\Cell'; j t'} \right]
= \sum_{a, a' = 1}^{p_1}
   \E \left[
     \tilde\mG^{(L)}_{\mathrm{sub}, k; j a}
     \tilde\mG^{(L)}_{\mathrm{sub}, k; j a'}
     d_a d_{a'} (\mW_E)_{a t} (\mW_E)_{a' t'}
   \right].
\end{align}
Apply the inductive hypothesis
$\E_{\Theta_{\mathrm{sub}}} [
\tilde\mG^{(L)}_{\mathrm{sub}, k; j a}
\tilde\mG^{(L)}_{\mathrm{sub}, k; j a'} \mid \mW_E, \vx ]
= c^{(L)}_{k,j} \delta_{a a'}$
(which holds by the conditional independence above,
and because $c^{(L)}_{k,j}$ in \eqref{eq:app_decorrel}
does not depend on the feed-in): the double sum
collapses to
\begin{align}\label{eq:one_step_collapsed}
\E_{\mW_E, \Theta_{\mathrm{sub}}} \left[
   \tilde\mG^{(L+1)}_{k,\Cell'; j t}
   \tilde\mG^{(L+1)}_{k,\Cell'; j t'} \right]
= c^{(L)}_{k,j} \sum_{a=1}^{p_1}
   \E_{\mW_E} \left[ d_a (\mW_E)_{a t} (\mW_E)_{a t'} \right].
\end{align}
Flipping the sign of $(\mW_E)_{a,:}$ maps $d_a$ to
$1 - d_a$ and leaves $(\mW_E)_{a t} (\mW_E)_{a t'}$
unchanged, so
\begin{align}\label{eq:diag_inner}
\E_{\mW_E} \left[ d_a (\mW_E)_{a t} (\mW_E)_{a t'} \right]
= \frac{1}{2} \E_{\mW_E} \left[ (\mW_E)_{a t} (\mW_E)_{a t'} \right]
= \frac{\sigma_1^2}{2 p_0} \delta_{t t'}.
\end{align}
Substituting \eqref{eq:diag_inner} into
\eqref{eq:one_step_collapsed}:
\begin{align}\label{eq:one_step}
\E_{\mW_E, \Theta_{\mathrm{sub}}} \left[
   \tilde\mG^{(L+1)}_{k,\Cell'; j t}
   \tilde\mG^{(L+1)}_{k,\Cell'; j t'} \right]
= c^{(L)}_{k,j} \frac{p_1 \sigma_1^2}{2 p_0} \delta_{t t'}
= c^{(L+1)}_{k,j} \delta_{t t'},
\qquad
c^{(L+1)}_{k,j} := \frac{p_1 \sigma_1^2}{2 p_0} c^{(L)}_{k,j},
\end{align}
Summing
diagonal entries: $\BdComp_{L+1} = \sum_{k,j} p_0\,
c^{(L+1)}_{k,j} = (\sigma_1^2/2) \sum_{k,j} p_1\,
c^{(L)}_{k,j} = (\sigma_1^2/2)\, \BdComp_L$, where the last
equality uses $\BdComp_L = \sum_{k,j} p_1\, c^{(L)}_{k,j}$
(input dim of the sub-network is $p_1$).

\paragraph{Bias invariance.}
With biases $b_a \sim \mathcal{N}(0, \sigma_{b,1}^2)$ on the
prepended layer, the activation indicator becomes
$d_a = \mathbf{1}\{z_a + b_a > 0\}$.%
Flipping the signs of $(\mW_E)_{a,:}$ and $b_a$
together still maps $d_a$ to $1 - d_a$ and leaves
$(\mW_E)_{a t} (\mW_E)_{a t'}$ unchanged, so
\eqref{eq:diag_inner} holds as before, with the
expectation also taken over $b_a$.
The base case \eqref{eq:base_result} is
bias-free, since $\mG_k$ depends on $\mA$ and $\mB$
alone. The inductive step and the closed form therefore extend
to per-layer biases with variances $(\sigma_{b,l}^2)_{l=1}^L$,
$\sigma_{b,l} \geq 0$.

\paragraph{Induction of $\mathrm{Var}(Z_L)$.}
The same technique applies to the proof of
Theorem~\ref{thm:var_closed}, one order higher: the
second moments in \eqref{eq:one_step} are replaced by
fourth moments over four column indices, and each
prepended layer maps their coefficients $(P, Q)$
linearly by \eqref{eq:app_var_rec_gen}.

\paragraph{Crossing density.}
Recall that the crossing density depends on the ratio of
how fast $g$ changes, $|dg/ds|$, to how far $g$ is from
zero, $|g|$.
Given $\mathcal F$, $g \circ \gamma$ is a Gaussian
process whose covariance $\mS$ is built from the
values and derivatives of the penultimate layer, and
Rice's formula gives part~(a). The off-diagonal entry
of $\E_{\mathcal F}[\mS]$ vanishes by reflection, so
$\rho_L = \frac{1}{\pi}\sqrt{\lambda_2/\lambda_0}$,
where $\lambda_0$ and $\lambda_2$ are the diagonal
entries of $\E_{\mathcal F}[\mS]$. Part~(c) follows
$\mS$ layer by layer from the input upward.

For $\lambda_0$: $f_1$ and $f_2$ have independent output-layer
rows in $\mW^{(L)}$, so $\mathrm{Cov}(f_1, f_2) = 0$.
At every finite width, each
$f_k(\vx)$ has ensemble variance $q^{(L)}$ \citep{Poole2016,
Schoenholz2017}, hence
$\lambda_0 = \mathrm{Var}(f_1 - f_2) = 2 q^{(L)}$.

For $\lambda_2 = \mathrm{Var}(\frac{d}{ds}g(\gamma(s)))$: the
directional derivative is $\nabla g(\gamma(s)) \cdot \dot\gamma(s)$
with $\twonorm{\dot\gamma(s)} \equiv 1$.
$\E_{\mW^{(1\dots L)}, \vb^{(1\dots L)}} [\nabla g \nabla g^T] =
(\E_{\mW^{(1\dots L)}, \vb^{(1\dots L)}} \twonorm{\nabla g}^2 / p_0) I$, so projecting onto the
unit tangent gives
\begin{align}\label{eq:lambda2_iso}
\lambda_2 = \E_{\mW^{(1\dots L)}, \vb^{(1\dots L)}} \twonorm{\nabla g(\gamma(s))}^2 / p_0.
\end{align}
At finite width $g$ is piecewise linear: on each cell $\Cell$
the gradient is the constant $\nabla g|_\Cell$.
The expectation of $\twonorm{\nabla g|_\Cell}^2$ has a closed form
in the weights, proportional to $\BdComp_L$:
\begin{align}\label{eq:rice_bridge}
\BdComp_L = 2 \left(1 + \tfrac{1}{\pi}\right)
   \E_{\mW^{(1\dots L)}, \vb^{(1\dots L)}} \twonorm{\nabla g|_\Cell}^2.
\end{align}
The intuition is that both $\BdComp_L$ and
$\E_{\mW^{(1\dots L)}, \vb^{(1\dots L)}} \twonorm{\nabla g|_\Cell}^2$ are weighted
sums of $\twonorm{(\mA \Phi^{(L-2)}_\Cell)_{j,:}}^2$ over neurons
$j$ at layer $L-1$.

By \eqref{eq:rhoL_thm}, $\BdComp_L$ is the geometric factor in
the estimate $\rho_L$ of the crossing density, with the bias variance
$\sigma_b^2$ entering only through $q^{(L)}$ via
\eqref{eq:q_recursion} ($\BdComp_L$ itself is bias-independent).
Figure~\ref{fig:rice_phase} reports Monte Carlo support for
\eqref{eq:rhoL_thm}.
Monte Carlo measurements support the closed-form prediction
across the full $\sigma_w^2$ sweep.

\begin{figure}[t]
  \centering
  \includegraphics[width=\linewidth]{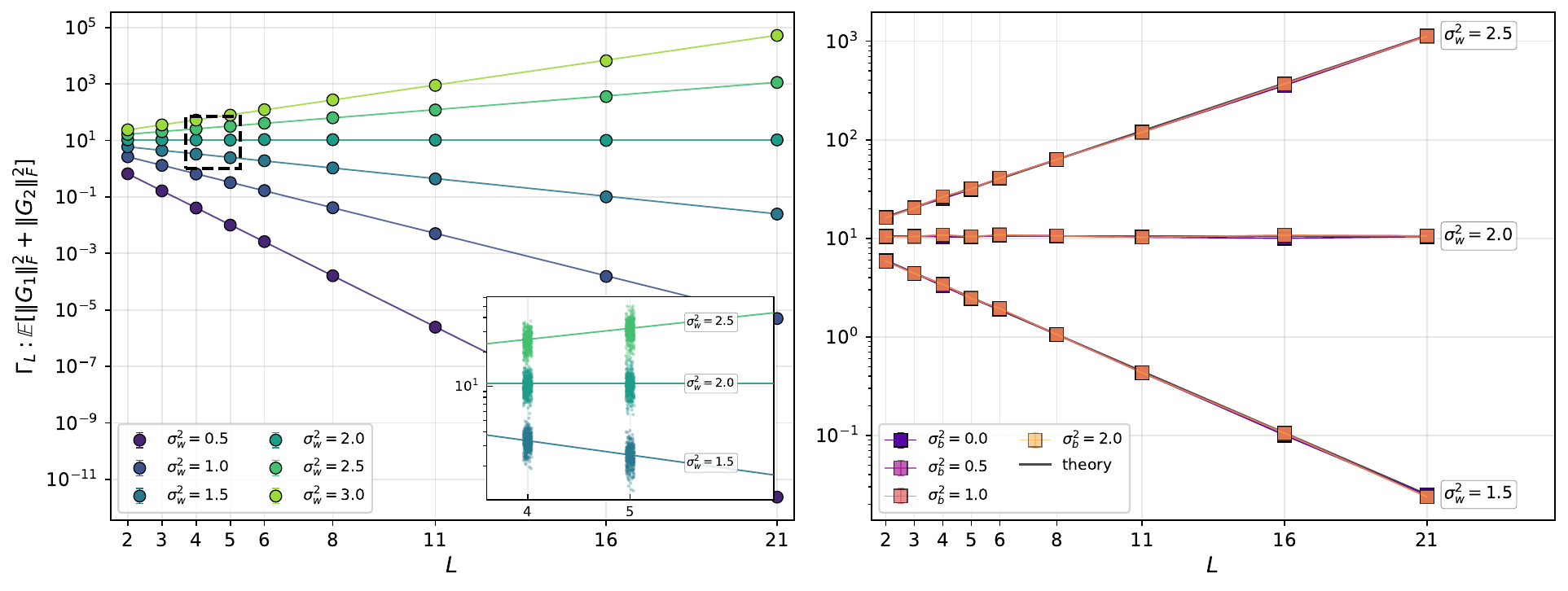}
  \caption{Numerical check of $\BdComp_L$ against the closed form
    \eqref{eq:main_uniform}.
    (A) $\widehat{\BdComp}_L$ (markers) and theory (solid lines)
    for six values of $\sigma_w^2$, $\sigma_b^2 = 0$, with $L$ ranging
    from $2$ to $21$; the inset enlarges $L \in \{4, 5\}$ for
    $\sigma_w^2 \in \{1.5, 2.0, 2.5\}$ and shows all per-input
    samples.
    (B) Same comparison at $\sigma_w^2 \in \{1.5, 2.0, 2.5\}$ with
    $\sigma_b^2 \in \{0, 0.5, 1.0, 2.0\}$ uniform across layers;
    in each $\sigma_w^2$ family the four bias curves collapse onto
    the single theory line.}
  \label{fig:numerical}
\end{figure}

\paragraph{Numerical support}\label{par:numerics}
We checked the recursion of Theorem~\ref{thm:main} and its closed
form \eqref{eq:main_uniform}.  For each
$(L,\sigma_w^2,\sigma_b^2)$ in the grid of Figure~\ref{fig:numerical}
we draw $50$ random networks of architecture
$20 \to \underbrace{128 \to \cdots \to 128}_{L-1\ \text{hidden}} \to 2$
under \eqref{eq:init} with
$\sigma_l^2 \equiv \sigma_w^2$, $\sigma_{b,l}^2 \equiv \sigma_b^2$ throughout.
For each network we sample $200$ inputs uniformly from
$S^{19} \subset \R^{20}$, form
$\tilde\mG^{(L)}_{1,\Cell(\vx)},\tilde\mG^{(L)}_{2,\Cell(\vx)}$
via \eqref{eq:G_def}--\eqref{eq:G2_def} and \eqref{eq:Gtilde_def},
and record
$\Fro{\tilde\mG^{(L)}_{1,\Cell}}^2
 + \Fro{\tilde\mG^{(L)}_{2,\Cell}}^2$.
Averaging over the resulting $50 \times 200$ samples gives the
empirical $\widehat{\BdComp}_L$ plotted as markers; the prediction
of \eqref{eq:main_uniform} is the matching solid line, with no
free parameter.

In Figure~\ref{fig:numerical} the markers follow the theory
line at every $\sigma_w^2$, and the four bias variances give
the same curve.

\section{Conclusion}\label{sec:conclusion}

We characterised the distribution of the squared
Frobenius norm $Z_L$ of the zonotope generator matrices
of random Gaussian deep ReLU classifiers by exact,
finite-width recursions in depth.
The tropical description organizes the analysis by the
neurons of the last hidden layer, and the crossing-density
estimate inherits this organization, since given the
lower layers the output covariance is a sum of one term
per such neuron.
Over the ensemble of random networks, the expectation
$\BdComp_L = \mathbb E[Z_L]$
is computed from the weight variances,
$\BdComp_L = 8(1+1/\pi)\prod_{l=1}^{L} \sigma_l^2/2$.
The computation uses
recursions that hold at finite width, which also
provide the variance of $Z_L$.
When the hidden widths are large compared with the
depth, this variance is small relative to
$\BdComp_L^2$, so $Z_L$ of a single network
concentrates around $\BdComp_L$.
Through Rice's formula, $Z_L$ of a single network and
the variance $q^{(L)}$ of the network output
\citep{Poole2016} give an estimate of how often a great
circle on the input sphere crosses the decision
boundary. The estimate is proportional to
$\sqrt{Z_L/q^{(L)}}$.
As the hidden widths grow compared with the depth, the
estimate approaches the ensemble crossing rate.

As to future development, our recursions start from the Gaussian distribution of
the parameters at initialization. Training changes this
distribution, and the next step is to follow how $Z_L$
and the crossing rate of a network change during
training.
Code for numerical checks of
Theorems~\ref{thm:main}, \ref{thm:var_closed}
and~\ref{thm:crossing} is available at
\url{https://github.com/junjy007/tropical-boundary-complexity}.

\begin{ack}
The author thanks the anonymous reviewers for their very
helpful suggestions. This work received no external
funding, and the author has no competing interests.
\end{ack}

{
\small
\bibliographystyle{plainnat}
\bibliography{biblo}
}

\newpage\appendix
\providecommand{\mS}{\mathbf{S}}
\section{Notation}\label{app:notation}

Figure~\ref{fig:app_notation} shows the depth-$L$ network
of Section~\ref{sec:result} with the symbols used in the
appendices, and Table~\ref{tab:app_notation} lists them.
Layer $l \in \{1, \ldots, L\}$ applies $\mW^{(l)}$ and
$\vb^{(l)}$ and maps unit set $l-1$ to unit set $l$, so
unit set $0$ is the input, unit sets $1, \ldots, L-1$ are
hidden, and unit set $L$ holds the two outputs $f_1, f_2$.

\begin{figure}[ht]
\centering
\begin{tikzpicture}[
  x=1cm, y=1cm,
  unit/.style={circle, draw, minimum size=4.5mm, inner sep=0pt},
  ounit/.style={circle, draw, minimum size=6mm, inner sep=0pt,
    font=\footnotesize},
  bias/.style={rectangle, draw, minimum size=4.5mm, inner sep=1pt,
    font=\scriptsize},
  conn/.style={gray!55, line width=0.3pt},
  hconn/.style={blue!70!black, line width=0.9pt},
  fwd/.style={-latex, line width=0.5pt},
  lab/.style={font=\footnotesize, align=center},
  wl/.style={font=\scriptsize, fill=white, inner sep=0.5pt},
  tag/.style={draw=#1!60!black, fill=#1!6, rounded corners=2pt,
    align=left, font=\footnotesize, inner sep=3pt,
    anchor=north west},
  pin/.style={densely dashed, #1!60!black},
  br/.style={decorate, decoration={brace, amplitude=4pt}},
  brm/.style={decorate, decoration={brace, mirror, amplitude=4pt}}]
  \foreach \c/\xx in {0/0, 1/1.7, 2/3.8, 3/6.0}{
    \foreach \r/\yy in {1/1, 2/0, 3/-1}{
      \node[unit] (u\c\r) at (\xx,\yy) {};
    }
    \draw[rounded corners=2pt] (\xx-0.4,-1.4) rectangle (\xx+0.4,1.4);
  }
  \node[unit, fill=red!20, draw=red!60!black, font=\scriptsize]
    (hj) at (6.0,-1) {$j$};
  \node[ounit] (f1) at (8.2, 0.5) {$f_1$};
  \node[ounit] (f2) at (8.2,-0.5) {$f_2$};
  \draw[rounded corners=2pt] (7.8,-1.0) rectangle (8.6,1.0);
  \foreach \a/\b in {0/1, 2/3}{
    \foreach \i in {1,2,3}{
      \foreach \j in {1,2,3}{
        \draw[conn] (u\a\i) -- (u\b\j);
      }
    }
  }
  \foreach \i in {1,2}{
    \foreach \j in {f1,f2}{
      \draw[conn] (u3\i) -- (\j);
    }
  }
  \node at (2.75, 0) {$\cdots$};
  \draw[hconn] (hj) -- node[wl, pos=0.62, above=1pt]{$B_{1j}$}
    coordinate[pos=0.4] (e1) (f1);
  \draw[hconn] (hj) -- node[wl, pos=0.62, below=1pt]{$B_{2j}$}
    coordinate[pos=0.45] (e2) (f2);
  \node[bias] (b1) at (9.1, 1.25) {$b^{(L)}_1$};
  \node[bias] (b2) at (9.1,-1.25) {$b^{(L)}_2$};
  \draw[fwd] (b1) -- (f1);
  \draw[fwd] (b2) -- (f2);
  \node[ounit] (g) at (10.0, 0) {$g$};
  \draw[fwd] (f1) -- node[above, font=\scriptsize]{$+$} (g);
  \draw[fwd] (f2) -- node[below, font=\scriptsize]{$-$} (g);
  \node[lab] at (0, 1.65) {$p_0$};
  \node[lab] at (1.7, 1.65) {$p_1$};
  \node[lab] at (3.8, 1.65) {$p_{L-2}$};
  \node[lab] at (6.0, 1.65) {$p_{L-1}$};
  \node[lab] at (8.2, 1.65) {$p_L = 2$};
  \node[lab] at (0.85, 2.2) {$\mW^{(1)}$\\$\vb^{(1)}$};
  \node[lab] at (4.9, 2.2) {$\mA = \mW^{(L-1)}$\\$\vb^{(L-1)}$};
  \node[lab] at (7.1, 2.2) {$\mB = \mW^{(L)}$\\$\vb^{(L)}$};
  \draw[br] (0, 2.75) -- (3.8, 2.75)
    node[lab, midway, above=3pt]
    {$\Phi^{(L-2)}_\Cell$, layers $1, \ldots, L-2$ on $\Cell$};
  \draw[br] (3.85, 2.75) -- (8.2, 2.75)
    node[lab, midway, above=3pt]
    {$\mG_k(\mA, \mB)$, layers $L-1, L$};
  \draw[br] (0, 3.55) -- (8.2, 3.55)
    node[lab, midway, above=3pt]
    {$\tilde\mG^{(L)}_{k,\Cell}
      = \mG_k(\mA, \mB)\, \Phi^{(L-2)}_\Cell$, \; $k = 1, 2$};
  \draw[brm] (0, -1.65) -- (5.6, -1.65)
    node[lab, midway, below=3pt]
    {$\mathcal F$: parameters of layers $1, \ldots, L-1$};
  \node[tag=teal, text width=3.25cm] (Tx) at (-0.6,-2.95)
    {input $\vx = \vh^{(0)} \in \R^{p_0}$\\
     on the sphere $S_R$,\\
     great circle $\gamma(s)$,\\
     cell $\Cell \subset \R^{p_0}$};
  \draw[pin=teal] (-0.25,-1.4) -- (-0.25,-2.95);
  \node[tag=red, text width=3.1cm] (Th) at (3.45,-2.95)
    {unit $j$ of unit set $L-1$:\\
     $h_j(s) := h^{(L-1)}_j(\gamma(s))$,\\
     $\vu_j^{\!\top}$: row $j$ of $\mA\,\Phi^{(L-2)}_\Cell$};
  \draw[pin=red] (hj.south) -- (hj.south |- Th.north);
  \node[tag=blue, text width=2.85cm] (TD) at (7.0,-2.95)
    {$\Delta_j = B_{1j} - B_{2j}$,\\
     $\Delta_0 = b^{(L)}_1 - b^{(L)}_2$};
  \draw[pin=blue] (e2) -- (e2 |- TD.north);
  \draw[pin=blue] (b2) -- (b2 |- TD.north);
  \node[tag=black, text width=2.6cm, anchor=west] (Tg) at (10.55, 0)
    {$g = f_1 - f_2$,\\
     $\mS(s)$: covariance\\
     of $(g(\gamma(s)), g'(s))$\\
     given $\mathcal F$};
  \draw[pin=black] (g) -- (Tg.west);
\end{tikzpicture}
\caption{The depth-$L$ network. Circles are units and each
box is a unit set; unit set $l$ holds $p_l$ units, and
$p_l$ is written above its box. Layer $l$ applies
$\mW^{(l)}$ and $\vb^{(l)}$, followed by ReLU for
$l \le L-1$, and maps unit set $l-1$ to unit set $l$. On
the cell $\Cell$ the activation patterns of unit sets
$1, \ldots, L-2$ are fixed, and layers $1, \ldots, L-2$
act as $\Phi^{(L-2)}_\Cell$. The highlighted unit $j$ and
its two output weights carry the quantities of
Appendix~\ref{app:crossing}.}
\label{fig:app_notation}
\end{figure}
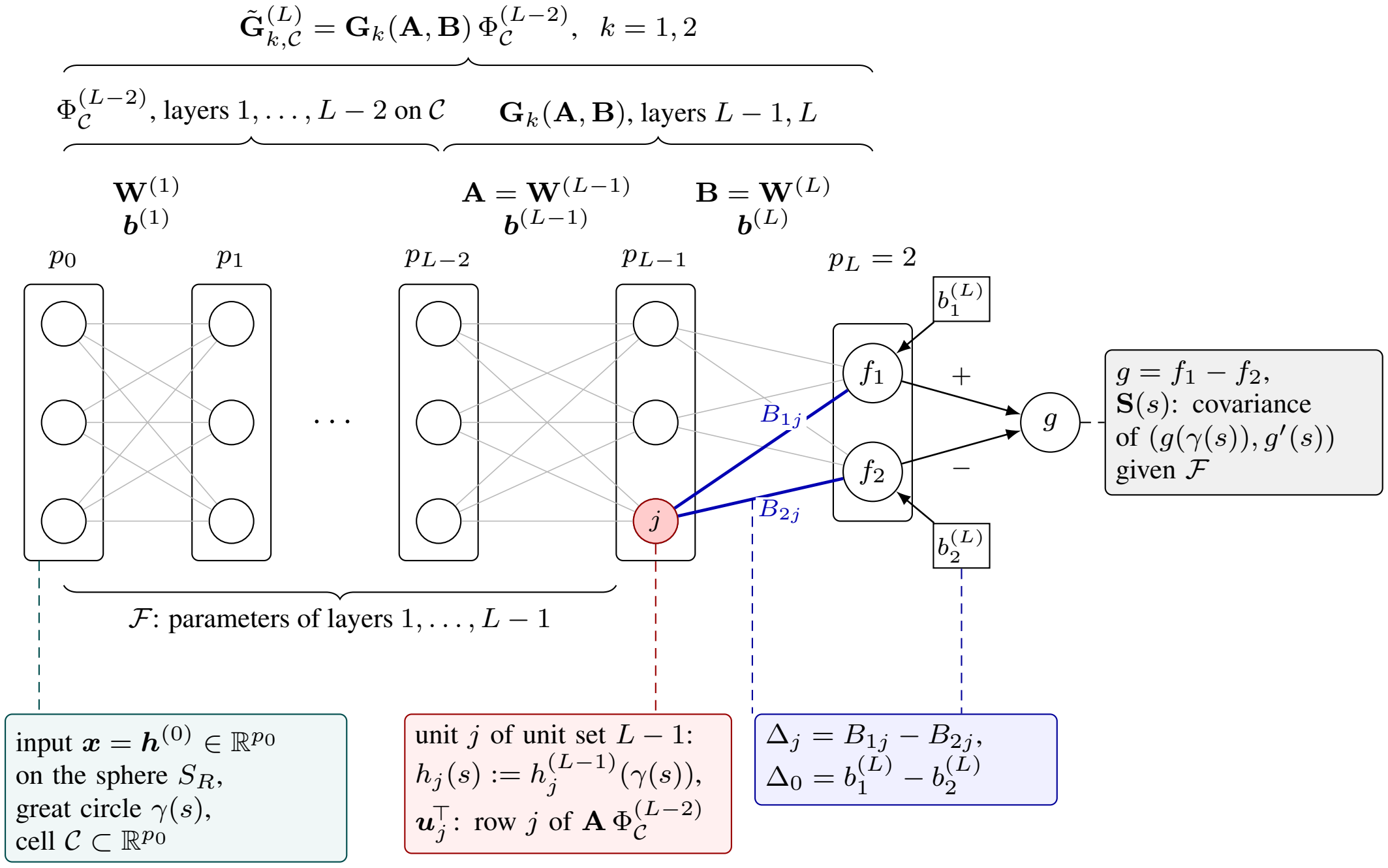

\begin{table}[p]
\centering
\caption{Main symbols used in the appendices.}
\label{tab:app_notation}
\footnotesize
\begin{tabular}{@{}l p{0.56\textwidth} l@{}}
\toprule
Symbol & Meaning & Defined in \\
\midrule
\multicolumn{3}{@{}l}{\emph{Network}} \\
$L$ & depth: layers $1, \ldots, L$, unit sets
  $0, \ldots, L$ & \eqref{eq:layer} \\
$p_l$ & width of unit set $l$; $p_L = 2$
  & \eqref{eq:layer} \\
$\vx = \vh^{(0)} \in \R^{p_0}$ & input & \eqref{eq:layer} \\
$\vh^{(l)},\ h^{(l)}_i$ & output of unit set $l$ and of
  its unit $i$ & \eqref{eq:layer} \\
$y^{(l)}_i$ & pre-activation of unit $i$ of unit set $l$
  & Section~\ref{app:cr_mean} \\
$\mW_E,\ \vz,\ z_a$ & $\mW_E = \mW^{(1)}$ in the inductive
  step, $\vz = \mW_E\vx$, $z_a + b^{(1)}_a = y^{(1)}_a$
  & \eqref{eq:app_D1} \\
$\mD,\ d_a$ & activation indicators of unit set $1$,
  $d_a = \mathbf{1}\{z_a > 0\}$ & \eqref{eq:app_D1} \\
$\mW^{(l)},\ \vb^{(l)}$ & weights and bias of layer $l$
  & \eqref{eq:layer}, \eqref{eq:init} \\
$f_1, f_2$ & the two output units & \eqref{eq:output} \\
$g := f_1 - f_2$ & decision function; the decision
  boundary is $\{g = 0\}$ & \eqref{eq:boundary},
  Appendix~\ref{app:crossing} \\
$(\mA, \mB)$ & $(\mW^{(L-1)}, \mW^{(L)})$
  & Section~\ref{sec:result} \\
$u^{+},\ u^{-}$ & $\max(u, 0)$ and $\max(-u, 0)$,
  entrywise on matrices (the main text writes $a^{+}, a^{-}$)
  & \eqref{eq:G_def} \\
\midrule
\multicolumn{3}{@{}l}{\emph{Cells and generators}} \\
$\Cell$ & set of inputs with a fixed sign pattern on unit
  sets $1, \ldots, L-2$ & Section~\ref{sec:result} \\
$\Phi^{(L-2)}_\Cell$ & linear map of layers
  $1, \ldots, L-2$ on $\Cell$, a matrix in
  $\R^{p_{L-2} \times p_0}$
  & \eqref{eq:Gtilde_def} \\
$\beta_{k,j}$ & generator coefficients built from
  column $j$ of $\mB$ & \eqref{eq:G_def}--\eqref{eq:G2_def} \\
$\mG_k$ & depth-$2$ generator matrices,
  $(\mG_k)_{ji} = \beta_{k,j} A_{ji}$ & \eqref{eq:G_def} \\
$\tilde\mG^{(L)}_{k,\Cell}$ & generators on $\Cell$,
  $\mG_k\, \Phi^{(L-2)}_\Cell$ & \eqref{eq:Gtilde_def} \\
$c^{(L)}_{k,j}$ & column covariance of row $j$ of
  $\tilde\mG^{(L)}_{k,\Cell}$ & \eqref{eq:app_decorrel} \\
$\vu_j^{\top},\ \nu_j$ & $\vu_j^{\top}$: row $j$ of
  $\mA\,\Phi^{(L-2)}_\Cell$; $\nu_j$: constant term of the
  pre-activation of unit $j$ of unit set $L-1$ in $\Cell$
  & Section~\ref{app:cr_setting} \\
\midrule
\multicolumn{3}{@{}l}{\emph{Ensemble quantities}} \\
$\sigma_l^2,\ \sigma_{b,l}^2$ & weight and bias variances
  of layer $l$ & \eqref{eq:init} \\
$\BdComp_L$ & boundary complexity, expected generator energy
  & \eqref{eq:GammaL_def} \\
$C_0$ & $\BdComp_2 = 2\sigma_1^2\sigma_2^2(1 + 1/\pi)$
  & \eqref{eq:main_base}, \eqref{eq:app_C0} \\
$q^{(l)}$ & pre-activation variance of a unit of unit set $l$
  & \eqref{eq:q_recursion}, Lemma~\ref{lem:cr_mean} \\
\midrule
\multicolumn{3}{@{}l}{\emph{Crossing quantities}} \\
$S_R,\ \gamma(s)$ & input sphere of radius $R$ and a great
  circle on it, parameterized by arc length
  & \eqref{eq:cr_circle} \\
$h_j(s)$ & $h^{(L-1)}_j(\gamma(s))$
  & Section~\ref{app:cr_setting} \\
$\Delta_j,\ \Delta_0$ & $B_{1j} - B_{2j}$ and
  $b^{(L)}_1 - b^{(L)}_2$ & \eqref{eq:cr_Delta} \\
$\mathcal F$ & parameters of layers $1, \ldots, L-1$
  & \eqref{eq:cr_F} \\
$N_\ell$ & number of crossings on an arc of length $\ell$
  & Section~\ref{app:cr_setting} \\
$\mS(s)$ & covariance of $(g(\gamma(s)), g'(s))$ given
  $\mathcal F$ & \eqref{eq:cr_S} \\
$r(\mS)$ & $\sqrt{\det\mS}/S_{11}$ & \eqref{eq:cr_r} \\
$\rho_{\mathrm{exact}}$ & expected number of crossings per
  unit length & \eqref{eq:cr_exact} \\
$\rho_L$ & estimate $\frac{1}{\pi} r(\E_{\mathcal F}[\mS])$
  & \eqref{eq:cr_rhoL_def} \\
$\lambda_0,\ \lambda_2$ & diagonal entries of
  $\E_{\mathcal F}[\mS]$ & \eqref{eq:cr_mean} \\
$\kappa(p_0)$ & constant in
  $\rho_L = \kappa(p_0)\sqrt{\BdComp_L/q^{(L)}}$
  & \eqref{eq:cr_rhoL} \\
$\delta$ & relative error $\rho_{\mathrm{exact}}/\rho_L - 1$
  & \eqref{eq:cr_delta} \\
$\mS^{(l)}$ & Gram matrix of $(h^{(l)}_i, h^{(l)\prime}_i)$
  over unit set $l$ & \eqref{eq:cr_layer_gram} \\
$\mathbf C^{(l)}$ & covariance of $(y^{(l)}_i, y^{(l)\prime}_i)$
  given layers $1, \ldots, l-1$ & \eqref{eq:cr_layer_C} \\
$p_{\min}$ & $\min_{1 \le l \le L-1} p_l$
  & Section~\ref{app:cr_error} \\
$\chi_l,\ \omega_l$ & share of $q^{(l)}$ from unit set
  $l-1$, share of $q^{(L)}$ from unit set $l$
  & \eqref{eq:cr_chi} \\
$V^{(l)}_{11}, V^{(l)}_{22}, V^{(l)}_{\times}, V^{(l)}_{12}$
  & normalized fourth moments of
  $(h^{(l)}_i, h^{(l)\prime}_i)$ & Section~\ref{app:cr_error} \\
$c_l$ & first-order coefficient of $\delta$ in $1/p_l$
  & \eqref{eq:cr_bias} \\
$Z_L$ & generator energy of one network,
  $\E[Z_L] = \BdComp_L$ & Section~\ref{app:cr_single} \\
$\hat\rho_L$ & estimate $\kappa(p_0)\sqrt{Z_L/q^{(L)}}$
  from one network & \eqref{eq:cr_rho_hat} \\
\bottomrule
\end{tabular}
\end{table}
\clearpage
\section{Proofs}\label{app:proof}

We recap the setup of Theorem~\ref{thm:main}. The
notation is collected in Section~\ref{app:notation}.

\paragraph{Architecture and ensemble.}
A fully connected feedforward network with $L$ layers has
unit sets $0, 1, \ldots, L$ of widths $p_0, p_1, \ldots, p_{L-1},
p_L$, where $p_L = 2$. Layer $l$
maps unit set $l-1$ to unit set $l$. Layers $1, \ldots, L-1$ apply
a ReLU activation \eqref{eq:layer}, so unit sets $1, \ldots, L-1$
are hidden, and layer $L$ is linear \eqref{eq:output}.
Weights and biases are drawn independently:
\begin{align}
W^{(l)}_{ij} \;\overset{\text{iid}}{\sim}\;
  \mathcal{N}\!\left(0,\; \frac{\sigma_l^2}{p_{l-1}}\right),
\qquad
b^{(l)}_i \;\overset{\text{iid}}{\sim}\;
  \mathcal{N}\!\left(0,\; \sigma_{b,l}^2\right),
\qquad l = 1,\, \ldots,\, L,
\end{align}
with $\sigma_l > 0$ and $\sigma_{b,l} \geq 0$
(cf.\ \eqref{eq:init}).

\paragraph{Last two layers.}
The last two weight matrices are
$\mA = \mW^{(L-1)} \in \R^{p_{L-1} \times p_{L-2}}$ and
$\mB = \mW^{(L)} \in \R^{2 \times p_{L-1}}$. The entries satisfy
$A_{ji} \sim \mathcal{N}(0,\, \sigma_{L-1}^2 / p_{L-2})$ and
$B_{kj} \sim \mathcal{N}(0,\, \sigma_L^2 / p_{L-1})$, all independent.

\paragraph{Positive and negative parts.}
For $u \in \R$, set $u^{+} := \max(u,\,0)$ and
$u^{-} := \max(-u,\,0)$; then $u = u^{+} - u^{-}$ and
$|u| = u^{+} + u^{-}$. Applying $(\cdot)^{\pm}$ entrywise to
$\mB$, define the generator coefficients
\begin{align}
\beta_{1,j} &:= B_{1j}^{+} + B_{2j}^{-}, \\
\beta_{2,j} &:= B_{2j}^{+} + B_{1j}^{-},
\qquad j = 1,\, \ldots,\, p_{L-1}.
\end{align}
Each $\beta_{k,j} \geq 0$ is built from column $j$ of $\mB$ alone.
The zonotope generator matrices are then
$(\mG_k)_{ji} := \beta_{k,j}\, A_{ji}$,\; $\mG_k \in \R^{p_{L-1} \times p_{L-2}}$,\; $k = 1, 2$,
as in \eqref{eq:G_def}--\eqref{eq:G2_def}.

\paragraph{Main theorem (restated).}
For a network ensemble as above,
\begin{align}
\BdComp_2
\;=\; 2\,\sigma_1^2\,\sigma_2^2\!\left(1 + \frac{1}{\pi}\right),
\qquad
\BdComp_{L+1}
\;=\; \frac{\sigma_{\text{New}}^2}{2}\, \BdComp_L
\quad (L \geq 2),
\end{align}
where $\sigma_{\text{New}}^2$ is the variance of a layer prepended
at the input (cf.\ the footnote to \eqref{eq:main_step}); iterating
gives the closed form
\begin{align}
\BdComp_L
\;=\; 8\!\left(1 + \frac{1}{\pi}\right)
   \prod_{l=1}^{L} \frac{\sigma_l^2}{2},
\end{align}
where
\begin{align}
\BdComp_L
\;:=\; \E_{\Cell, \mW^{(1)}, \ldots, \mW^{(L)}, \vb}\!\left[\,
  \Fro{\tilde\mG^{(L)}_{1,\Cell}}^2
+ \Fro{\tilde\mG^{(L)}_{2,\Cell}}^2
\,\right]
\end{align}
is the cell-aware boundary complexity of \eqref{eq:GammaL_def}.
The cell-aware generators $\tilde\mG^{(L)}_{k,\Cell} \in
\R^{p_{L-1} \times p_0}$ are
$\tilde\mG^{(L)}_{k,\Cell}(\mA, \mB, \Phi^{(L-2)}_\Cell)
:= \mG_k(\mA, \mB)\, \Phi^{(L-2)}_\Cell$, with
$\mG_k$ the depth-$2$ generator of the last two layers
\eqref{eq:G_def}--\eqref{eq:G2_def} and
$\Phi^{(L-2)}_\Cell \in \R^{p_{L-2} \times p_0}$ the linear map
realized by the first $L-2$ layers on the cell $\Cell$. The
expectation is jointly over all random weights, the bias
$\vb := (\vb^{(1)}, \ldots, \vb^{(L)})$, and the cell $\Cell$
(determined by the lower-layer weights and the input $\vx$).

\paragraph{Strategy of the proof.}
The argument is an induction on $L$. The inductive invariant
strengthens the closed-form identity into a column-covariance
statement: for every input $\vx \in \R^{p_0}$ and every cell
$\Cell$ containing $\vx$,
\begin{align}\label{eq:app_decorrel}
  \E\!\left[\, \tilde\mG^{(L)}_{k,\Cell;\, j i}\,
                  \tilde\mG^{(L)}_{k,\Cell;\, j i'} \,\right]
  \;=\; c^{(L)}_{k,j}\, \delta_{i i'},
  \quad
  i, i' \in \{1, \ldots, p_0\},\;
  j \in \{1, \ldots, p_{L-1}\},
\end{align}
for a constant $c^{(L)}_{k,j} \geq 0$. The expectation is over
all random weights, biases, and cells consistent with $\vx$.
The base case ($L = 2$, \S\ref{app:base}) verifies
\eqref{eq:app_decorrel} and reads off
$c^{(2)}_{k,j} = \sigma_1^2 \sigma_2^2 (1 + 1/\pi)/(p_0 p_1)$,
giving $\BdComp_2 = C_0$. The inductive step
(\S\ref{app:recursion}) treats the depth-$(L+1)$ network with
input width $p_0$ as layer~$1$ (weight variance $\sigma_1^2$,
output width $p_1$) followed by a depth-$L$ sub-network of
input width $p_1$, and propagates \eqref{eq:app_decorrel} to
depth $L+1$ with constant $c^{(L+1)}_{k,j} = (p_1\, \sigma_1^2
/(2 p_0))\, c^{(L)}_{k,j}$. The factor $1/p_0$ comes from the
fan-in normalization $\sigma_1^2/p_0$ of the prepended layer's
weights, and the factor $p_1$ from the sum over the inner index
$a \in \{1, \ldots, p_1\}$ that the inductive hypothesis collapses
via $\delta_{a a'}$. Summing
diagonal entries,
$\BdComp_{L+1} = \sum_{k,j} p_0\, c^{(L+1)}_{k,j} =
(\sigma_1^2/2) \sum_{k,j} p_1\, c^{(L)}_{k,j} = (\sigma_1^2/2)\,
\BdComp_L$, the width factors cancelling. Iterating yields the
closed form (\S\ref{app:closed_form}). Bias invariance
(\S\ref{app:bias}) shows that the same inductive step goes
through with $\mathbf{1}\{z_a > 0\}$ replaced by $\mathbf{1}\{z_a +
b_a > 0\}$, with the cross-moment $\E[d_a (\mW_E)_{a t}(\mW_E)_{a
t'}]$ unchanged.

\subsection{Base case: $\BdComp_2 = C_0$ and the column-covariance identity}\label{app:base}

At $L = 2$ the network has the two layers $\mA := \mW^{(1)}$
and $\mB := \mW^{(2)}$; there are no lower layers, the cell map
$\Phi^{(0)}_\Cell$ is the identity on $\R^{p_0}$, and the
cell-aware generator coincides with the depth-$2$ generator,
$\tilde\mG^{(2)}_{k,\Cell} = \mG_k(\mA, \mB) \in \R^{p_1 \times p_0}$,
$(\mG_k)_{ji} = \beta_{k,j}\, A_{ji}$ with
$\beta_{1,j} = B_{1j}^{+} + B_{2j}^{-}$,
$\beta_{2,j} = B_{2j}^{+} + B_{1j}^{-}$
(\citealp{Zhang2018tropical, Alfarra2022}, recalled in
\eqref{eq:G_def}--\eqref{eq:G2_def}). $\beta_{k,j}$ depends on
$\mB$ alone, $A_{ji}$ on $\mA$ alone, and $\mA \perp \mB$; the
biases $\vb^{(1)}, \vb^{(2)}$ do not enter $\beta_{k,j}$ or
$A_{ji}$.

\paragraph{Column-covariance identity.}
Fix $k \in \{1, 2\}$, $j \in \{1, \ldots, p_1\}$, and
$i, i' \in \{1, \ldots, p_0\}$. Then
\begin{align}\label{eq:app_basecov}
\E\!\big[\, (\mG_k)_{ji}\, (\mG_k)_{ji'} \,\big]
\;=\; \E_\mB[\beta_{k,j}^2] \cdot \E_\mA[A_{ji}\, A_{ji'}].
\end{align}
The right-hand factors are computed in turn.

The entries of $\mA$ are i.i.d.\ $\mathcal{N}(0, \sigma_1^2/p_0)$, so
\begin{align}\label{eq:app_baseA}
\E_\mA[A_{ji}\, A_{ji'}]
\;=\; \frac{\sigma_1^2}{p_0}\, \delta_{i i'}.
\end{align}

For $\E_\mB[\beta_{k,j}^2]$, set
$\sigma^2 := \sigma_2^2/p_1$ and write $u := B_{1j}$,
$v := B_{2j}$, both i.i.d.\ $\mathcal{N}(0, \sigma^2)$. The
half-normal identities
\begin{align}\label{eq:halfnormal}
\E[u^{+}] = \E[u^{-}] = \frac{\sigma}{\sqrt{2\pi}},
\qquad
\E[(u^{+})^2] = \E[(u^{-})^2] = \frac{\sigma^2}{2},
\end{align}
combined with $u \perp v$ give
\begin{align}\label{eq:beta1_sq}
\E[\beta_{1,j}^2]
&\;=\; \E[(u^{+})^2] + 2\, \E[u^{+}]\, \E[v^{-}] + \E[(v^{-})^2]
\nonumber\\
&\;=\; \frac{\sigma^2}{2}\,+\, \frac{\sigma^2}{\pi}\,+\, \frac{\sigma^2}{2}
\;=\; \frac{\sigma_2^2}{p_1}\!\left(1 + \frac{1}{\pi}\right);
\end{align}
swapping $u \leftrightarrow v$ gives the identical value for
$\E[\beta_{2,j}^2]$. Substituting \eqref{eq:app_baseA} and
\eqref{eq:beta1_sq} into \eqref{eq:app_basecov}:
\begin{align}\label{eq:app_basecov_value}
\E\!\big[\, (\mG_k)_{ji}\, (\mG_k)_{ji'} \,\big]
\;=\; c^{(2)}_{k,j}\, \delta_{i i'},
\qquad
c^{(2)}_{k,j} \;=\; \frac{\sigma_1^2\, \sigma_2^2 \!\left(1 + 1/\pi\right)}{p_0\, p_1}.
\end{align}
The constant $c^{(2)}_{k,j}$ is the same for every $k$ and every
$j$, and is independent of $i$, of $\Cell$ (the only cell at
$L = 2$ is $\R^{p_0}$), and of the input $\vx$. This establishes
the inductive invariant \eqref{eq:app_decorrel} at $L = 2$.

\paragraph{From the column-covariance identity to $C_0$.}
$\BdComp_2$ is the sum of the diagonal entries of \eqref{eq:app_basecov_value}:
\begin{align}\label{eq:app_C0}
\BdComp_2
&\;=\; \sum_{k=1}^{2} \sum_{j=1}^{p_1} \sum_{i=1}^{p_0}
       \E\!\big[\, (\mG_k)_{ji}^2 \,\big]
\;=\; \sum_{k=1}^{2} \sum_{j=1}^{p_1} \sum_{i=1}^{p_0}
       c^{(2)}_{k,j}
\notag\\
&\;=\; 2 \, p_0 \, p_1 \cdot \frac{\sigma_1^2\, \sigma_2^2 \!\left(1 + 1/\pi\right)}{p_0\, p_1}
\;=\; 2\, \sigma_1^2\, \sigma_2^2\!\left(1 + \frac{1}{\pi}\right)
\;=\; C_0,
\end{align}
the value asserted in Theorem~\ref{thm:main}. Both widths $p_0$
and $p_1$ have cancelled.

\subsection{Inductive step: prepending one layer}\label{app:recursion}

\subsubsection*{Setup}

\begin{figure}[ht]
\centering
\begin{tikzpicture}[
  x=1cm, y=1cm,
  unit/.style={circle, draw, minimum size=4.5mm, inner sep=0pt},
  uset/.style={rectangle, draw, rounded corners=2pt,
    minimum width=8mm, inner sep=0pt},
  conn/.style={gray!60, line width=0.3pt},
  lab/.style={font=\footnotesize, align=center},
  br/.style={decorate, decoration={brace, amplitude=4pt}},
  brm/.style={decorate, decoration={brace, mirror, amplitude=4pt}}]
  \fill[gray!15, rounded corners=3pt] (-0.75,-1.55) rectangle (2.75,2.45);
  \node[lab] at (1, 2.2) {prepended};
  \foreach \c/\xx in {0/0, 1/2, 2/4, 3/7, 4/9}{
    \foreach \r/\yy in {1/1, 2/0, 3/-1}{
      \node[unit, fill=white] (u\c\r) at (\xx,\yy) {};
    }
    \draw[rounded corners=2pt] (\xx-0.4,-1.4) rectangle (\xx+0.4,1.4);
  }
  \foreach \r/\yy in {1/0.5, 2/-0.5}{
    \node[unit, fill=white] (u5\r) at (11,\yy) {};
  }
  \draw[rounded corners=2pt] (10.6,-0.9) rectangle (11.4,0.9);
  \foreach \a/\b in {0/1, 1/2, 3/4}{
    \foreach \i in {1,2,3}{
      \foreach \j in {1,2,3}{
        \draw[conn] (u\a\i) -- (u\b\j);
      }
    }
  }
  \foreach \i in {1,2,3}{
    \foreach \j in {1,2}{
      \draw[conn] (u4\i) -- (u5\j);
    }
  }
  \node at (5.5, 0) {$\cdots$};
  \node[lab] at (1, 1.75) {layer $1$\\$\mW_E = \mW^{(1)}$};
  \node[lab] at (3, 1.75) {layer $2$\\$\mW^{(2)}$};
  \node[lab] at (8, 1.75) {layer $L$\\$\mA = \mW^{(L)}$};
  \node[lab] at (10, 1.75) {layer $L+1$\\$\mB = \mW^{(L+1)}$};
  \node[lab] at (0, -1.85) {$\vx \in \R^{p_0}$};
  \node[lab] at (2, -1.85) {$p_1$; pattern $\mD$};
  \node[lab] at (4, -1.85) {$p_2$};
  \node[lab] at (7, -1.85) {$p_{L-1}$};
  \node[lab] at (9, -1.85) {$p_L$};
  \node[lab] at (11, -1.85) {$p_{L+1} = 2$};
  \draw[br] (2, 2.7) -- (11, 2.7)
    node[lab, midway, above=3pt]
    {depth-$L$ sub-network, layers $2, \ldots, L+1$};
  \draw[brm] (2, -2.2) -- (6.95, -2.2)
    node[lab, midway, below=3pt]
    {$\Phi^{(L-2)}_{\mathrm{sub},\, \Cell_{\mathrm{sub}}}$,
     layers $2, \ldots, L-1$};
  \draw[brm] (7.05, -2.2) -- (11, -2.2)
    node[lab, midway, below=3pt]
    {$\mG_k(\mA, \mB)$, layers $L, L+1$};
  \draw[brm] (0, -3.1) -- (7, -3.1)
    node[lab, midway, below=3pt]
    {$\Phi^{(L-1)}_{\Cell'}$, layers $1, \ldots, L-1$};
\end{tikzpicture}
\caption{The depth-$(L+1)$ network of the inductive step.
Circles are units and each box is a unit set; unit set $l$
holds $p_l$ units. Layer $l$ denotes the $l$-th processing
step, in which $\mW^{(l)}$ and $\vb^{(l)}$, followed by
ReLU for $l \le L$, map unit set $l-1$ to unit set $l$. The network thus has
$L+1$ layers and $L+2$ unit sets. The shaded layer~$1$ is
the layer prepended in this step, and layers
$2, \ldots, L+1$ form the depth-$L$ sub-network. On a cell
$\Cell'$ the activation patterns of unit sets
$1, \ldots, L-1$ are fixed, whereas the pattern of unit
set $L$ is not fixed and is accounted for by the
generators $\mG_k$.}
\label{fig:app_layers}
\end{figure}
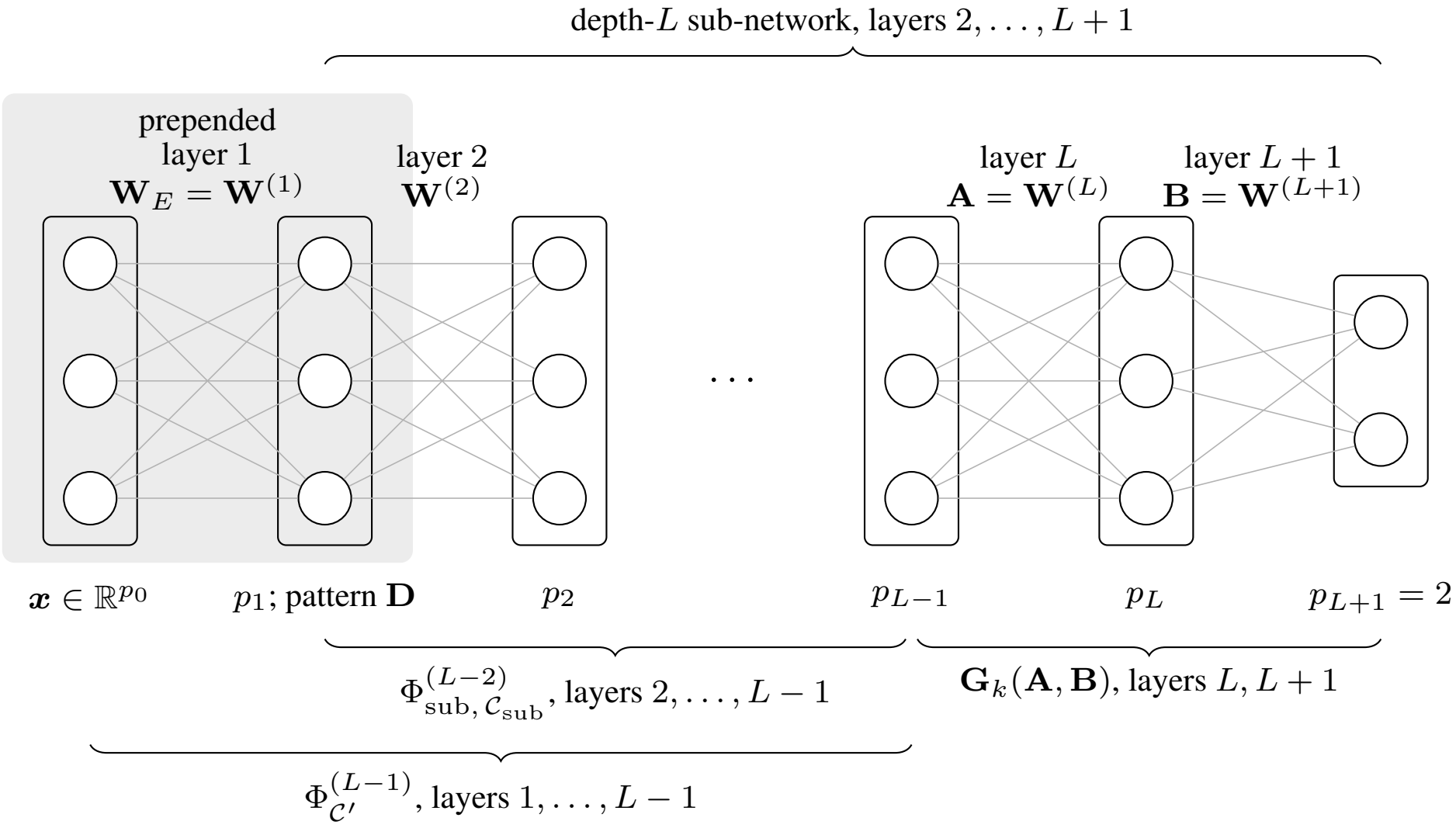

Consider a depth-$(L+1)$ network with $L+1$ layers and
unit sets $0, \ldots, L+1$ of widths $p_0, p_1, \ldots,
p_{L+1} = 2$ and weight variances $(\sigma_l)_{l=1}^{L+1}$.
The network of Figure~\ref{fig:app_layers} is the
depth-$L$ network of Figure~\ref{fig:app_notation} with
one layer prepended at the input, so layer $l$ of the
depth-$L$ network becomes layer $l+1$. Write
the layer~$1$ weight matrix as $\mW_E := \mW^{(1)} \in \R^{p_1
\times p_0}$, with entries
$(\mW_E)_{a s} \overset{\text{iid}}{\sim}
\mathcal{N}(0,\, \sigma_1^2/p_0)$, $a \in \{1, \ldots, p_1\}$,
$s \in \{1, \ldots, p_0\}$. Layer 1 is the layer being prepended
in this step, so its variance $\sigma_1^2$ is the
$\sigma_{\text{New}}^2$ of \eqref{eq:main_step}. For an input $\vx \in \R^{p_0}$, the
preactivation of unit set~$1$ is
$\vz := \mW_E\, \vx \in \R^{p_1}$, with components
$z_a = (\mW_E)_{a,:}\cdot \vx$, so that
$z_a + b^{(1)}_a = y^{(1)}_a$. Set
\begin{align}\label{eq:app_D1}
\mD := \diag(d_1, \ldots, d_{p_1}) \in \R^{p_1 \times p_1},
\qquad
d_a := \mathbf{1}\{z_a > 0\},
\end{align}
so that the output of unit set~$1$ within its activation
cell is
$\mD\, \mW_E\, \vx \in \R^{p_1}$.

Layers $2, \ldots, L+1$ of the depth-$(L+1)$ network form a
\emph{depth-$L$ sub-network} of widths $p_1, p_2, \ldots, p_{L+1}$
and weight variances $(\sigma_l)_{l=2}^{L+1}$, fed input
$\mD\, \mW_E\, \vx$. We index this sub-network's quantities by
``$\mathrm{sub}$''. Its last two layers are $\mA = \mW^{(L)}$
($p_L \times p_{L-1}$) and $\mB = \mW^{(L+1)}$ ($p_{L+1} \times
p_L = 2 \times p_L$); its depth-$2$ generators
$\mG_k(\mA, \mB) \in \R^{p_L \times p_{L-1}}$ are unchanged from
\eqref{eq:G_def}--\eqref{eq:G2_def}, and its cell-aware depth-$L$
generator at sub-network cell $\Cell_{\mathrm{sub}}$ is
\begin{align}\label{eq:app_Gsub}
\tilde\mG^{(L)}_{\mathrm{sub},\, k,\, \Cell_{\mathrm{sub}}}
\;:=\; \mG_k(\mA, \mB)\, \Phi^{(L-2)}_{\mathrm{sub},\,
\Cell_{\mathrm{sub}}}
\;\in\; \R^{p_L \times p_1},
\end{align}
where $\Phi^{(L-2)}_{\mathrm{sub},\, \Cell_{\mathrm{sub}}}
\in \R^{p_{L-1} \times p_1}$ is the linear map of layers $2,
\ldots, L-1$ of the depth-$(L+1)$ network on
$\Cell_{\mathrm{sub}}$.

\paragraph{Decomposition of $\Phi^{(L-1)}$.}
The first $L-1$ layers of the depth-$(L+1)$ network are layer~$1$
followed by layers $2, \ldots, L-1$.
Within a cell $\Cell'$ of
the depth-$(L+1)$ network, layer~$1$ acts as $\mD\, \mW_E$ and
layers $2, \ldots, L-1$ act as a linear transform
$\Phi^{(L-2)}_{\mathrm{sub},\, \Cell_{\mathrm{sub}}}$.
The
$\Cell_{\mathrm{sub}}$ is a cell in the input space
$\R^{p_1}$ of the depth-$L$ sub-network, where the activation
patterns of unit sets $2, \ldots, L-1$ remain the same.
Here $\Cell'$ is a set of inputs on which the activation
patterns of unit sets $1, \ldots, L-1$ are constant. The pattern
of unit set $1$ fixes $\mD$ on $\Cell'$. The patterns of unit sets
$2, \ldots, L-1$ fix the sub-network cell that contains
$\mD\, \mW_E\, \vx$, so this cell is the same $\Cell_{\mathrm{sub}}$
for every $\vx \in \Cell'$.

Composition gives
\begin{align}\label{eq:app_PhiL1}
\Phi^{(L-1)}_{\Cell'}
\;=\; \Phi^{(L-2)}_{\mathrm{sub},\, \Cell_{\mathrm{sub}}}
       \cdot \mD\, \mW_E
\;\in\; \R^{p_{L-1} \times p_0},
\end{align}
and therefore
\begin{align}\label{eq:app_Gtilde}
\tilde\mG^{(L+1)}_{k,\Cell'}
\;=\; \mG_k\, \Phi^{(L-1)}_{\Cell'}
\;=\; \tilde\mG^{(L)}_{\mathrm{sub},\, k,\, \Cell_{\mathrm{sub}}}
       \cdot \mD\, \mW_E
\;\in\; \R^{p_L \times p_0}.
\end{align}
\eqref{eq:app_Gtilde} is the recursion in cell-aware generators:
the depth-$(L+1)$ generator equals the depth-$L$ generator of the
sub-network, right-multiplied by the layer-$1$ linear map $\mD\,
\mW_E$.

\paragraph{Inductive hypothesis.}
Assume the column-covariance identity \eqref{eq:app_decorrel}
holds at depth $L$ for the sub-network: for every input
$\vy \in \R^{p_1}$ to the sub-network and every cell
$\Cell_{\mathrm{sub}}$ containing $\vy$, and for all
$j \in \{1, \ldots, p_L\}$ and $a, a' \in \{1, \ldots, p_1\}$,
\begin{align}\label{eq:app_IH}
\E\!\left[\,
  \tilde\mG^{(L)}_{\mathrm{sub},\, k,\, \Cell_{\mathrm{sub}};\, j a}\,
  \tilde\mG^{(L)}_{\mathrm{sub},\, k,\, \Cell_{\mathrm{sub}};\, j a'}
\,\right]
\;=\; c^{(L)}_{k,j}\, \delta_{a a'},
\end{align}
where the expectation is over the sub-network's weights, biases,
and the cell $\Cell_{\mathrm{sub}}$ consistent with $\vy$, and
$c^{(L)}_{k,j}$ depends on $(k, j)$ alone. The base case
\eqref{eq:app_basecov_value} shows \eqref{eq:app_IH} holds at
$L = 2$.

\paragraph{Independence of the two stochastic groups.}
$\tilde\mG^{(L)}_{\mathrm{sub}}$ depends on the sub-network's
weights $(\mW^{(2)}, \ldots, \mW^{(L+1)})$, biases $(\vb^{(2)},
\ldots, \vb^{(L+1)})$, and on $\Cell_{\mathrm{sub}}$ (which is
determined by these weights and the sub-network's input $\mD\,
\mW_E\, \vx$). The pair $(\mW_E, \mD)$ depends on $\mW_E$ and
$\vx$ alone, with $\mW_E$ independent of all sub-network weights
and biases. Hence, conditional on the sub-network's input
$\mD\, \mW_E\, \vx$ being fixed, $\tilde\mG^{(L)}_{\mathrm{sub}}$
and $(\mW_E, \mD)$ are conditionally independent.

\subsubsection*{Squared norm of $\tilde\mG^{(L+1)}_{k,\Cell'}$ as a triple sum}

Write $\mathbf{H} := \tilde\mG^{(L)}_{\mathrm{sub},\, k,\,
\Cell_{\mathrm{sub}}} \in \R^{p_L \times p_1}$ and
$\mathbf{M} := \mD\, \mW_E \in \R^{p_1 \times p_0}$, so
$\tilde\mG^{(L+1)}_{k,\Cell'} = \mathbf{H}\, \mathbf{M}$. Expand
the Frobenius norm:
\begin{align}
\Fro{\mathbf{H}\, \mathbf{M}}^2
&\;=\; \sum_{j=1}^{p_L} \sum_{s=1}^{p_0}
       (\mathbf{H}\, \mathbf{M})_{j s}^2
\;=\; \sum_{j=1}^{p_L} \sum_{s=1}^{p_0}
       \!\left(\, \sum_{a=1}^{p_1} \mathbf{H}_{j a}\, \mathbf{M}_{a s}
       \,\right)^{\!2}
\nonumber\\
&\;=\; \sum_{j=1}^{p_L} \sum_{s=1}^{p_0}
       \sum_{a=1}^{p_1} \sum_{a'=1}^{p_1}
       \mathbf{H}_{j a}\, \mathbf{H}_{j a'}\,
       \mathbf{M}_{a s}\, \mathbf{M}_{a' s}
\nonumber\\
&\;=\; \sum_{j=1}^{p_L}
       \sum_{a=1}^{p_1} \sum_{a'=1}^{p_1}
       \mathbf{H}_{j a}\, \mathbf{H}_{j a'}\,
       \sum_{s=1}^{p_0} \mathbf{M}_{a s}\, \mathbf{M}_{a' s},
\label{eq:app_expand}
\end{align}
and substitute $\mathbf{M}_{a s} = d_a\, (\mW_E)_{a s}$,
$d_a^2 = d_a$:
\begin{align}\label{eq:app_expand_sub}
\Fro{\tilde\mG^{(L+1)}_{k,\Cell'}}^2
\;=\; \sum_{j=1}^{p_L}
      \sum_{a=1}^{p_1} \sum_{a'=1}^{p_1}
      \tilde\mG^{(L)}_{\mathrm{sub},\, k;\, j a}\,
      \tilde\mG^{(L)}_{\mathrm{sub},\, k;\, j a'}\,
      d_a\, d_{a'}\,
      \langle (\mW_E)_{a,:},\, (\mW_E)_{a',:} \rangle,
\end{align}
where the cell subscripts on $\tilde\mG^{(L)}_{\mathrm{sub}}$ are
suppressed for brevity.

\subsubsection*{Conditional column-covariance of $\tilde\mG^{(L+1)}$}

Compute $\E[\tilde\mG^{(L+1)}_{k,\Cell';\, j t}\,
\tilde\mG^{(L+1)}_{k,\Cell';\, j t'}]$ for $j \in \{1, \ldots,
p_L\}$ and $t, t' \in \{1, \ldots, p_0\}$. Expanding
$\tilde\mG^{(L+1)}_{k,\Cell';\, j t} = \sum_{a=1}^{p_1}
\tilde\mG^{(L)}_{\mathrm{sub},\, k;\, j a}\, d_a\, (\mW_E)_{a t}$,
\begin{align}
\E\!\left[\, \tilde\mG^{(L+1)}_{k,\Cell';\, j t}\,
   \tilde\mG^{(L+1)}_{k,\Cell';\, j t'} \,\right]
&\;=\; \sum_{a=1}^{p_1} \sum_{a'=1}^{p_1}
       \E\!\left[\,
         \tilde\mG^{(L)}_{\mathrm{sub},\, k;\, j a}\,
         \tilde\mG^{(L)}_{\mathrm{sub},\, k;\, j a'}\,
         d_a\, d_{a'}\, (\mW_E)_{a t}\, (\mW_E)_{a' t'}
       \,\right].
\label{eq:app_step_pair}
\end{align}
Conditional on $(\mW_E, \vx)$, the sub-network's input
$\mD\, \mW_E\, \vx$ is fixed, the factors $d_a, d_{a'},
(\mW_E)_{a t}, (\mW_E)_{a' t'}$ are deterministic, and
$\tilde\mG^{(L)}_{\mathrm{sub}}$ is conditionally independent of
$(\mW_E, \mD)$ with conditional column-covariance
\eqref{eq:app_IH}:
\begin{align}\label{eq:app_step_cond}
\E\!\left[\,
  \tilde\mG^{(L)}_{\mathrm{sub},\, k;\, j a}\,
  \tilde\mG^{(L)}_{\mathrm{sub},\, k;\, j a'}
  \,\Big|\,
  \mW_E,\, \vx
\right]
\;=\; c^{(L)}_{k,j}\, \delta_{a a'}.
\end{align}
Substituting \eqref{eq:app_step_cond} into \eqref{eq:app_step_pair}
collapses the double sum over $a, a'$ to a single sum over $a$:
\begin{align}\label{eq:app_step_collapsed}
\E\!\left[\, \tilde\mG^{(L+1)}_{k,\Cell';\, j t}\,
   \tilde\mG^{(L+1)}_{k,\Cell';\, j t'} \,\right]
\;=\; c^{(L)}_{k,j} \sum_{a=1}^{p_1}
      \E\!\left[\, d_a\, (\mW_E)_{a t}\, (\mW_E)_{a t'} \,\right].
\end{align}

\subsubsection*{The cross-moment $\E[d_a\, (\mW_E)_{a t}\, (\mW_E)_{a t'}]$}

Section~\ref{sec:proofs} obtains this cross-moment from
the sign flip $(\mW_E)_{a,:} \mapsto -(\mW_E)_{a,:}$,
which maps $d_a$ to $1 - d_a$ and leaves
$(\mW_E)_{at}(\mW_E)_{at'}$ unchanged. Here we verify it
by direct computation.

Fix $a$, $t$, $t'$. Decompose $(\mW_E)_{a,:} \in \R^{p_0}$ into
its components parallel and orthogonal to $\hat\vx :=
\vx/\twonorm{\vx}$: with
$z_a = (\mW_E)_{a,:}\cdot \vx$,
\begin{align}\label{eq:app_perp}
(\mW_E)_{a,:} \;=\; \frac{z_a}{\twonorm{\vx}}\, \hat\vx
\;+\; \vw_\perp,
\qquad
\vw_\perp\, :=\, (\mW_E)_{a,:} - \frac{z_a}{\twonorm{\vx}}\, \hat\vx.
\end{align}
Coordinatewise, $(\mW_E)_{a t} = (z_a/\twonorm{\vx})\, \hat x_t +
(\vw_\perp)_t$. The pair $((\mW_E)_{a,:}\cdot \hat\vx, \vw_\perp)$
is jointly Gaussian, and
$\mathrm{Cov}((\mW_E)_{a,:}\cdot \hat\vx, (\vw_\perp)_t) = 0$ by
direct computation, so $z_a \perp \vw_\perp$. Marginal variances:
$z_a \sim \mathcal{N}(0, \sigma_z^2)$ with $\sigma_z^2 :=
\sigma_1^2 \twonorm{\vx}^2/p_0$, and the entries of $\vw_\perp$
have covariance $\mathrm{Cov}((\vw_\perp)_t, (\vw_\perp)_{t'}) =
(\sigma_1^2/p_0)\, (\delta_{t t'} - \hat x_t\, \hat x_{t'})$.
Since $d_a = \mathbf{1}\{z_a > 0\}$ depends only on $z_a$, also
$d_a \perp \vw_\perp$.

Expand $(\mW_E)_{a t}\, (\mW_E)_{a t'}$:
\begin{align}\label{eq:app_cross_expand}
(\mW_E)_{a t}\, (\mW_E)_{a t'}
&\;=\; \frac{z_a^2}{\twonorm{\vx}^2}\, \hat x_t\, \hat x_{t'}
\;+\; \frac{z_a}{\twonorm{\vx}}\,\big(\hat x_t\, (\vw_\perp)_{t'}
                                     + \hat x_{t'}\, (\vw_\perp)_t\big)
\;+\; (\vw_\perp)_t\, (\vw_\perp)_{t'}.
\end{align}
Multiplying by $d_a$ and taking expectation, term by term:

\textit{(i)} Symmetry of $z_a$ gives
$\E[d_a\, z_a^2] = \E[z_a^2\, \mathbf{1}\{z_a > 0\}]
= \tfrac{1}{2}\, \E[z_a^2] = \sigma_z^2/2$, hence
\begin{align*}
\E\!\left[\, d_a\, \frac{z_a^2}{\twonorm{\vx}^2}\,
   \hat x_t\, \hat x_{t'} \,\right]
\;=\; \hat x_t\, \hat x_{t'}\, \frac{\sigma_z^2}{2\twonorm{\vx}^2}
\;=\; \hat x_t\, \hat x_{t'}\, \frac{\sigma_1^2}{2 p_0}.
\end{align*}

\textit{(ii)} The two cross terms factor as $\E[d_a\, z_a]
\cdot \E[(\vw_\perp)_t]$ and $\E[d_a\, z_a] \cdot
\E[(\vw_\perp)_{t'}]$ by $d_a, z_a \perp \vw_\perp$, and
$\E[(\vw_\perp)_t] = 0$, so both vanish.

\textit{(iii)} $d_a \perp \vw_\perp$ and $P(d_a = 1) = 1/2$ give
\begin{align*}
\E\!\left[\, d_a\, (\vw_\perp)_t\, (\vw_\perp)_{t'} \,\right]
\;=\; \tfrac{1}{2}\,
       \E\!\left[\, (\vw_\perp)_t\, (\vw_\perp)_{t'} \,\right]
\;=\; \frac{\sigma_1^2}{2 p_0}\,
       (\delta_{t t'} - \hat x_t\, \hat x_{t'}).
\end{align*}

Adding \textit{(i)}, \textit{(ii)}, \textit{(iii)}:
\begin{align}\label{eq:app_dWW}
\E\!\left[\, d_a\, (\mW_E)_{a t}\, (\mW_E)_{a t'} \,\right]
\;=\; \frac{\sigma_1^2}{2 p_0}\, \hat x_t\, \hat x_{t'}
\;+\; \frac{\sigma_1^2}{2 p_0}\,
      (\delta_{t t'} - \hat x_t\, \hat x_{t'})
\;=\; \frac{\sigma_1^2}{2 p_0}\, \delta_{t t'},
\end{align}
the $\hat x_t\, \hat x_{t'}$ terms cancelling. The
right-hand side is independent of $a$ and of $\vx$.

\subsubsection*{Conclusion of the inductive step}

Substituting \eqref{eq:app_dWW} into \eqref{eq:app_step_collapsed}:
\begin{align}\label{eq:app_decorrel_step}
\E\!\left[\, \tilde\mG^{(L+1)}_{k,\Cell';\, j t}\,
   \tilde\mG^{(L+1)}_{k,\Cell';\, j t'} \,\right]
\;=\; c^{(L)}_{k,j}\, \sum_{a=1}^{p_1} \frac{\sigma_1^2}{2 p_0}\,
      \delta_{t t'}
\;=\; c^{(L+1)}_{k,j}\, \delta_{t t'},
\qquad
c^{(L+1)}_{k,j} \;:=\; \frac{p_1\, \sigma_1^2}{2 p_0}\,
      c^{(L)}_{k,j}.
\end{align}
The right-hand side has the form $c^{(L+1)}_{k,j}\, \delta_{t
t'}$ with $c^{(L+1)}_{k,j}$ depending on $(k, j)$ only, so
\eqref{eq:app_decorrel} holds at depth $L+1$.

Summing the diagonal entries of \eqref{eq:app_decorrel_step} over
$k \in \{1, 2\}$, $j \in \{1, \ldots, p_L\}$, and $t \in \{1,
\ldots, p_0\}$:
\begin{align}\label{eq:app_BdComp_Lp1_sum}
\BdComp_{L+1}
\;=\; \sum_{k=1}^{2}\, \sum_{j=1}^{p_L}\, \sum_{t=1}^{p_0}
       \E\!\left[\, \big(\tilde\mG^{(L+1)}_{k,\Cell';\, j t}\big)^{\!2} \,\right]
\;=\; \sum_{k=1}^{2}\, \sum_{j=1}^{p_L}\, p_0\, c^{(L+1)}_{k,j}
\;=\; \frac{\sigma_1^2}{2}\, \sum_{k=1}^{2}\, \sum_{j=1}^{p_L}\,
      p_1\, c^{(L)}_{k,j}.
\end{align}
The same summation applied to the sub-network at depth $L$ (with
input dim $p_1$, so the inner sum runs over $a \in \{1, \ldots,
p_1\}$) gives
\begin{align}\label{eq:app_BdComp_L_sum}
\BdComp_L
\;=\; \sum_{k=1}^{2}\, \sum_{j=1}^{p_L}\, \sum_{a=1}^{p_1}
       \E\!\left[\,
         \big(\tilde\mG^{(L)}_{\mathrm{sub},\, k;\, j a}\big)^{\!2}
       \,\right]
\;=\; \sum_{k=1}^{2}\, \sum_{j=1}^{p_L}\, p_1\, c^{(L)}_{k,j}.
\end{align}
Combining \eqref{eq:app_BdComp_Lp1_sum} and
\eqref{eq:app_BdComp_L_sum},
\begin{align}\label{eq:app_recursion_step}
\BdComp_{L+1} \;=\; \frac{\sigma_1^2}{2}\, \BdComp_L,
\end{align}
where $\sigma_1^2$ is the variance of the prepended layer (layer
$1$ of the depth-$(L+1)$ network).

\subsection{Iterating: the closed form}\label{app:closed_form}

Fix a target depth $L \geq 2$ and weight variances
$(\sigma_l)_{l=1}^{L}$. Apply the inductive step of
\S\ref{app:recursion} $L-2$ times, starting from the
two-layer sub-network of layers $L-1, L$ and prepending one
layer per iteration. At iteration $r \in \{1, \ldots, L-2\}$
the existing sub-network has depth $r + 1$ and consists of
layers $L-r, L-r+1, \ldots, L$; the prepended layer is layer
$L-r-1$, with variance $\sigma_{L-r-1}^2$. The inductive step
\eqref{eq:app_recursion_step} (applied with the prepended
layer's variance playing the role of ``$\sigma_1^2$'') gives
\begin{align*}
\BdComp_{r+2} \;=\; \frac{\sigma_{L-r-1}^2}{2}\, \BdComp_{r+1},
\qquad
r = 1,\, \ldots,\, L-2.
\end{align*}
Starting from
$\BdComp_2 = 2\, \sigma_{L-1}^2\, \sigma_L^2 (1 + 1/\pi)$
(the base-case formula \eqref{eq:app_C0} applied to the top
two-layer sub-network: its first layer's variance is
$\sigma_{L-1}^2$, its second is $\sigma_L^2$),
and chaining the $L-2$ recursions:
\begin{align}\label{eq:app_closed}
\BdComp_L
\;=\; 2\, \sigma_{L-1}^2\, \sigma_L^2\!\left(1 + \frac{1}{\pi}\right)
       \prod_{r=1}^{L-2} \frac{\sigma_{L-r-1}^2}{2}
\;=\; 2\, \sigma_{L-1}^2\, \sigma_L^2\!\left(1 + \frac{1}{\pi}\right)
       \prod_{l=1}^{L-2} \frac{\sigma_l^2}{2}
\;=\; 8\!\left(1 + \frac{1}{\pi}\right)
       \prod_{l=1}^{L} \frac{\sigma_l^2}{2},
\end{align}
the second equality reindexing $l = L-r-1$ over $r \in \{1,
\ldots, L-2\}$, and the last equality absorbing the
$\sigma_{L-1}^2 \sigma_L^2$ from the base case into the product
over $l$ (using $2 \cdot \sigma_{L-1}^2 \sigma_L^2 = 8 \cdot
(\sigma_{L-1}^2/2)(\sigma_L^2/2)$). This is
\eqref{eq:main_closed} of Theorem~\ref{thm:main} in the
zero-bias case. The uniform-variance closed form $\BdComp_L =
8(1+1/\pi)(\sigma_w^2/2)^L$ of Corollary~\ref{cor:uniform} is
the special case $\sigma_l \equiv \sigma_w$.

\subsection{Bias invariance}\label{app:bias}

The argument of \S\ref{app:base}--\S\ref{app:closed_form}
nowhere uses that the biases are zero. We now check that
the inductive step \eqref{eq:app_recursion_step} and the base
case \eqref{eq:app_C0} are unchanged when each layer carries an
independent Gaussian bias $\vb^{(l)}$ with components
$b^{(l)}_a \overset{\text{iid}}{\sim} \mathcal{N}(0,
\sigma_{b,l}^2)$, $\sigma_{b,l} \geq 0$, independent of all
weights and of all other biases.

\paragraph{Base case is bias-free by construction.}
The base-case generator $\mG_k(\mA, \mB)$ is built from
$\beta_{k,j}^{\pm}$ entries of $\mB = \mW^{(L)}$ and from
$A_{ji}$ entries of $\mA = \mW^{(L-1)}$
\eqref{eq:G_def}--\eqref{eq:G2_def}. Neither $\beta_{k,j}^{\pm}$
nor $A_{ji}$ involves the biases $\vb^{(L-1)}, \vb^{(L)}$ of the
last two layers. The column-covariance computation
\eqref{eq:app_basecov_value} factors through
$\E_\mB[\beta_{k,j}^2]$ and $\E_\mA[A_{ji} A_{ji'}]$ alone, and
$c^{(2)}_{k,j} = \sigma_1^2 \sigma_2^2 (1 + 1/\pi)/(p_0 p_1)$,
$\BdComp_2 = C_0$, are unchanged.

\paragraph{Inductive step under bias.}
The only place the inductive step \S\ref{app:recursion} uses
the activation indicator is in the cross-moment
\eqref{eq:app_dWW},
\begin{align*}
\E\!\left[\, d_a\, (\mW_E)_{a t}\, (\mW_E)_{a t'} \,\right]
\;=\; \frac{\sigma_1^2}{2 p_0}\, \delta_{t t'},
\end{align*}
through the activation indicator
$d_a = \mathbf{1}\{z_a > 0\}$ at the prepended layer. Replace
the indicator by its biased counterpart:
\begin{align}\label{eq:app_dbias}
d_a \;:=\; \mathbf{1}\{z_a + b_a > 0\},
\qquad
b_a \;:=\; b^{(1)}_a \;\overset{\text{iid}}{\sim}\;
   \mathcal{N}(0,\, \sigma_{b,1}^2),
\quad
b_a \;\perp\; \mW_E.
\end{align}
We verify that the cross-moment \eqref{eq:app_dWW} is unchanged
under \eqref{eq:app_dbias}.

The parallel/orthogonal decomposition \eqref{eq:app_perp} is
a property of $\mW_E$ and does not involve $b_a$, so it
still holds with the same independence
$z_a \perp \vw_\perp$ and the same marginal distributions. Since
$b_a \perp \mW_E$, also $b_a \perp \vw_\perp$, and therefore
$\vw_\perp \perp (z_a, b_a)$ and $\vw_\perp \perp d_a$. The
expansion \eqref{eq:app_cross_expand} of $(\mW_E)_{a t}\,
(\mW_E)_{a t'}$ is unchanged. We re-evaluate the three terms of
\eqref{eq:app_cross_expand} multiplied by $d_a$.

\textit{(i)} $\E[d_a\, z_a^2]$. Condition on $b_a$:
\begin{align*}
\E\!\left[\, \mathbf{1}\{z_a + b_a > 0\}\, z_a^2 \,\big|\, b_a
\,\right]
\;=\; \E\!\left[\, z_a^2\, \mathbf{1}\{z_a > -b_a\}\,\big|\, b_a
\,\right].
\end{align*}
For any fixed $t \in \R$, by symmetry $z_a \stackrel{d}{=} -z_a$,
\begin{align}\label{eq:app_pairing}
\E[z_a^2\, \mathbf{1}\{z_a > -t\}] + \E[z_a^2\, \mathbf{1}\{z_a > t\}]
&\;=\; \E[z_a^2\, \mathbf{1}\{z_a > -t\}] + \E[(-z_a)^2\, \mathbf{1}\{-z_a > t\}]
\nonumber\\
&\;=\; \E[z_a^2\, \mathbf{1}\{z_a > -t\}] + \E[z_a^2\, \mathbf{1}\{z_a < -t\}]
\;=\; \E[z_a^2]
\;=\; \sigma_z^2.
\end{align}
The distribution of $b_a$ is symmetric ($b_a \stackrel{d}{=}
-b_a$), so $\E_{b_a}[\E[z_a^2 \mathbf{1}\{z_a > -b_a\}]]
= \E_{b_a}[\E[z_a^2 \mathbf{1}\{z_a > b_a\}]]$, and adding the
two and applying \eqref{eq:app_pairing} pointwise gives
$2\, \E[d_a\, z_a^2] = \E[\sigma_z^2] = \sigma_z^2$, hence
\begin{align}\label{eq:app_dz2_bias}
\E[d_a\, z_a^2] \;=\; \sigma_z^2/2,
\end{align}
the same value as in the zero-bias case.

\textit{(ii)} The two cross terms in \eqref{eq:app_cross_expand}
multiplied by $d_a$ have the form $\hat x_t\, \E[d_a\, z_a\, (\vw_\perp)_{t'}]$
and $\hat x_{t'}\, \E[d_a\, z_a\, (\vw_\perp)_t]$. By
$\vw_\perp \perp (z_a, b_a, d_a)$,
\begin{align*}
\E[d_a\, z_a\, (\vw_\perp)_{t'}]
\;=\; \E[d_a\, z_a]\, \E[(\vw_\perp)_{t'}]
\;=\; \E[d_a\, z_a] \cdot 0
\;=\; 0,
\end{align*}
and similarly for the second cross term, regardless of the
value of $\E[d_a\, z_a]$ (which itself does depend on
$\sigma_{b,1}$ but is irrelevant here).

\textit{(iii)} For the $(\vw_\perp)_t (\vw_\perp)_{t'}$ piece,
$\vw_\perp \perp d_a$ gives $\E[d_a\, (\vw_\perp)_t\,
(\vw_\perp)_{t'}] = P(d_a = 1)\, \E[(\vw_\perp)_t\,
(\vw_\perp)_{t'}]$. Since $z_a + b_a \sim \mathcal{N}(0, \sigma_z^2
+ \sigma_{b,1}^2)$ is symmetric about zero,
$P(d_a = 1) = P(z_a + b_a > 0) = 1/2$, the same value as in the
zero-bias case. The covariance
$\E[(\vw_\perp)_t (\vw_\perp)_{t'}] = (\sigma_1^2/p_0)(\delta_{t t'}
- \hat x_t \hat x_{t'})$ is unchanged ($\vw_\perp$ is a function
of $\mW_E$ alone). Hence
\begin{align}\label{eq:app_dww_bias}
\E[d_a\, (\vw_\perp)_t\, (\vw_\perp)_{t'}]
\;=\; \frac{\sigma_1^2}{2 p_0}\, (\delta_{t t'}
   - \hat x_t\, \hat x_{t'}),
\end{align}
the same value as in the zero-bias case.

Adding (i)--(iii) gives \eqref{eq:app_dWW}:
\begin{align*}
\E\!\left[\, d_a\, (\mW_E)_{a t}\, (\mW_E)_{a t'} \,\right]
\;=\; \frac{\sigma_1^2}{2 p_0}\, \hat x_t\, \hat x_{t'}
\;+\; 0
\;+\; \frac{\sigma_1^2}{2 p_0}\, (\delta_{t t'} - \hat x_t\, \hat x_{t'})
\;=\; \frac{\sigma_1^2}{2 p_0}\, \delta_{t t'}.
\end{align*}
Every other step in \S\ref{app:recursion} from
\eqref{eq:app_step_pair} onwards uses $\E[d_a (\mW_E)_{a
t}(\mW_E)_{a t'}]$ as a black box. \eqref{eq:app_decorrel_step}
and \eqref{eq:app_recursion_step} therefore hold under
the biased indicator \eqref{eq:app_dbias}.

This handles the prepended layer's bias only. The other biases
are absorbed by the iteration of \S\ref{app:closed_form}: at each
of the $L-2$ prepend steps the layer being added plays the role
of "layer 1" in this section, so its bias is treated by the
argument above; the remaining biases sit inside the current
sub-network and are not yet active. The biases on the top two
layers (variances $\sigma_{b,L-1}^2, \sigma_{b,L}^2$) enter only
the base case, which is bias-free by construction since
$\beta_{k,j}$ and $A_{ji}$ in \eqref{eq:G_def}--\eqref{eq:G2_def}
depend on $\mW^{(L-1)}, \mW^{(L)}$ alone. By induction the
column-covariance identity \eqref{eq:app_decorrel} and the
recursion $\BdComp_{L+1} = (\sigma_1^2/2) \BdComp_L$ hold for
per-layer biases with variances $(\sigma_{b,l}^2)_{l=1}^L$,
$\sigma_{b,l} \geq 0$, and iterating recovers
\eqref{eq:app_closed}. This completes the proof of
Theorem~\ref{thm:main}. \qed
\newpage
\section{Variance of the generator energy}\label{app:variance}

Appendix~\ref{app:proof} computes the mean
$\BdComp_L = \E[Z_L]$ of the generator energy $Z_L$
of \eqref{eq:ZL_def}, under the ensemble
\eqref{eq:init} with $p_L = 2$. This appendix proves
Theorem~\ref{thm:var_closed} of
Section~\ref{sec:result}, which gives the variance of
$Z_L$ under the same ensemble, at an input
$\vx \neq \boldsymbol 0$. Like the mean, the variance
does not depend on the input or on the bias variances.
We write $m := p_{L-1}$ for the width of the last
hidden layer.

\paragraph{Theorem~\ref{thm:var_closed} (restated).}
Let $L \geq 2$, let the widths be arbitrary, and let
$\vx \neq \boldsymbol 0$.
\begin{enumerate}
\item[(a)] $\mathrm{Var}(Z_L)$ depends on the weight
variances $\sigma_1^2, \ldots, \sigma_L^2$ and the widths
$p_0, \ldots, p_{L-1}$. It depends neither on $\vx$ nor
on the bias variances
$\sigma_{b,1}^2, \ldots, \sigma_{b,L}^2$.
\item[(b)] At depth two,
\begin{align}
\mathrm{Var}(Z_2)
\;=\; \frac{2\,\sigma_1^4\,\sigma_2^4}{p_0\, p_1}
\left[\left(5 + \frac{8}{\pi}\right)(p_0 + 2)
- 2\left(1 + \frac{1}{\pi}\right)^{\!2} p_0\right].
\end{align}
\item[(c)] At depth $L$,
$\mathrm{Var}(Z_L) = \E[Z_L^2] - \BdComp_L^2$, where
$\BdComp_L$ is the closed form \eqref{eq:app_closed}
and $\E[Z_L^2]$ is the combination
\eqref{eq:app_var_assembly} of three pairs of scalars
$(P^{(L)}, Q^{(L)})$. Each pair starts from its
depth-two value in \eqref{eq:app_var_base}. Each of the
layers $L-2, L-3, \ldots, 1$, taken in this order, with
fan-in $n'$, fan-out $n$ and weight variance $\sigma^2$,
maps the pair $(P, Q)$ to
\begin{align}
P' \;=\; \varsigma^2\Big(\frac{n^2 + n}{4}\, P
   + n\, Q\Big),
\qquad
Q' \;=\; \varsigma^2\Big(\frac{n}{2}\, P
   + \frac{n^2 + 3n}{4}\, Q\Big),
\qquad
\varsigma \;:=\; \frac{\sigma^2}{n'}.
\end{align}
\end{enumerate}

\begin{remark}\label{rem:var_symmetric}%
Gaussianity is used only for the weights, through
Wick's identity and the decomposition
\eqref{eq:app_perp}. The biases enter the proof only
through the symmetry $b^{(l)}_a \stackrel{d}{=}
-b^{(l)}_a$. So part~(a) holds for any independent
biases whose distributions are symmetric about zero.
\end{remark}

\subsection{The variance reduces to fourth moments of
the generators}\label{app:var_reduce}

Since $Z_L$ is the sum of the squares of the entries of
the two generators, $\E[Z_L^2]$ is a sum of fourth
moments of these entries. So
Theorem~\ref{thm:var_closed} follows once these fourth
moments are known. We compute them in the same way as
Appendix~\ref{app:proof} computes the second moments.
There, the second moments of the generators of a
depth-two network have the form $c\,\delta_{aa'}$ in
the column indices, and prepending a layer at the input
keeps this form and multiplies $c$ by a factor
(\S\ref{app:recursion}). Here, the fourth moments of
the generators of a depth-two network are a combination
of the three pairings of the four column indices, with
two scalar coefficients $P$ and $Q$. Prepending a layer
keeps this form and maps $(P, Q)$ linearly. Summing the
fourth moments of the full network then gives
$\E[Z_L^2]$.

The biases drop out of this computation for the
following reason. Let $\mW_E$ be the weight matrix of
the prepended layer and $d_a$ the activation indicator
of its unit $a$, as in \S\ref{app:recursion}. A moment
of the prepended layer depends on its bias only when it
contains an odd number of weights from one row of
$\mW_E$, for example
\begin{align}\label{eq:app_var_odd}
\E\!\left[\, d_a\, (\mW_E)_{a t} \,\right]
\;=\; \frac{\sigma_1^2}{p_0}\, x_t\;
\frac{1}{\sqrt{2\pi s^2}},
\qquad
s^2 \;=\; \frac{\sigma_1^2 \twonorm{\vx}^2}{p_0}
   + \sigma_{b,1}^2,
\end{align}
which depends on $\sigma_{b,1}$. In the pairing form the
column indices of the sub-network come in equal pairs,
so every row of $\mW_E$ contributes an even number of
weights. By the sign-flip symmetry of
\S\ref{app:bias}, a moment with an even number of
weights from each row does not depend on the bias. So
the odd moments never enter the computation.

\subsection{The fourth moments consist of three
pairings}\label{app:var_invariants}

The induction of \S\ref{app:recursion} carries the
column-covariance identity \eqref{eq:app_decorrel},
\begin{align}\label{eq:app_var_c}
\E\!\left[\,\tilde\mG^{(L)}_{k,\Cell;\,ja}\,
            \tilde\mG^{(L)}_{k,\Cell;\,ja'}\,\right]
\;=\; c^{(L)}\, \delta_{aa'},
\end{align}
for every input and every cell containing it, where the
constant $c^{(L)}$ is the same for all $k$ and $j$ by
\eqref{eq:app_basecov_value}. The induction of this
appendix carries, in addition, the following statement
about the fourth moments. At depth $L$, for every
input, every cell containing it, all
$k, k' \in \{1,2\}$, all rows $j, i$ and all column
indices $a, a', c, c'$,
\begin{align}\label{eq:app_var_IH}
\E\!\left[\,
 \tilde\mG^{(L)}_{k ;\,ja}\,
 \tilde\mG^{(L)}_{k ;\,ja'}\,
 \tilde\mG^{(L)}_{k';\,ic}\,
 \tilde\mG^{(L)}_{k';\,ic'}
\,\right]
\;=\;
P^{(L)}_{kj,k'i}\;\delta_{aa'}\,\delta_{cc'}
\;+\;
Q^{(L)}_{kj,k'i}\left(\delta_{ac}\,\delta_{a'c'}
+ \delta_{ac'}\,\delta_{a'c}\right),
\end{align}
where the scalars $P^{(L)}_{kj,k'i}$ and
$Q^{(L)}_{kj,k'i}$ do not depend on the input, the cell
or any bias, and depend on the indices only through
whether $j = i$ and whether $k = k'$. The three terms of
\eqref{eq:app_var_IH} are the three ways of pairing the
column indices $a, a', c, c'$. The coefficients
therefore form three pairs, which we call the three
tracks,
\begin{align}\label{eq:app_var_tracks}
(P_{\mathrm{off}}, Q_{\mathrm{off}})
 \quad (j \neq i),
\qquad
(P_{=}, Q_{=})
 \quad (j = i,\, k = k'),
\qquad
(P_{\times}, Q_{\times})
 \quad (j = i,\, k \neq k').
\end{align}

\subsection{The pairing coefficients of a two-layer
network}\label{app:var_base_sec}

The induction starts at $L = 2$. There the generator is
$(\mG_k)_{ja} = \beta_{k,j} A_{ja}$ with
$\beta_{1,j} = B_{1j}^{+} + B_{2j}^{-}$ and
$\beta_{2,j} = B_{2j}^{+} + B_{1j}^{-}$
(\S\ref{app:base}). It involves no input, no cell and no
bias, so at $L = 2$ the independence stated in
\eqref{eq:app_var_IH} needs no argument, and only the
coefficients need to be computed. The factor
$\beta_{k,j}$ contributes fourth moments of the output
weights, and the factor $A_{ja}$ contributes fourth
moments of the first-layer weights.

\paragraph{Half-normal moments.}
For $u \sim \mathcal N(0, s^2)$, extending
\eqref{eq:halfnormal} to third and fourth order,
\begin{align}\label{eq:app_var_halfnormal}
\E[u^{+}] = \frac{s}{\sqrt{2\pi}},
\qquad
\E[(u^{+})^2] = \frac{s^2}{2},
\qquad
\E[(u^{+})^3] = s^3\sqrt{\frac{2}{\pi}},
\qquad
\E[(u^{+})^4] = \frac{3 s^4}{2},
\end{align}
together with $u^{+} u^{-} = 0$ pointwise. Set
$s^2 := \sigma_2^2/p_1$ and write $u := B_{1j}$ and
$v := B_{2j}$, which are independent
$\mathcal N(0, s^2)$. Expanding
$\beta_{1,j}^4 = (u^{+} + v^{-})^4$ binomially and
using $u \perp v$,
\begin{align}\label{eq:app_var_beta4}
\E[\beta_{1,j}^4]
&\;=\; \E[(u^{+})^4] + 4\,\E[(u^{+})^3]\,\E[v^{-}]
   + 6\,\E[(u^{+})^2]\,\E[(v^{-})^2]
\nonumber\\
&\qquad + 4\,\E[u^{+}]\,\E[(v^{-})^3] + \E[(v^{-})^4]
\nonumber\\
&\;=\; \frac{3 s^4}{2} + \frac{4 s^4}{\pi}
   + \frac{3 s^4}{2} + \frac{4 s^4}{\pi} + \frac{3 s^4}{2}
\nonumber\\
&\;=\; s^4\left(\frac{9}{2} + \frac{8}{\pi}\right),
\end{align}
using $\E[(u^{+})^3]\,\E[v^{-}]
= s^3\sqrt{2/\pi}\cdot s/\sqrt{2\pi} = s^4/\pi$. The
same value holds for $\E[\beta_{2,j}^4]$ by the swap
$u \leftrightarrow v$. For the cross product, we expand
$\beta_{1,j}^2 \beta_{2,j}^2
= (u^{+} + v^{-})^2 (v^{+} + u^{-})^2$. Every term
containing $u^{+} u^{-}$ or $v^{+} v^{-}$ vanishes
pointwise, which leaves only $(u^{+})^2 (v^{+})^2$ and
$(v^{-})^2 (u^{-})^2$, so
\begin{align}\label{eq:app_var_betacross}
\E[\beta_{1,j}^2\, \beta_{2,j}^2]
\;=\; 2\cdot \frac{s^2}{2}\cdot \frac{s^2}{2}
\;=\; \frac{s^4}{2}.
\end{align}

\paragraph{Wick contraction of $\mA$.}
The entries of $\mA$ are i.i.d.\
$\mathcal N(0, \tau)$ with $\tau := \sigma_1^2/p_0$, so
the Gaussian fourth-moment (Wick) identity gives, within
one row $j$,
\begin{align}\label{eq:app_var_wick}
\E\!\left[\, A_{ja} A_{ja'} A_{jc} A_{jc'} \,\right]
\;=\; \tau^2 \left(\delta_{aa'}\delta_{cc'}
+ \delta_{ac}\delta_{a'c'}
+ \delta_{ac'}\delta_{a'c}\right),
\end{align}
while for $j \neq i$ the rows factor,
\begin{align}\label{eq:app_var_wick_off}
\E[A_{ja}A_{ja'}]\,\E[A_{ic}A_{ic'}]
\;=\; \tau^2 \delta_{aa'}\delta_{cc'}.
\end{align}

\paragraph{Base coefficients.}
The scalar $\beta_{k,j}$ depends on column $j$ of $\mB$
alone, the columns of $\mB$ are independent, and
$\mA \perp \mB$. Combining \eqref{eq:beta1_sq},
\eqref{eq:app_var_beta4}, \eqref{eq:app_var_betacross},
\eqref{eq:app_var_wick} and
\eqref{eq:app_var_wick_off},
\begin{align}\label{eq:app_var_base}
\begin{aligned}
j \neq i:\quad
& P_{\mathrm{off}}^{(2)}
   = s^4\Big(1+\tfrac{1}{\pi}\Big)^{\!2}\tau^2,
&& Q_{\mathrm{off}}^{(2)} = 0;\\
j = i,\ k = k':\quad
& P_{=}^{(2)} = Q_{=}^{(2)}
   = s^4\Big(\tfrac{9}{2}+\tfrac{8}{\pi}\Big)\tau^2;
&& \\
j = i,\ k \neq k':\quad
& P_{\times}^{(2)} = Q_{\times}^{(2)}
   = \tfrac{s^4}{2}\,\tau^2.
&&
\end{aligned}
\end{align}
This proves \eqref{eq:app_var_IH} at $L = 2$. For a
depth-two sub-network of a deeper network, $\tau$ and
$s^2$ are formed from the weight variances and fan-ins
of its own two layers, as in \S\ref{app:closed_form}.

\subsection{Prepending a layer updates the coefficients
linearly}\label{app:var_step}

Assume \eqref{eq:app_var_IH} at depth $L$. We prepend
one layer and show that the fourth moments at depth
$L+1$ have the same pairing form, with coefficients
obtained from $(P^{(L)}, Q^{(L)})$ by a linear map. The
setup is that of \S\ref{app:recursion}. The network has
depth $L+1$, its layer $1$ has weights
$\mW_E \in \R^{p_1 \times p_0}$ with entries of variance
$\varsigma := \sigma_1^2/p_0$ and biased indicators
$d_a = \mathbf 1\{z_a + b_a > 0\}$ as in
\eqref{eq:app_dbias}, and the depth-$L$ sub-network
above it receives the input $\mD\,\mW_E\,\vx$. The
recursion \eqref{eq:app_Gtilde} gives
$\tilde\mG^{(L+1)}_{k;\,jt}
= \sum_{a} \tilde\mG^{(L)}_{\mathrm{sub},\,k;\,ja}\,
d_a (\mW_E)_{at}$, hence
\begin{align}\label{eq:app_var_expand}
\E\!\left[\,
 \tilde\mG^{(L+1)}_{k ;\,jt}\,
 \tilde\mG^{(L+1)}_{k ;\,jt'}\,
 \tilde\mG^{(L+1)}_{k';\,iu}\,
 \tilde\mG^{(L+1)}_{k';\,iu'}
\,\right]
&= \sum_{a,a',c,c'}
\E\!\left[\,
 \tilde\mG^{(L)}_{\mathrm{sub},\,k;\,ja}\,
 \tilde\mG^{(L)}_{\mathrm{sub},\,k;\,ja'}\,
 \tilde\mG^{(L)}_{\mathrm{sub},\,k';\,ic}\,
 \tilde\mG^{(L)}_{\mathrm{sub},\,k';\,ic'}
\right.\nonumber\\
&\hspace{2em}\left.\times\;
 d_a d_{a'} d_c d_{c'}\,
 (\mW_E)_{at}\, (\mW_E)_{a't'}\,
 (\mW_E)_{cu}\, (\mW_E)_{c'u'}
\,\right].
\end{align}
Conditional on $(\mW_E, \vb^{(1)}, \vx)$, the input of
the sub-network is fixed and the factors $d_\bullet$
and $(\mW_E)_{\bullet}$ are deterministic, while
$\tilde\mG^{(L)}_{\mathrm{sub}}$ is conditionally
independent of them, by the argument with two
independent groups of parameters in
\S\ref{app:recursion}. The inductive hypothesis
\eqref{eq:app_var_IH} therefore replaces the
sub-network factor by the pairing form with
coefficients $(P^{(L)}, Q^{(L)})$. These coefficients do
not depend on the input of the sub-network, so the
conditioning can be removed. The sum
\eqref{eq:app_var_expand} then reduces to the three
pairings of $(a, a', c, c')$. In each pairing every row
of $\mW_E$ carries an even number of weights, so only
two one-row moments are needed.

\paragraph{One row, two weights.}
This is the cross-moment \eqref{eq:app_dWW}, whose
version with bias is proved in \S\ref{app:bias}:
\begin{align}\label{eq:app_var_row2}
\E\!\left[\, d_a\, (\mW_E)_{at} (\mW_E)_{at'} \,\right]
\;=\; \frac{\varsigma}{2}\, \delta_{tt'}.
\end{align}
It does not depend on $\vx$, because the
$\hat x_t \hat x_{t'}$ contributions of the parallel and
orthogonal parts cancel, and it does not depend on
$\sigma_{b,1}$.

\paragraph{One row, four weights.}
The joint law of $((\mW_E)_{a,:}, b_a)$ is invariant
under the sign flip
$((\mW_E)_{a,:}, b_a) \to (-(\mW_E)_{a,:}, -b_a)$, which
maps $d_a$ to $1 - d_a$ almost surely and leaves the
product
$(\mW_E)_{at}(\mW_E)_{at'}(\mW_E)_{au}(\mW_E)_{au'}$
unchanged. Hence $\E[d_a\,\cdot\,] = \tfrac12
\E[\,\cdot\,]$ for this product, and Wick's identity
gives
\begin{align}\label{eq:app_var_row4}
\E\!\left[\, d_a\,
(\mW_E)_{at}(\mW_E)_{at'}(\mW_E)_{au}(\mW_E)_{au'}
\,\right]
\;=\; \frac{\varsigma^2}{2}
\left(\delta_{tt'}\delta_{uu'}
+ \delta_{tu}\delta_{t'u'}
+ \delta_{tu'}\delta_{t'u}\right),
\end{align}
which depends neither on $\vx$ nor on $\sigma_{b,1}$.
Both \eqref{eq:app_var_row2} and \eqref{eq:app_var_row4}
use only the symmetry of the pair of a weight row and
its bias, which is the origin of
Remark~\ref{rem:var_symmetric}. An odd number of
weights from one row would give the moment
\eqref{eq:app_var_odd}, which depends on the bias. Such
a term would need the sub-network tensor to be nonzero
at unpaired column indices, and \eqref{eq:app_var_IH}
excludes this. This is where every $\sigma_{b,l}$ leaves
the computation.

\paragraph{Collecting the three pairings.}
For the pairing $\delta_{aa'}\delta_{cc'}$, with
coefficient $P^{(L)}$, the sum over $a = a'$ and
$c = c'$ splits into the terms with $a \neq c$, where the
two rows are independent and \eqref{eq:app_var_row2}
applies twice, and the terms with $a = c$, where
$d_a^2 = d_a$ and \eqref{eq:app_var_row4} applies:
\begin{align}\label{eq:app_var_pairP}
\sum_{a \neq c}
 \Big(\frac{\varsigma}{2}\Big)^{\!2}
 \delta_{tt'}\delta_{uu'}
&+ \sum_{a = c} \frac{\varsigma^2}{2}
 \left(\delta_{tt'}\delta_{uu'}
 + \delta_{tu}\delta_{t'u'}
 + \delta_{tu'}\delta_{t'u}\right)
\nonumber\\
&= p_1 (p_1\!-\!1) \frac{\varsigma^2}{4}\,
 \delta_{tt'}\delta_{uu'}
+ p_1 \frac{\varsigma^2}{2}
 \left(\delta_{tt'}\delta_{uu'}
 + \delta_{tu}\delta_{t'u'}
 + \delta_{tu'}\delta_{t'u}\right).
\end{align}
For the pairing $\delta_{ac}\delta_{a'c'}$, with
coefficient $Q^{(L)}$, the same split over $a \neq a'$
and $a = a'$ gives
\begin{align}\label{eq:app_var_pairQ}
p_1 (p_1\!-\!1) \frac{\varsigma^2}{4}\,
 \delta_{tu}\delta_{t'u'}
+ p_1 \frac{\varsigma^2}{2}
 \left(\delta_{tt'}\delta_{uu'}
 + \delta_{tu}\delta_{t'u'}
 + \delta_{tu'}\delta_{t'u}\right),
\end{align}
and the pairing $\delta_{ac'}\delta_{a'c}$ gives the
same expression with $\delta_{tu'}\delta_{t'u}$ in the
first term. We substitute these into
\eqref{eq:app_var_expand} and read off the coefficients
of $\delta_{tt'}\delta_{uu'}$ and of
$\delta_{tu}\delta_{t'u'}$. The coefficient of
$\delta_{tu'}\delta_{t'u}$ equals the latter by
symmetry. This gives \eqref{eq:app_var_IH} at depth
$L+1$ with
\begin{align}\label{eq:app_var_rec}
P^{(L+1)}
= \varsigma^2\!\left(\frac{p_1^2 + p_1}{4}\, P^{(L)}
   + p_1\, Q^{(L)}\right),
\qquad
Q^{(L+1)}
= \varsigma^2\!\left(\frac{p_1}{2}\, P^{(L)}
   + \frac{p_1^2 + 3 p_1}{4}\, Q^{(L)}\right),
\end{align}
the same linear map for each of the three tracks. This
is \eqref{eq:app_var_rec_gen} with $n' = p_0$ and
$n = p_1$. The new coefficients do not depend on the
input, the cell or any bias, which completes the
induction. As in \S\ref{app:closed_form}, we apply this
step once for each prepended layer, with $\varsigma$
and $p_1$ replaced by $\sigma_l^2/p_{l-1}$ and $p_l$ of
that layer. This carries the base values
\eqref{eq:app_var_base} of the top two-layer block down
to the full depth-$L$ network.

\subsection{From the fourth moments to
$\mathrm{Var}(Z_L)$}\label{app:var_assembly_sec}

It remains to sum the fourth moments. Since
$Z_L = \sum_{k,j,t}
\big(\tilde\mG^{(L)}_{k;\,jt}\big)^{2}$, the second
moment of $Z_L$ is the fourth-moment tensor evaluated at
the paired column indices $(t, t, u, u)$ and summed. By
\eqref{eq:app_var_IH},
\begin{align}\label{eq:app_var_pairsum}
\E\!\left[
 \big(\tilde\mG^{(L)}_{k;\,jt}\big)^{2}
 \big(\tilde\mG^{(L)}_{k';\,iu}\big)^{2}
\right]
= P^{(L)}_{kj,k'i} + 2\, Q^{(L)}_{kj,k'i}\, \delta_{tu},
\qquad
\sum_{t,u=1}^{p_0}(\cdots)
= P^{(L)}_{kj,k'i}\, p_0^2 + 2\, Q^{(L)}_{kj,k'i}\, p_0.
\end{align}
Among the index pairs $(k,j)$ and $(k',i)$, there are
$4m(m-1)$ with $j \neq i$, $2m$ with $j = i$ and
$k = k'$, and $2m$ with $j = i$ and $k \neq k'$, where
$m = p_{L-1}$. Summing over them,
\begin{align}\label{eq:app_var_assembly}
\E[Z_L^2]
\;=\; 4m(m\!-\!1)
 \left(P^{(L)}_{\mathrm{off}}\, p_0^2
 + 2 Q^{(L)}_{\mathrm{off}}\, p_0\right)
&+ 2m \left(P^{(L)}_{=}\, p_0^2
 + 2 Q^{(L)}_{=}\, p_0\right)
\nonumber\\
&+ 2m \left(P^{(L)}_{\times}\, p_0^2
 + 2 Q^{(L)}_{\times}\, p_0\right),
\end{align}
and $\mathrm{Var}(Z_L) = \E[Z_L^2] - \BdComp_L^2$ with
$\BdComp_L = \E[Z_L]$ from \eqref{eq:app_closed}. This
proves part~(c) of Theorem~\ref{thm:var_closed}. No
$\sigma_{b,l}$ and no component of $\vx$ appears in
\eqref{eq:app_var_base}, \eqref{eq:app_var_rec} or
\eqref{eq:app_var_assembly}, which proves part~(a).

\paragraph{Depth two.}
At $L = 2$ we have $m = p_1$, $\tau = \sigma_1^2/p_0$
and $s^2 = \sigma_2^2/p_1$. Substituting
\eqref{eq:app_var_base} into \eqref{eq:app_var_assembly}
and using $\tfrac92 + \tfrac8\pi + \tfrac12
= 5 + \tfrac8\pi$,
\begin{align}\label{eq:app_var_Z2sq}
\E[Z_2^2]
= \tau^2 s^4 \left[\,
 4 p_1 (p_1\!-\!1)
 \Big(1+\tfrac1\pi\Big)^{\!2} p_0^2
 + 2 p_1 \Big(5+\tfrac8\pi\Big)\, p_0 (p_0 + 2)
\,\right],
\end{align}
while $\BdComp_2^2 = 4 p_1^2 p_0^2\, \tau^2 s^4
(1 + 1/\pi)^2$ by \eqref{eq:app_C0}. Subtracting,
\begin{align}\label{eq:app_var_Z2var}
\mathrm{Var}(Z_2)
= 2 p_1 p_0\, \tau^2 s^4
\left[\Big(5+\tfrac8\pi\Big)(p_0+2)
- 2\Big(1+\tfrac1\pi\Big)^{\!2} p_0\right],
\end{align}
and inserting
$\tau^2 s^4 = \sigma_1^4 \sigma_2^4/(p_0^2 p_1^2)$ gives
\eqref{eq:app_var_L2}, which is part~(b).

\subsection{At equal widths the relative variance
vanishes as $L/p \to 0$}\label{app:var_concentration}

The recursion \eqref{eq:app_var_rec} determines how the
variance grows with depth. When all hidden widths are
equal, every prepended layer acts on the coefficients,
normalized by the square of the mean, through the same
$2\times 2$ matrix, and the following corollary follows
from the eigenvalues of this matrix.
In this subsection the hidden widths are equal,
$p_1 = \cdots = p_{L-1} = p$, while the input width $p_0$,
the weight variances and the bias variances stay arbitrary.
Write
\begin{align}\label{eq:app_var_cvdef}
\mathrm{CV}(Z_L)
 \;:=\; \frac{\sqrt{\mathrm{Var}(Z_L)}}{\BdComp_L},
\qquad
k_0 \;:=\; \frac{(5 + 8/\pi)(p_0 + 2)}
                     {2 p_0 \left(1 + 1/\pi\right)^2},
\qquad
A \;:=\; \frac{p_0 + 2}{3 p_0}.
\end{align}
The two constants $k_0$ and $A$ are positive, $A$ is at
most $1$, and $(p_0 + 2)/p_0 \geq 1$ gives
$k_0 \geq (5 + 8/\pi)/(2(1 + 1/\pi)^2) > 2$.

\begin{corollary}[Concentration at equal
widths]\label{cor:var_concentration}
Let $L \geq 2$ and let the hidden widths be equal to $p$.
The mean obeys $\BdComp_L = 8(1 + 1/\pi)\prod_{l=1}^{L}
\sigma_l^2/2$ at every finite $(L, p, p_0)$ by
Theorem~\ref{thm:main}, so at $\sigma_l^2 \equiv 2$ it takes
the value $8(1 + 1/\pi)$ at every depth and every width. The
linear map that sends
$(P^{(l)}, Q^{(l)})/(c^{(l)})^2$ to its value at the next
depth
has the two eigenvalues $1 + 5/p$ and $1 - 1/p$, and the
relative second moment satisfies
\begin{align}\label{eq:app_var_cv_bounds}
\left(1 - \frac{1}{p}\right)
\left(1 + \Big(1 + \frac{4}{p_0}\Big)\frac{L - 2}{p}\right)
\;\leq\;
\frac{\E[Z_L^2]}{\BdComp_L^2}
\;\leq\;
\left(1 + \frac{k_0 - 1}{p}\right)
\left(1 + \frac{5}{p}\right)^{\!L-2}
\;\leq\;
k_0\, e^{5L/p}.
\end{align}
Consequently, along any sequence of depths and widths with
$p_0$ fixed and $L/p \to 0$, one has
$\mathrm{CV}(Z_L) \to 0$ and $Z_L/\BdComp_L \to 1$ in
probability. If instead $L/p \to \theta$ with $\theta > 0$,
then $\liminf \mathrm{CV}(Z_L)^2
\geq (1 + 4/p_0)\,\theta > 0$. At fixed $p$ and increasing
$L$, $\E[Z_L^2]/\BdComp_L^2
\geq (1 - 1/p)\, A\, (1 + 5/p)^{L-2}$,
which increases without bound. Finally $\mathrm{CV}(Z_L)$ is
a function of $L$, $p$ and $p_0$.
\end{corollary}

\begin{proof}
\emph{Normalized recursion.} For each of the three
coefficient tracks of \eqref{eq:app_var_IH} put
$\hat P^{(l)} := P^{(l)}/(c^{(l)})^2$ and
$\hat Q^{(l)} := Q^{(l)}/(c^{(l)})^2$, with $c^{(l)}$ the
column-covariance constant of \eqref{eq:app_decorrel}.
Prepending a layer of fan-in $n'$, fan-out $n$ and weight
variance $\sigma^2$ multiplies $c$ by $n\varsigma/2$, where
$\varsigma = \sigma^2/n'$, by \eqref{eq:app_decorrel_step}, and
acts on $(P, Q)$ by \eqref{eq:app_var_rec}. Dividing the
second of these two statements by the square of the first,
\begin{align}
\hat P'
&\;=\; \frac{\varsigma^2\left(\frac{n^2 + n}{4}\, P
        + n\, Q\right)}
       {\left(\frac{n\varsigma}{2}\right)^{\!2} c^2}
\;=\; \frac{4}{n^2}\left(\frac{n^2 + n}{4}\, \hat P
        + n\, \hat Q\right)
\;=\; \Big(1 + \frac{1}{n}\Big)\hat P
      + \frac{4}{n}\, \hat Q,
\\
\hat Q'
&\;=\; \frac{\varsigma^2\left(\frac{n}{2}\, P
        + \frac{n^2 + 3n}{4}\, Q\right)}
       {\left(\frac{n\varsigma}{2}\right)^{\!2} c^2}
\;=\; \frac{4}{n^2}\left(\frac{n}{2}\, \hat P
        + \frac{n^2 + 3n}{4}\, \hat Q\right)
\;=\; \frac{2}{n}\, \hat P
      + \Big(1 + \frac{3}{n}\Big)\hat Q.
\end{align}
Neither $\varsigma$ nor the fan-in $n'$ appears after the
division, so the normalized pair is mapped by a matrix
that depends
on the fan-out. Every layer prepended here has
fan-out $p$, so that map is
\begin{align}\label{eq:app_var_normmap}
M_p \;=\; \mI + \frac{1}{p}\, J,
\qquad
J \;:=\; \begin{pmatrix} 1 & 4\\ 2 & 3 \end{pmatrix}.
\end{align}

\emph{Eigenvalues.} The characteristic polynomial of $J$ is
$\lambda^2 - 4\lambda - 5 = (\lambda - 5)(\lambda + 1)$, so
the eigenvalues of $J$ are $5$ and $-1$. The equation
$(J - 5\,\mI)v = \boldsymbol 0$ reads
$-4 v_1 + 4 v_2 = 0$, solved by $v = (1, 1)^\top$, and
$(J + \mI)v = \boldsymbol 0$ reads $2 v_1 + 4 v_2 = 0$,
solved by $v = (2, -1)^\top$. Hence $M_p$ has eigenvalues
$1 + 5/p$ and $1 - 1/p$ with the same two eigenvectors.
Decomposing $(\hat P, \hat Q)^\top
= a\,(1,1)^\top + b\,(2,-1)^\top$ gives
$\hat P = a + 2b$ and $\hat Q = a - b$, hence
$a = (\hat P + 2\hat Q)/3$ and $b = (\hat P - \hat Q)/3$,
and for every integer $k \geq 0$
\begin{align}\label{eq:app_var_mpower}
M_p^{\,k}
 \begin{pmatrix} \hat P\\ \hat Q \end{pmatrix}
\;=\; a \Big(1 + \frac{5}{p}\Big)^{\!k}
      \begin{pmatrix} 1\\ 1 \end{pmatrix}
 \;+\; b \Big(1 - \frac{1}{p}\Big)^{\!k}
      \begin{pmatrix} 2\\ -1 \end{pmatrix}.
\end{align}

\emph{Base values.} At the top two-layer block
$c^{(2)} = \tau s^2 (1 + 1/\pi)$ by
\eqref{eq:app_basecov_value}, so
$(c^{(2)})^2 = \tau^2 s^4 (1 + 1/\pi)^2$. Dividing the three
lines of \eqref{eq:app_var_base} by this number,
\begin{align}\label{eq:app_var_basenorm}
\big(\hat P^{(2)}_{\mathrm{off}},
     \hat Q^{(2)}_{\mathrm{off}}\big) = (1, 0),
\qquad
\big(\hat P^{(2)}_{=}, \hat Q^{(2)}_{=}\big) = (R_{=}, R_{=}),
\qquad
\big(\hat P^{(2)}_{\times},
     \hat Q^{(2)}_{\times}\big) = (r_{\times}, r_{\times}),
\end{align}
with $R_{=} := (9/2 + 8/\pi)/(1 + 1/\pi)^2$ and
$r_{\times} := (1/2)/(1 + 1/\pi)^2$, whose sum is
$R_{=} + r_{\times} = (5 + 8/\pi)/(1 + 1/\pi)^2
 = 2 k_0 p_0/(p_0 + 2)$. The coefficients $(a, b)$ of
the previous step are $(1/3, 1/3)$ for the track
$j \neq i$, $(R_{=}, 0)$ for the track $j = i$, $k = k'$, and
$(r_{\times}, 0)$ for the track $j = i$, $k \neq k'$.

\emph{The three tracks at depth $L$.} A depth-$L$ network is
reached from the top two-layer block by prepending $L - 2$
layers, each of fan-out $p$. Write
$\mu := (1 + 5/p)^{L-2}$ and $\nu := (1 - 1/p)^{L-2}$. Then
\eqref{eq:app_var_mpower} with $k = L - 2$ and the
coefficients just listed give
\begin{align}\label{eq:app_var_tracksL}
\big(\hat P^{(L)}_{\mathrm{off}},
     \hat Q^{(L)}_{\mathrm{off}}\big)
 &= \Big(\frac{\mu + 2\nu}{3},\; \frac{\mu - \nu}{3}\Big),
\nonumber\\
\big(\hat P^{(L)}_{=}, \hat Q^{(L)}_{=}\big)
 &= (R_{=} \mu,\, R_{=} \mu),
\quad
\big(\hat P^{(L)}_{\times},
     \hat Q^{(L)}_{\times}\big) = (r_{\times} \mu,\, r_{\times} \mu).
\end{align}

\emph{Normalized assembly.} Summing the diagonal entries of
\eqref{eq:app_decorrel} over $k \in \{1,2\}$,
$j \in \{1, \ldots, m\}$ and $t \in \{1, \ldots, p_0\}$
gives $\BdComp_L = 2 m p_0\, c^{(L)}$, hence
$\BdComp_L^2 = 4 m^2 p_0^2 (c^{(L)})^2$ with $m = p$.
Dividing \eqref{eq:app_var_assembly} by this quantity and
inserting \eqref{eq:app_var_tracksL},
\begin{align}
\frac{\E[Z_L^2]}{\BdComp_L^2}
&\;=\; \frac{4 p (p\!-\!1)
   \big(\hat P^{(L)}_{\mathrm{off}}\, p_0^2
   + 2 \hat Q^{(L)}_{\mathrm{off}}\, p_0\big)
   + 2 p (R_{=} + r_{\times})\, \mu\, \big(p_0^2 + 2 p_0\big)}
   {4 p^2 p_0^2}
\nonumber\\
&\;=\; \frac{(p\!-\!1)
   \big[(\mu + 2\nu)\, p_0 + 2 (\mu - \nu)\big]}{3 p\, p_0}
 \;+\; \frac{(R_{=} + r_{\times})\, \mu\, (p_0 + 2)}{2 p\, p_0}
\nonumber\\
&\;=\; \Big(1 - \frac{1}{p}\Big)
   \frac{\mu\,(p_0 + 2) + \nu\,(2 p_0 - 2)}{3 p_0}
 \;+\; \frac{k_0}{p}\, \mu,
\label{eq:app_var_relsecond}
\end{align}
the last line using
$(\mu + 2\nu) p_0 + 2 (\mu - \nu)
 = \mu (p_0 + 2) + \nu (2 p_0 - 2)$ and
$(R_{=} + r_{\times})(p_0 + 2)/(2 p_0) = k_0$.

\emph{Upper bound.} Since $\nu \leq 1 \leq \mu$ and
$2 p_0 - 2 \geq 0$, the numerator of the first term of
\eqref{eq:app_var_relsecond} is at most
$\mu (p_0 + 2) + \mu (2 p_0 - 2) = 3 p_0\, \mu$, so
\begin{align}
\frac{\E[Z_L^2]}{\BdComp_L^2}
\;\leq\; \Big(1 - \frac{1}{p}\Big) \mu
 + \frac{k_0}{p}\, \mu
\;=\; \Big(1 + \frac{k_0 - 1}{p}\Big)
      \Big(1 + \frac{5}{p}\Big)^{\!L-2},
\end{align}
the second inequality of \eqref{eq:app_var_cv_bounds}. As
$k_0 > 2$ and $p \geq 1$, one has
$1 + (k_0 - 1)/p \leq k_0$, and $1 + u \leq e^u$
gives $(1 + 5/p)^{L-2} \leq e^{5(L-2)/p} \leq e^{5L/p}$;
multiplying the two yields the third inequality.

\emph{Lower bound.} Dropping the nonnegative term
$k_0 \mu/p$ in \eqref{eq:app_var_relsecond} and using
$A = (p_0 + 2)/(3 p_0)$ and $1 - A = (2 p_0 - 2)/(3 p_0)$,
\begin{align}\label{eq:app_var_lower_ab}
\frac{\E[Z_L^2]}{\BdComp_L^2}
\;\geq\; \Big(1 - \frac{1}{p}\Big)
 \big[A\, \mu + (1 - A)\, \nu\big].
\end{align}
Bernoulli's inequality gives $\mu \geq 1 + 5(L-2)/p$ and
$\nu \geq 1 - (L-2)/p$, and $1 - A \geq 0$, so
\begin{align}
A\, \mu + (1 - A)\, \nu
\;\geq\; A + (1 - A)
 + \big[5 A - (1 - A)\big]\frac{L - 2}{p}
\;=\; 1 + \Big(1 + \frac{4}{p_0}\Big)\frac{L - 2}{p},
\end{align}
where $6 A - 1 = 2 (p_0 + 2)/p_0 - 1 = 1 + 4/p_0$. Inserting
this into \eqref{eq:app_var_lower_ab} gives the first
inequality of \eqref{eq:app_var_cv_bounds}.

\emph{The three regimes.} Since
$\E[Z_L/\BdComp_L] = 1$, one has
$\mathrm{CV}(Z_L)^2 = \E[Z_L^2]/\BdComp_L^2 - 1$. If
$L/p \to 0$ at fixed $p_0$, then $p \to \infty$ because
$L \geq 2$, so the upper bound in
\eqref{eq:app_var_cv_bounds} tends to $1$ and
$\mathrm{CV}(Z_L)^2 \to 0$. Chebyshev's inequality applied
to $Z_L/\BdComp_L$ gives, for every $\varepsilon > 0$,
\begin{align}
\Pr\!\left(\left|\frac{Z_L}{\BdComp_L} - 1\right|
  \geq \varepsilon\right)
\;\leq\; \frac{\mathrm{Var}(Z_L)}
              {\varepsilon^2\, \BdComp_L^2}
\;=\; \frac{\mathrm{CV}(Z_L)^2}{\varepsilon^2}
\;\longrightarrow\; 0,
\end{align}
which is convergence to $1$ in probability. If
$L/p \to \theta$ with $\theta > 0$, the first inequality of
\eqref{eq:app_var_cv_bounds} gives
$\liminf \mathrm{CV}(Z_L)^2 \geq (1 + 4/p_0)\,\theta$, which
is positive. At fixed $p$, keeping only the term
containing $\mu$ in \eqref{eq:app_var_lower_ab} leaves
$(1 - 1/p) A (1 + 5/p)^{L-2}$, which grows geometrically in
$L$ at the rate $1 + 5/p$.

\emph{Independence of the variances.} The base values
\eqref{eq:app_var_basenorm} are pure numbers and the map
\eqref{eq:app_var_normmap} contains no weight variance, so
\eqref{eq:app_var_relsecond} expresses
$\E[Z_L^2]/\BdComp_L^2$, and with it
$\mathrm{CV}(Z_L)^2$, through $L$, $p$ and $p_0$.
Equivalently, $\BdComp_L^2$ and the pair
$(P^{(L)}, Q^{(L)})$ contain the same factor
$\prod_{l=1}^{L}\sigma_l^4$, which cancels in the ratio, and
no $\sigma_{b,l}$ enters either of them by
Theorem~\ref{thm:var_closed}.
\end{proof}

\subsection{Comparison with direct computation and
Monte Carlo}\label{app:var_checks}

We compare the closed form with a direct computation at
depth two and with simulations at larger depths.

\paragraph{Depth two, computed directly.}
At $L = 2$ the variance can be computed without the
recursion: $Z_2 = \sum_{j=1}^{p_1} S_j R_j$ is a sum of
$p_1$ i.i.d.\ terms ($S_j$ from column $j$ of $\mB$, $R_j$
from row $j$ of $\mA$), and its variance follows from the
half-normal moments alone. Dividing
\eqref{eq:app_var_L2} by $\sigma_1^4\sigma_2^4/p_1$ and
multiplying out the factor $2/p_0$,
\begin{align}
\mathrm{Var}(Z_2)
\;=\; \frac{\sigma_1^4 \sigma_2^4}{p_1}
\left[\Big(1+\frac{2}{p_0}\Big)
\Big(10+\frac{16}{\pi}\Big)
- 4\Big(1+\frac{1}{\pi}\Big)^{\!2}\right],
\end{align}
which agrees, term by term, with the direct computation.
At $p_0 = 20$, $p_1 = 128$ and
$\sigma_1^2 = \sigma_2^2 = 2$ this gives
$\mathrm{Var}(Z_2) = 1.206311$, against the Monte Carlo
value $1.205075$ over $200000$ independent networks, a
relative difference of $1.0 \times 10^{-3}$ with a Monte
Carlo standard error of $3.2 \times 10^{-3}$ on the
variance. Written as $\mathrm{CV}(Z_2)^2 = c(2)/p_1$, the
same numbers give $c(2) = 1.388$ and
$\mathrm{CV}(Z_2) = 0.1041$.

\paragraph{Across depths, no free parameter.}
Table~\ref{tab:var_cv} compares the closed-form coefficient
of variation
$\mathrm{CV}(Z_L) = \sqrt{\mathrm{Var}(Z_L)}/\BdComp_L$,
obtained from
\eqref{eq:app_var_base}--\eqref{eq:app_var_assembly}, with
Monte Carlo estimates over independent networks (He
initialization $\sigma_l^2 = 2$, hidden widths $128$,
$p_0 = 20$; Monte Carlo standard errors range from $0.0005$
at $L=2$ to $0.0023$ at $L=16$). Simulations with per-layer
biases $\sigma_{b,l}^2 \in [0, 4]$ reproduce the same values
up to Monte Carlo fluctuation
and without a trend in the bias variance, as
Theorem~\ref{thm:var_closed} requires.

\begin{table}[h]
\centering
\caption{Coefficient of variation of the generator energy:
closed form vs.\ Monte Carlo (hidden widths $128$,
$p_0 = 20$, $\sigma_l^2 = 2$).}
\label{tab:var_cv}
\begin{tabular}{lcccc}
\toprule
depth $L$ & 2 & 4 & 8 & 16\\
\midrule
closed form   & 0.1041 & 0.1776 & 0.2843 & 0.4659\\
Monte Carlo   & 0.1044 & 0.1773 & 0.2846 & 0.4674\\
\bottomrule
\end{tabular}
\end{table}

\subsection{Distribution over independent
networks}\label{app:var_distribution}

One sample of $Z_L$ is one network drawn from
\eqref{eq:init} together with one input drawn uniformly on
the sphere of radius $R = 1$ in $\R^{p_0}$, and each
network contributes
one sample. The spread reported in
Table~\ref{tab:var_dist} is therefore the spread of $Z_L$
across independent networks. The inset of
Figure~\ref{fig:numerical} uses a different sampling
scheme, in which $200$ inputs are drawn inside each of $50$
networks, so the spread in that panel also reflects the
variation of $Z_L$ across inputs at fixed weights.

\begin{figure}[t]
\centering
\includegraphics[width=\linewidth]{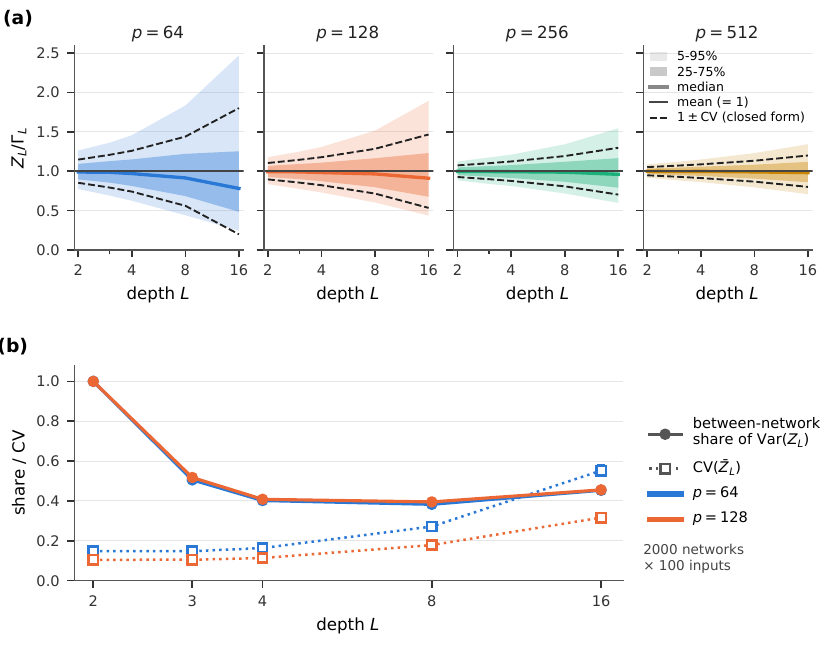}
\caption{Distribution of $Z_L/\BdComp_L$ over independent
networks at $p_0 = 20$, $\sigma_l^2 = 2$, zero bias.
(a)~Quantiles against depth $L \in \{2, 3, 4, 8, 16\}$
(logarithmic axis), one sub-panel per hidden width
$p \in \{64, 128, 256, 512\}$, over $2\times10^4$
networks with one input each: the shaded bands span the
$5$ to $95$ and the $25$ to $75$ percent quantiles, the
line inside them is the median, the solid line is the
mean $1$, and the dashed lines are $1 \pm
\mathrm{CV}(Z_L)$ from the closed form
\eqref{eq:app_var_assembly}.
(b)~Between-network share
$\mathrm{Var}_W(\E[Z_L \mid W]) / \mathrm{Var}(Z_L)$ of
the variance of $Z_L$ (filled circles) against $L$, from
$2000$ networks times $100$ inputs at
$p \in \{64, 128\}$; the remainder of the variance is
across inputs and cells inside one network. The
coefficient of variation of the per-network input
average $\bar Z_L(W) := \E_{\vx}[Z_L \mid W]$ is drawn
on the same axis (open squares). The between-network
component is the unbiased one-way analysis-of-variance
estimator, and the error bars in (b) are bootstrap
standard errors over networks, which are smaller than
the markers.}
\label{fig:var_dist}%

\end{figure}

The two sampling schemes are related by the law of total
variance, $\mathrm{Var}(Z_L) = \mathrm{Var}_W(\E[Z_L \mid
W]) + \E_W[\mathrm{Var}(Z_L \mid W)]$, where $W$ is the
network. Panel~(b) of Figure~\ref{fig:var_dist} measures
the first term as a share of the total. The share is $1$
at $L = 2$, where there is a single cell, and about $0.4$
to $0.5$ for $L \ge 3$ at both widths $p = 64$ and
$p = 128$, so about $0.5$ to $0.6$ of the variance
of $Z_L$ is the variance across inputs and cells inside
one network. Since
$\mathrm{Var}(\bar Z_L) \le \mathrm{Var}(Z_L)$ for the
per-network input average
$\bar Z_L(W) := \E_{\vx}[Z_L \mid W]$,
Corollary~\ref{cor:var_concentration} also gives
$\bar Z_L/\BdComp_L \to 1$ in probability when
$L/p \to 0$.

Table~\ref{tab:var_dist} reports, for each depth and hidden
width, the closed-form coefficient of variation from
\eqref{eq:app_var_base}--\eqref{eq:app_var_assembly}, its
Monte Carlo counterpart, the ratio of the mean to the
median, and five quantiles of $Z_L/\BdComp_L$, over $20000$
independent networks per configuration at $p_0 = 20$,
$\sigma_l^2 = 2$ and zero bias. The quantiles are normalized
by the closed form $\BdComp_L = 8(1 + 1/\pi)$, and the
empirical mean stays within $0.6\%$ of that value in every
configuration. The median decreases with depth while the
mean does
not, and at a given depth the upper quantiles depart from
$1$ by more than the lower ones.
Panel~(a) of Figure~\ref{fig:var_dist} plots these
quantiles against depth, with $L = 3$ added.

\begin{table}[h]
\centering
\small
\caption{Distribution of $Z_L/\BdComp_L$ over
independent networks: $20000$ networks per configuration,
one input
per network, $p_0 = 20$, $\sigma_l^2 = 2$, zero bias, hidden
widths all equal to $p$. The exact coefficient of variation
is \eqref{eq:app_var_base}--\eqref{eq:app_var_assembly}; the
standard error of the Monte Carlo one runs from $0.0003$ to
$0.0040$ across the configurations.}
\label{tab:var_dist}
\begin{tabular}{rrcccccccc}
\toprule
$L$ & $p$ & CV exact & CV MC & mean/median
 & $q_{0.05}$ & $q_{0.25}$ & $q_{0.50}$ & $q_{0.75}$
 & $q_{0.95}$\\
\midrule
 2 &  64 & 0.1473 & 0.1493 & 1.011 & 0.773 & 0.896 & 0.990 & 1.093 & 1.264\\
 2 & 128 & 0.1041 & 0.1044 & 1.005 & 0.835 & 0.927 & 0.995 & 1.067 & 1.178\\
 2 & 256 & 0.0736 & 0.0730 & 1.003 & 0.884 & 0.949 & 0.997 & 1.048 & 1.123\\
 2 & 512 & 0.0521 & 0.0518 & 1.001 & 0.917 & 0.964 & 0.999 & 1.034 & 1.087\\
\midrule
 4 &  64 & 0.2589 & 0.2579 & 1.027 & 0.625 & 0.813 & 0.970 & 1.150 & 1.456\\
 4 & 128 & 0.1776 & 0.1773 & 1.014 & 0.729 & 0.873 & 0.983 & 1.109 & 1.307\\
 4 & 256 & 0.1236 & 0.1219 & 1.006 & 0.813 & 0.914 & 0.994 & 1.077 & 1.210\\
 4 & 512 & 0.0867 & 0.0869 & 1.002 & 0.861 & 0.940 & 0.998 & 1.057 & 1.148\\
\midrule
 8 &  64 & 0.4389 & 0.4449 & 1.090 & 0.441 & 0.684 & 0.915 & 1.220 & 1.833\\
 8 & 128 & 0.2843 & 0.2846 & 1.036 & 0.603 & 0.796 & 0.966 & 1.165 & 1.515\\
 8 & 256 & 0.1920 & 0.1914 & 1.015 & 0.717 & 0.866 & 0.988 & 1.120 & 1.342\\
 8 & 512 & 0.1326 & 0.1329 & 1.008 & 0.795 & 0.906 & 0.991 & 1.082 & 1.230\\
\midrule
16 &  64 & 0.8011 & 0.7913 & 1.273 & 0.246 & 0.485 & 0.781 & 1.253 & 2.470\\
16 & 128 & 0.4659 & 0.4674 & 1.104 & 0.436 & 0.675 & 0.911 & 1.231 & 1.893\\
16 & 256 & 0.2971 & 0.2952 & 1.042 & 0.597 & 0.790 & 0.960 & 1.166 & 1.544\\
16 & 512 & 0.1991 & 0.1958 & 1.017 & 0.707 & 0.860 & 0.982 & 1.119 & 1.343\\
\bottomrule
\end{tabular}
\end{table}

A separate sweep gives an independent Gaussian bias of
common variance $\sigma_b^2$ to every layer below the
top two; these lower layers fix the cell. The sweep uses hidden width $128$ and again $20000$ networks per
configuration. Over $\sigma_b^2 \in \{0, 0.5, 1, 2, 4\}$
the ratio of
the empirical mean to $\BdComp_L$ stays between $0.997$ and
$1.002$, and the coefficient of variation shows no
trend in $\sigma_b^2$. It is
$0.177 \pm 0.001$ at $L = 4$ and lies between $0.460$ and
$0.467$ at $L = 16$, against the closed-form values
$0.1776$ and $0.4659$, in which no $\sigma_{b,l}^2$
appears.

\clearpage
\providecommand{\EGamma}{\mathop{\Gamma}\nolimits}
\providecommand{\mS}{\mathbf{S}}
\providecommand{\vpsi}{\boldsymbol{\psi}}
\providecommand{\va}{\boldsymbol{a}}
\providecommand{\vxi}{\boldsymbol{\xi}}
\providecommand{\vphi}{\boldsymbol{\phi}}
\providecommand{\veta}{\boldsymbol{\eta}}
\providecommand{\Sph}[1]{|\mathbb{S}^{#1}|}

\section{Crossing density}\label{app:crossing}

This appendix computes the expected number of times a
great circle on the input sphere crosses the decision
boundary. The expected number of crossings per unit
length is the same for every great circle, and
integrating the number of crossings over all great
circles gives the expected volume of the decision
boundary on the sphere times a constant that depends
only on $p_0$ (\S\ref{app:cr_volume}).

Throughout, the network is given by \eqref{eq:layer} and the
parameters are drawn as in \eqref{eq:init}. As in
\eqref{eq:output}, the output layer carries a bias
$\vb^{(L)}$ of variance
$\sigma_{b,L}^2 \geq 0$, so that
$f_1 = \sum_j B_{1j} h^{(L-1)}_j + b^{(L)}_1$ and
$f_2 = \sum_j B_{2j} h^{(L-1)}_j + b^{(L)}_2$, where
$\mB = \mW^{(L)}$. We write $g := f_1 - f_2$,
so the decision boundary is $\{g = 0\}$. We also write
\begin{align}\label{eq:cr_Delta}
\Delta_j \;:=\; B_{1j} - B_{2j}
\quad (j = 1, \ldots, p_{L-1}),
\qquad
\Delta_0 \;:=\; b^{(L)}_1 - b^{(L)}_2,
\end{align}
so that
$g = \Delta_0 + \sum_{j=1}^{p_{L-1}} \Delta_j h^{(L-1)}_j$.
Let
\begin{align}\label{eq:cr_F}
\mathcal{F} \;:=\; \big(\mW^{(1)}, \ldots, \mW^{(L-1)},
\vb^{(1)}, \ldots, \vb^{(L-1)}\big)
\end{align}
collect all parameters below the output layer. Given
$\mathcal{F}$, each $h^{(L-1)}_j$ is a deterministic
function of $\vx$, the only random variables are $\mB$
and $\vb^{(L)}$, and they enter $g$ only through
$\Delta_0, \ldots, \Delta_{p_{L-1}}$.

Hence, given $\mathcal{F}$, $g$ is a linear combination
of $h^{(L-1)}_1, \ldots, h^{(L-1)}_{p_{L-1}}$ with the
random coefficients $\Delta_j$, plus the random constant
$\Delta_0$. As we move along a great circle, the value
of each hidden unit and its rate of change form a point
in the plane, and this point traces a small ellipse;
with a bias, the ellipse is shifted along the value
direction. The output bias adds the variance
$2\sigma_{b,L}^2$ of $\Delta_0$ to the variance of $g$,
and in the plane it corresponds to the direction
$(1, 0)$ with weight $2\sigma_{b,L}^2$. Given
$\mathcal{F}$, the expected number of times the great
circle crosses the decision boundary is therefore
determined by these $p_{L-1}$ small ellipses and the
variance of the output bias (\S\ref{app:cr_exact}).
The more spread out the directions of these points, the
larger the area they span, the less the value and the
rate of change of $g$ move together, and the more
crossings there are. If all the points lie on one line,
the rate of change of $g$ is a fixed multiple of its
value, and $g$ does not cross zero.

These points determine a $2 \times 2$ matrix $\mS(s)$,
the covariance matrix, given $\mathcal{F}$, of the value
and the rate of change of $g$ at the point $s$ of the
great circle (\S\ref{app:cr_setting}); it is therefore
a function of $\mathcal{F}$. The number $N_\ell$ of
crossings on an arc of length $\ell$ satisfies
\begin{align}
\E[N_\ell \mid \mathcal{F}]
= \frac{1}{\pi}\int_0^\ell r\big(\mS(s)\big)\,ds,
\qquad
r(\mS) = \frac{\sqrt{S_{11}S_{22} - S_{12}^2}}{S_{11}}
\end{align}
(\S\ref{app:cr_exact}). Taking the expectation over
$\mathcal{F}$ gives the crossing density, an
expectation over all parameters,
$\rho_{\mathrm{exact}} = \frac{1}{\pi}\E_{\mathcal F}[r(\mS)]$.
The estimate \eqref{eq:rhoL_thm} takes the expectation of
$\mS$ first and then evaluates $r$, that is,
$\rho_L = \frac{1}{\pi} r(\E_{\mathcal F}[\mS])$. The
matrix $\E_{\mathcal F}[\mS]$ is diagonal, with diagonal
entries $2q^{(L)}$ and a number proportional to
$\BdComp_L$, so
$\rho_L = \kappa(p_0)\sqrt{\BdComp_L/q^{(L)}}$
(\S\ref{app:cr_mean}). The relative difference
$\delta = \rho_{\mathrm{exact}}/\rho_L - 1$ comes from
the fluctuation of $\mS$ across different $\mathcal{F}$
(\S\ref{app:cr_error}). Finally, when all parameters
$(\mathcal{F}, \mB, \vb^{(L)})$ are fixed, the generator
energy $Z_L$ of one specific network satisfies
$\E[Z_L] = \BdComp_L$ and gives the estimate
$\hat\rho_L = \kappa(p_0)\sqrt{Z_L/q^{(L)}}$ for this
network. When every hidden width equals $p$ and
$L/p \to 0$, $\hat\rho_L/\rho_L \to 1$ in probability
(\S\ref{app:cr_single}). Integrating the number of
crossings over all great circles, $\rho_L$ gives the
expected volume of the decision boundary on the sphere
(\S\ref{app:cr_volume}).

\subsection{Circles and the conditional covariance}%
\label{app:cr_setting}

The inputs lie on the sphere $S_R := \{\vx \in \R^{p_0} :
\twonorm{\vx} = R\}$. For a pair of orthonormal vectors
$\ve_1, \ve_2$, the great circle in the plane they span
is parameterized by arc length as
\begin{align}\label{eq:cr_circle}
\gamma(s) \;:=\;
R\big(\ve_1 \cos(s/R) + \ve_2 \sin(s/R)\big),
\qquad s \in \R,
\end{align}
so that $\twonorm{\dot\gamma} = 1$ and
$\langle \gamma, \dot\gamma \rangle = 0$. A crossing is
an isolated zero of the function
$s \mapsto g(\gamma(s))$ at which the function changes
sign. For an arc of length $\ell$, we write $N_\ell$
for its number of crossings.

\begin{lemma}\label{lem:cr_rotation}
For every orthogonal matrix $U \in O(p_0)$, the hidden
features $\vh^{(1)}, \ldots, \vh^{(L-1)}$ and $g$, as
random functions of $\vx$, have the same joint
distribution at $U\vx$ as at $\vx$.
\end{lemma}

\begin{proof}
The input enters the network only through
$\mW^{(1)}\vx$, so each feature at $U\vx$ equals the
same feature computed at $\vx$ with $\mW^{(1)}U$ in
place of $\mW^{(1)}$. The rows of $\mW^{(1)}$ are
i.i.d.\ $\mathcal{N}(0, (\sigma_1^2/p_0)\,\mI)$, this
distribution is invariant under right multiplication by
$U$, and the other parameters are independent of
$\mW^{(1)}$.
\end{proof}

Moving along the circle by an arc is a rotation in the
plane spanned by $\ve_1, \ve_2$, and every great circle
is the image of $\gamma$ under some rotation. By
Lemma~\ref{lem:cr_rotation}, the distribution of the
crossings on an arc depends only on its length, and the
expectation of any function of the network and its
derivatives along the circle at $\gamma(s)$ does not
depend on $s$.

We write
\begin{align}
h_j(s) \;:=\; h^{(L-1)}_j(\gamma(s)),
\qquad j = 1, \ldots, p_{L-1},
\end{align}
for the output of unit $j$ of unit set $L-1$ at the
point $s$ of the great circle, and $h_j'(s)$ for its
derivative with respect to $s$. The derivative $h_j'$
exists except at the finitely many $s$ where some unit
changes its activation state. The small ellipse
described at the beginning is the trajectory traced by
the point $(h_j(s), h_j'(s))$ in the plane as $s$
varies. For a cell $\Cell$ of Section~\ref{sec:result},
let $\vu_j^{\!\top}$ be the $j$-th row of
$\mW^{(L-1)}\Phi^{(L-2)}_\Cell$, and let $\nu_j$ be the
constant term of the pre-activation of unit $j$ inside
$\Cell$. Inside $\Cell$, the pre-activation of unit $j$
is then the affine function
$\langle \vu_j, \vx \rangle + \nu_j$ of $\vx$, and every
generator of the zonotopes generated by the rows of
\eqref{eq:Gtilde_def} is a
nonnegative multiple of some $\vu_j$. When unit $j$ is
active in this cell,
$(h_j, h_j') = (\langle \vu_j, \gamma(s) \rangle + \nu_j,
\langle \vu_j, \dot\gamma(s) \rangle)$. Substituting
\eqref{eq:cr_circle} and its derivative
$\dot\gamma(s) = -\ve_1 \sin(s/R) + \ve_2 \cos(s/R)$,
\begin{align}
\begin{aligned}
\langle \vu_j, \gamma(s) \rangle
&= R\big(\langle \vu_j, \ve_1 \rangle \cos(s/R)
+ \langle \vu_j, \ve_2 \rangle \sin(s/R)\big),
\\
\langle \vu_j, \dot\gamma(s) \rangle
&= -\langle \vu_j, \ve_1 \rangle \sin(s/R)
+ \langle \vu_j, \ve_2 \rangle \cos(s/R).
\end{aligned}
\end{align}
Dividing the first line by $R$, squaring both lines and
adding them, the cross terms cancel, and
$\cos^2 + \sin^2 = 1$ gives
\begin{align}
\frac{\langle \vu_j, \gamma(s) \rangle^2}{R^2}
+ \langle \vu_j, \dot\gamma(s) \rangle^2
= \langle \vu_j, \ve_1 \rangle^2
+ \langle \vu_j, \ve_2 \rangle^2 .
\end{align}
So the point lies on the ellipse with center
$(\nu_j, 0)$ and semi-axes
$R\,(\langle \vu_j, \ve_1 \rangle^2
+ \langle \vu_j, \ve_2 \rangle^2)^{1/2}$ and
$(\langle \vu_j, \ve_1 \rangle^2
+ \langle \vu_j, \ve_2 \rangle^2)^{1/2}$.
When unit $j$ is inactive, $(h_j, h_j') = (0, 0)$.
Hence, while $\gamma(s)$ stays in $\Cell$, the point
$(h_j, h_j')$ moves along the part of this ellipse with
positive first coordinate, or rests at the origin. The
whole trajectory is the union of the elliptic arcs
belonging to the cells that $\gamma$ passes through.

We now compute, component by component, the covariance
of the value and the rate of change of $g$ given
$\mathcal{F}$. Write
$g'(s) := \frac{d}{ds}\, g(\gamma(s))$.
By \eqref{eq:cr_Delta},
\begin{align}
g(\gamma(s)) = \Delta_0 + \Delta_1 h_1(s)
+ \Delta_2 h_2(s) + \cdots
+ \Delta_{p_{L-1}} h_{p_{L-1}}(s).
\end{align}
None of $\Delta_0, \ldots, \Delta_{p_{L-1}}$ depends on
$s$, so differentiating with respect to $s$ gives
\begin{align}
g'(s) = \Delta_0 \cdot 0 + \Delta_1 h_1'(s)
+ \Delta_2 h_2'(s) + \cdots
+ \Delta_{p_{L-1}} h_{p_{L-1}}'(s).
\end{align}
Given $\mathcal{F}$, $h_j(s)$ and $h_j'(s)$ are
deterministic numbers, and only
$\Delta_0, \ldots, \Delta_{p_{L-1}}$ are random. By
\eqref{eq:init}, $B_{1j}, B_{2j}, b^{(L)}_1, b^{(L)}_2$
are mutually independent, all independent of
$\mathcal{F}$, all of mean $0$, and
$\mathrm{Var}(B_{1j}) = \mathrm{Var}(B_{2j})
= \sigma_L^2/p_{L-1}$,
$\mathrm{Var}(b^{(L)}_1) = \mathrm{Var}(b^{(L)}_2)
= \sigma_{b,L}^2$. Therefore
$\Delta_0, \ldots, \Delta_{p_{L-1}}$ are mutually
independent, independent of $\mathcal{F}$, of mean $0$,
$\E[\Delta_i\Delta_j] = 0$ for
$0 \leq i, j \leq p_{L-1}$ with $i \neq j$, and
\begin{align}
\begin{aligned}
\E[\Delta_0^2]
&= \mathrm{Var}(b^{(L)}_1) + \mathrm{Var}(b^{(L)}_2)
= 2\sigma_{b,L}^2,
\\
\E[\Delta_j^2]
&= \mathrm{Var}(B_{1j}) + \mathrm{Var}(B_{2j})
= \frac{2\sigma_L^2}{p_{L-1}}
\quad (j \geq 1).
\end{aligned}
\end{align}
Hence the conditional means of $g(\gamma(s))$ and
$g'(s)$ are both $0$. In what follows, the sums over
$i$ and $j$ run from $1$ to $p_{L-1}$. The variance
expands term by term as
\begin{align}
\begin{aligned}
\mathrm{Var}(g(\gamma(s)) \mid \mathcal{F})
&= \E\Big[\Big(\Delta_0 + \sum_{i}\Delta_i h_i\Big)
\Big(\Delta_0 + \sum_j\Delta_j h_j\Big)\Big]
\\
&= \E[\Delta_0^2]
+ \sum_{i}\E[\Delta_0\Delta_i]\, h_i
+ \sum_j\E[\Delta_0\Delta_j]\, h_j
+ \sum_{i}\sum_j\E[\Delta_i\Delta_j]\, h_i h_j.
\end{aligned}
\end{align}
Substituting $\E[\Delta_0\Delta_i] = 0$, the two middle
terms vanish. Splitting the double sum into the parts
$i = j$ and $i \neq j$ and substituting
$\E[\Delta_i\Delta_j] = 0$ for $i \neq j$, the double
sum equals $\sum_i \E[\Delta_i^2]\, h_i^2$.
Substituting the two variances,
\begin{align}
\mathrm{Var}(g(\gamma(s)) \mid \mathcal{F})
= \E[\Delta_0^2] + \sum_{i}\E[\Delta_i^2]\, h_i^2
= 2\sigma_{b,L}^2
+ \frac{2\sigma_L^2}{p_{L-1}}\sum_{i} h_i^2.
\end{align}
The covariance is computed in the same way. The
coefficient of $\Delta_0$ in $g'(s)$ is $0$. Each line
below first expands the product, then substitutes
$\E[\Delta_0\Delta_j] = 0$ and $\E[\Delta_i\Delta_j] = 0$
for $i \neq j$, and finally substitutes
$\E[\Delta_i^2]$,
\begin{align}
\begin{aligned}
\mathrm{Cov}(g(\gamma(s)), g'(s) \mid \mathcal{F})
&= \E\Big[\Big(\Delta_0 + \sum_{i}\Delta_i h_i\Big)
\Big(\sum_j\Delta_j h_j'\Big)\Big]
= \sum_j\E[\Delta_0\Delta_j]\, h_j'
\\
&\quad + \sum_{i}\sum_j\E[\Delta_i\Delta_j]\, h_i h_j'
\\
&= 0 + \sum_{i}\E[\Delta_i^2]\, h_i h_i'
= \frac{2\sigma_L^2}{p_{L-1}}\sum_{i} h_i h_i',
\\
\mathrm{Var}(g'(s) \mid \mathcal{F})
&= \E\Big[\Big(\sum_{i}\Delta_i h_i'\Big)
\Big(\sum_j\Delta_j h_j'\Big)\Big]
= \sum_{i}\sum_j\E[\Delta_i\Delta_j]\, h_i' h_j'
\\
&= \sum_{i}\E[\Delta_i^2]\, (h_i')^2
= \frac{2\sigma_L^2}{p_{L-1}}\sum_{i} (h_i')^2.
\end{aligned}
\end{align}
Arranging the three entries in a matrix, renaming the
summation index to $j$ and splitting by $j$, we obtain
\begin{align}\label{eq:cr_S}
\mS(s) \;:=\;
\mathrm{Cov}\big((g(\gamma(s)), g'(s)) \,\big|\, \mathcal{F}\big)
\;=\; 2\sigma_{b,L}^2
\begin{bmatrix} 1 & 0 \\ 0 & 0 \end{bmatrix}
+ \frac{2\sigma_L^2}{p_{L-1}} \sum_{j=1}^{p_{L-1}}
\begin{bmatrix} h_j^2 & h_j h_j' \\
h_j h_j' & (h_j')^2 \end{bmatrix},
\end{align}
where the $j$-th matrix equals
$(h_j, h_j')^{\top}(h_j, h_j')$.
The matrix $\mS(s)$ is a function of $\mathcal{F}$, with
the expectation over $(\mB, \vb^{(L)})$ already taken.
When $\sigma_{b,L} = 0$, the first term is zero.

For a $2 \times 2$ positive semidefinite matrix
$\mS = \begin{bmatrix} S_{11} & S_{12} \\
S_{12} & S_{22} \end{bmatrix}$, we write
\begin{align}\label{eq:cr_r}
r(\mS) \;:=\;
\frac{\sqrt{S_{11}S_{22} - S_{12}^2}}{S_{11}}
\quad \text{if } S_{11} > 0,
\qquad r(\mS) := 0 \quad \text{if } S_{11} = 0 .
\end{align}
For $t > 0$, the definition gives
$r(t\mS) = \sqrt{t^2\det\mS}/(tS_{11}) = r(\mS)$,
that is, multiplying $\mS$ by a positive number leaves
this ratio unchanged.

\subsection{The crossing density is an area}%
\label{app:cr_exact}

Given $\mathcal{F}$, $g(\gamma(s))$ and $g'(s)$ are
linear combinations of the independent centered
Gaussian variables $\Delta_0, \ldots, \Delta_{p_{L-1}}$,
so they form a pair of centered Gaussian random
variables with covariance matrix $\mS(s)$ from
\eqref{eq:cr_S}, and the expected number of crossings
is determined by $\mS$. The crossing density is
expressed through the function $r(\mS)$ of $\mS$. The
determinant $\det\mS$ has a geometric reading, and
$r(\mS)$ has a probabilistic reading.

\begin{lemma}\label{lem:cr_readings}
Let $\mS = \mS(s)$ be given by \eqref{eq:cr_S}, with
$S_{11} > 0$. The sums over $i$ and $j$ below run
over $1, \ldots, p_{L-1}$.
\begin{enumerate}
\item[(a)]
$\det\mS$ is a weighted sum of two parts: the sum of
the squared areas of the parallelograms spanned by the
pairs $(h_i, h_i')$, $(h_j, h_j')$, and the sum of the
squared areas of the parallelograms spanned by the bias
direction $(1, 0)$ and each $(h_j, h_j')$,
\begin{align}
\det\mS
= 2\sigma_{b,L}^2\,\frac{2\sigma_L^2}{p_{L-1}}
\sum_{j}
\det\begin{bmatrix} 1 & h_j \\ 0 & h_j' \end{bmatrix}^2
+ \Big(\frac{2\sigma_L^2}{p_{L-1}}\Big)^2
\sum_{i<j}
\det\begin{bmatrix} h_i & h_j \\
h_i' & h_j' \end{bmatrix}^2 .
\end{align}
\item[(b)]
Given $\mathcal{F}$, the density of $g(\gamma(s))$ at
$0$ times $\E\big[\,|g'(s)|\, \big|\, g(\gamma(s)) = 0,
\mathcal{F}\big]$ equals $\frac{1}{\pi}\, r(\mS)$.
\end{enumerate}
\end{lemma}

\begin{proof}
(a) Substituting the entries of \eqref{eq:cr_S} and
expanding the products,
\begin{align}
S_{11}S_{22}
&= \Big(2\sigma_{b,L}^2
+ \frac{2\sigma_L^2}{p_{L-1}}\sum_{i} h_i^2\Big)
\frac{2\sigma_L^2}{p_{L-1}}\sum_{j} (h_j')^2
\\
&= 2\sigma_{b,L}^2\,\frac{2\sigma_L^2}{p_{L-1}}
\sum_{j} (h_j')^2
+ \Big(\frac{2\sigma_L^2}{p_{L-1}}\Big)^2
\sum_{i}\sum_{j} h_i^2 (h_j')^2,
\\
S_{12}^2
&= \Big(\frac{2\sigma_L^2}{p_{L-1}}\sum_{i} h_i h_i'\Big)
\Big(\frac{2\sigma_L^2}{p_{L-1}}\sum_{j} h_j h_j'\Big)
= \Big(\frac{2\sigma_L^2}{p_{L-1}}\Big)^2
\sum_{i}\sum_{j} h_i h_i' h_j h_j'.
\end{align}
Subtracting the two gives
\begin{align}
\det\mS &= S_{11}S_{22} - S_{12}^2
\\
&= 2\sigma_{b,L}^2\,\frac{2\sigma_L^2}{p_{L-1}}
\sum_{j} (h_j')^2
+ \Big(\frac{2\sigma_L^2}{p_{L-1}}\Big)^2
\Big(\sum_{i}\sum_{j} h_i^2 (h_j')^2
- \sum_{i}\sum_{j} h_i h_i' h_j h_j'\Big).
\end{align}
Splitting each of the two double sums in the bracket
into the three parts $i = j$, $i < j$ and $i > j$,
\begin{align}
&\sum_{i}\sum_{j} h_i^2 (h_j')^2
- \sum_{i}\sum_{j} h_i h_i' h_j h_j'
\\
&= \Big(\sum_{i} h_i^2 (h_i')^2
+ \sum_{i<j} h_i^2 (h_j')^2
+ \sum_{i>j} h_i^2 (h_j')^2\Big)
\\
&\qquad - \Big(\sum_{i} h_i^2 (h_i')^2
+ \sum_{i<j} h_i h_i' h_j h_j'
+ \sum_{i>j} h_i h_i' h_j h_j'\Big)
\\
&= \sum_{i<j} h_i^2 (h_j')^2
+ \sum_{i<j} h_j^2 (h_i')^2
- \sum_{i<j} h_i h_i' h_j h_j'
- \sum_{i<j} h_j h_j' h_i h_i'
\\
&= \sum_{i<j} \big(h_i^2 (h_j')^2 + h_j^2 (h_i')^2
- 2 h_i h_j' h_j h_i'\big)
= \sum_{i<j} (h_i h_j' - h_j h_i')^2,
\end{align}
where the second equality cancels the common term
$\sum_i h_i^2 (h_i')^2$ on both sides and renames the
indices $i$ and $j$ in the sums over $i > j$. Finally
we substitute
$\det\big[\begin{smallmatrix} 1 & h_j \\ 0 & h_j' \end{smallmatrix}\big]
= h_j'$ and
$\det\big[\begin{smallmatrix} h_i & h_j \\ h_i' & h_j' \end{smallmatrix}\big]
= h_i h_j' - h_j h_i'$.

(b) Given $\mathcal{F}$, $(g(\gamma(s)), g'(s))$ is a
centered Gaussian vector with covariance $\mS$. So the
density of $g(\gamma(s))$ at $0$ is
$(2\pi S_{11})^{-1/2}$, and given
$g(\gamma(s)) = 0$, $g'(s)$ is distributed as
$\mathcal{N}(0, S_{22} - S_{12}^2/S_{11})
= \mathcal{N}(0, \det\mS/S_{11})$, while the expected
absolute value of a
$\mathcal{N}(0, \det\mS/S_{11})$ variable is
$\big(2\det\mS/(\pi S_{11})\big)^{1/2}$. Therefore
\begin{align}
(2\pi S_{11})^{-1/2}\,
\Big(\frac{2\det\mS}{\pi S_{11}}\Big)^{1/2}
= \frac{\sqrt{\det\mS}}{\pi\,S_{11}}
= \frac{1}{\pi}\, r(\mS).
\end{align}
\end{proof}

Absorbing the variances of
$\Delta_0, \ldots, \Delta_{p_{L-1}}$ into the
coefficients, the value of $g$ along the circle
is the projection of a curve in $\R^{p_{L-1}+1}$ onto an
isotropic random direction. The $0$-th component of
this curve comes from the output bias and is constant,
and the other components are proportional to
$h_1, \ldots, h_{p_{L-1}}$. Each time the curve crosses
the hyperplane orthogonal to this direction, $g$
crosses zero once. So the faster the direction of the
curve turns, the more crossings there are. The quotient
rule computation in the proof gives the speed at which
the direction turns. The direction turns because the
points $(h_j, h_j')$ are not collinear with each other,
or not collinear with the bias direction $(1, 0)$, and
part (a) writes $\det\mS$ as a weighted sum of the
squared areas of these parallelograms. Part (b) shows
that this quantity combines the two ingredients of the
Rice formula, how far the process is from zero and how
fast it changes.

\begin{proposition}[Crossing density]\label{prop:cr_exact}
For every arc of every great circle and every
$\ell > 0$, $\E[N_\ell] = \ell\, \rho_{\mathrm{exact}}$,
where the expectation is over all parameters, and
\begin{align}\label{eq:cr_exact}
\rho_{\mathrm{exact}}
&\;:=\; \frac{1}{\pi}\, \E_{\mathcal F}\big[r(\mS)\big]
\;=\; \frac{1}{\pi}\,
\E_{\mathcal F}\!\left[\frac{\sqrt{S_{11}S_{22} - S_{12}^2}}
{S_{11}}
\,;\; S_{11} > 0\right] \notag\\
&\;=\; \frac{1}{\pi}\,
\E_{\mathcal F}\!\left[\frac{\Big(2\sigma_{b,L}^2\,
\frac{2\sigma_L^2}{p_{L-1}}\sum_{j}(h_j')^2
+ \big(\frac{2\sigma_L^2}{p_{L-1}}\big)^2
\sum_{i<j}(h_i h_j' - h_j h_i')^2\Big)^{1/2}}
{2\sigma_{b,L}^2
+ \frac{2\sigma_L^2}{p_{L-1}}\sum_{j} h_j^2}
\,;\; S_{11} > 0\right],
\end{align}
where the entries of $\mS$ are given by
\eqref{eq:cr_S}, the summation indices run over
$1, \ldots, p_{L-1}$, and $h_j$ and $h_j'$ are evaluated
at any fixed $s$.
\end{proposition}

\begin{proof}
Condition on $\mathcal{F}$. In this proof, index the
components of $\vw(s), \vxi \in \R^{p_{L-1}+1}$ from $0$
to $p_{L-1}$, and set
\begin{align}
w_0(s) &:= \sqrt2\,\sigma_{b,L},
&
w_j(s) &:= \sqrt{2\sigma_L^2/p_{L-1}}\;h_j(s),
\\
\xi_0 &:= \frac{\Delta_0}{\sqrt2\,\sigma_{b,L}},
&
\xi_j &:= \frac{\Delta_j}{\sqrt{2\sigma_L^2/p_{L-1}}},
\end{align}
where $j = 1, \ldots, p_{L-1}$; when $\sigma_{b,L} = 0$,
we drop the $0$-th component of both. By the variances
of $\Delta_j$ in \S\ref{app:cr_setting}, the components
of $\vxi$ are i.i.d.\ $\mathcal{N}(0, 1)$ and independent
of $\mathcal{F}$. Multiplying component by component
gives
\begin{align}
\langle \vxi, \vw(s) \rangle
= \Delta_0 + \sum_{j} \Delta_j h_j(s) = g(\gamma(s)),
\end{align}
and at every $s$ where $\vw$ is differentiable,
$w_0' = 0$ and \eqref{eq:cr_S} give, component by
component,
\begin{align}
\twonorm{\vw}^2 &= 2\sigma_{b,L}^2
+ \frac{2\sigma_L^2}{p_{L-1}}\sum_j h_j^2 = S_{11},
\\
\langle \vw, \vw' \rangle
&= \frac{2\sigma_L^2}{p_{L-1}}\sum_j h_j h_j' = S_{12},
\\
\twonorm{\vw'}^2
&= \frac{2\sigma_L^2}{p_{L-1}}\sum_j (h_j')^2 = S_{22}.
\end{align}
Since $h_j'$ exists except at finitely many $s$, $\vw$
is differentiable except at these finitely many $s$. At
an $s$ where $\vw$ is differentiable and
$S_{11}(s) > 0$, the first identity gives
$\vw \neq 0$. Differentiating
$\twonorm{\vw} = \langle \vw, \vw \rangle^{1/2}$ gives
$\frac{d}{ds}\twonorm{\vw} =
\langle \vw, \vw' \rangle/\twonorm{\vw}$, so the
quotient rule gives
\begin{align}
\frac{d}{ds}\,\frac{\vw}{\twonorm{\vw}}
&= \frac{\vw'}{\twonorm{\vw}}
- \frac{\vw}{\twonorm{\vw}^2}\,
\frac{\langle \vw, \vw' \rangle}{\twonorm{\vw}}
\\
&= \frac{\vw'}{\twonorm{\vw}}
- \frac{\langle \vw, \vw' \rangle}{\twonorm{\vw}^3}\,\vw .
\end{align}
Expanding its squared norm and substituting the three
identities,
\begin{align}
\Big\|\frac{d}{ds}\,\frac{\vw}{\twonorm{\vw}}\Big\|_2^2
&= \frac{\twonorm{\vw'}^2}{\twonorm{\vw}^2}
- 2\,\frac{\langle \vw, \vw' \rangle^2}{\twonorm{\vw}^4}
+ \frac{\langle \vw, \vw' \rangle^2\,\twonorm{\vw}^2}
{\twonorm{\vw}^6}
\\
&= \frac{\twonorm{\vw}^2\twonorm{\vw'}^2
- \langle \vw, \vw' \rangle^2}{\twonorm{\vw}^4}
= \frac{S_{11}S_{22} - S_{12}^2}{S_{11}^2}.
\end{align}
Taking the square root and comparing with
\eqref{eq:cr_r} gives
\begin{align}\label{eq:cr_speed}
\Big\|\frac{d}{ds}\,\frac{\vw}{\twonorm{\vw}}\Big\|_2
= r\big(\mS(s)\big),
\end{align}
that is, $r(\mS)$ is the speed at which the direction
of $\vw$ moves on the unit sphere.

On an interval where $\vw \neq 0$, the crossings of
$g(\gamma(s))$ are the values of $s$ at which the curve
$\vw/\twonorm{\vw}$ on the unit sphere crosses the great
hypersphere $\vxi^\perp$. The direction of $\vxi$ is
uniformly distributed, and the spherical Crofton formula
\citep{Santalo1976} states that the expected number of
intersections of a curve on the unit sphere with a
uniformly random great hypersphere equals the length of
the curve divided by $\pi$. The curve is piecewise
analytic, so for almost every $\vxi$ it meets
$\vxi^\perp$ transversally and the intersection points
avoid its finitely many corners, and every intersection
point is then a crossing. On an interval where
$\vw = 0$, the function $s \mapsto g(\gamma(s))$ is
identically zero and has no crossings. An isolated zero
of $\vw$ can occur only when $\sigma_{b,L} = 0$, and it
requires two units to change their activation state at
the same $s$, or some pre-activation to reach zero
without changing sign, so it has probability zero. The
Crofton formula gives the first equality below.
Identity \eqref{eq:cr_speed} holds except at finitely
many $s$, and these $s$ do not affect the integral, so
the second equality holds,
\begin{align}
\E\big[N_\ell \,\big|\, \mathcal{F}\big]
\;=\; \frac{1}{\pi} \int_0^\ell
\left\| \frac{d}{ds}
\frac{\vw}{\twonorm{\vw}} \right\|_2
\mathbf{1}\{S_{11}(s) > 0\}\, ds
\;=\; \frac{1}{\pi} \int_0^\ell r\big(\mS(s)\big)\, ds .
\end{align}
We take the expectation over $\mathcal{F}$ and exchange
it with the integral, which is permitted because the
integrand is nonnegative. By
Lemma~\ref{lem:cr_rotation}, the expectation of the
integrand depends neither on $s$ nor on the circle,
which gives $\E[N_\ell] = \ell\,\rho_{\mathrm{exact}}$.
The second equality of \eqref{eq:cr_exact} is
\eqref{eq:cr_r}. For the third equality,
Lemma~\ref{lem:cr_readings}(a) gives
\begin{align}
S_{11}S_{22} - S_{12}^2
= 2\sigma_{b,L}^2\,\frac{2\sigma_L^2}{p_{L-1}}
\sum_{j}(h_j')^2
+ \Big(\frac{2\sigma_L^2}{p_{L-1}}\Big)^2
\sum_{i<j}(h_i h_j' - h_j h_i')^2,
\end{align}
and we substitute $S_{11} = 2\sigma_{b,L}^2
+ \frac{2\sigma_L^2}{p_{L-1}}\sum_{j} h_j^2$.
\end{proof}

We count crossings through the Crofton formula because,
given $\mathcal{F}$, $s \mapsto g(\gamma(s))$ is only
piecewise smooth. By Lemma~\ref{lem:cr_readings}(b),
the integrand is the Kac--Rice intensity
\citep{Rice1944,Rice1945} of the zeros of the Gaussian process
$s \mapsto g(\gamma(s))$ given $\mathcal{F}$, so
Proposition~\ref{prop:cr_exact} is the Rice formula
applied conditionally on $\mathcal{F}$. The output
weights do not enter the result, because the Crofton
formula integrates over
$(\Delta_0, \ldots, \Delta_{p_{L-1}})$, and given
$\mathcal{F}$ the expected number of crossings depends
only on $\mS$.

\subsection{The estimate
\texorpdfstring{$\rho_L$}{rho\_L}}\label{app:cr_mean}

The crossing density is the expectation of $r(\mS)$.
Since $r$ is a nonlinear function of the random matrix
$\mS$, and the distribution of $\mS$ depends on the
parameters of layers $1, \ldots, L-1$, this expectation has no closed form.
Our approach is to move the expectation inside $r$ and
evaluate $r$ at the expected matrix,
\begin{align}\label{eq:cr_rhoL_def}
\rho_L \;:=\; \frac{1}{\pi}\, r\big(\E_{\mathcal F}[\mS]\big).
\end{align}
This requires only the three entries of
$\E_{\mathcal F}[\mS]$. By reflection symmetry the
off-diagonal entry is zero. The upper-left entry is the
mean square of $g$, which measures how far $g$ is from
zero, and it equals the quantity $2q^{(L)}$ of
\eqref{eq:q_recursion}. The lower-right entry is the mean square of the
derivative of $g$ along the circle, which measures how
fast $g$ changes. Within a cell the gradient of $g$ is
given by the zonotope generators, so this entry is the
generator energy $\BdComp_L$ times a constant that
depends only on $p_0$. Hence $\rho_L$ is proportional to
$\sqrt{\BdComp_L/q^{(L)}}$, which is
\eqref{eq:rhoL_thm}.

The estimate is accurate because $\mS$ is a sum of
$p_{L-1}$ terms, one from each hidden unit. At large
width $\mS$ concentrates around $\E_{\mathcal F}[\mS]$,
so $\E_{\mathcal F}[r(\mS)]$ and
$r(\E_{\mathcal F}[\mS])$ differ by a small amount. The
relative difference between them comes from
the fluctuation of $\mS$, that is, from the relative
variances of the entries of $\mS$, and
\S\ref{app:cr_error} computes this difference.

\begin{figure}[t]
\centering
\includegraphics[width=\linewidth]{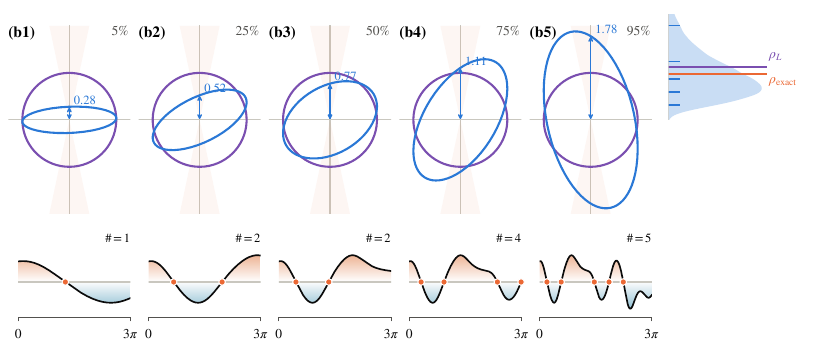}
\caption{Five networks with $p_0 = 50$, $L = 4$, hidden widths
$16$, $\sigma_w^2 = 2$ and $\sigma_b^2 = 0.5$, taken at
the $5\%$, $25\%$, $50\%$, $75\%$ and $95\%$ quantiles
of $r(\mS)/r(\E_{\mathcal F}[\mS])$ over
$2\times 10^5$ networks. Panel (b3) is the median
network, drawn thick in
Figure~\ref{fig:main_crossing}(b).
Top: the covariance ellipse of $(g, \partial_s g)$ of
each network (blue), rescaled to half-width $1$, so
that the averaged ellipse $\E_{\mathcal F}[\mS]$ is the
unit circle (purple). The number is the height of the
ellipse at $g = 0$, which equals
$r(\mS)/r(\E_{\mathcal F}[\mS])$. A path crosses zero
within the next $ds$ exactly when
$|g| < |\partial_s g|\,ds$ (orange cone), and a taller
ellipse puts a larger share of its mass in the cone.
Bottom: a stationary Gaussian path on an arc of length
$3\pi$ whose value and derivative have variances $1$
and $x^2$, where $x$ is the height above, so that it
has the same $r$ as the ellipse. The five paths are
rescalings $s \mapsto Z(xs)$ of one path $Z$, so the
number of crossings (orange, count at right) grows
with the height.
Right: the distribution of the heights (blue), the
five heights (ticks), their mean
$\rho_{\mathrm{exact}}/\rho_L$ (orange) and the height
$1$ of the averaged ellipse (purple). The relative gap
between the orange and the purple line is $\delta$.}
\label{fig:app_inst_b}
\end{figure}

Figure~\ref{fig:app_inst_b} shows the matrices $\mS$ of
five networks and the crossings they produce. Each
ellipse is rescaled so that its half-width along $g$ is
$1$. After this rescaling, $\E_{\mathcal F}[\mS]$
becomes the unit circle, and the height of an ellipse
at $g = 0$ equals $r(\mS)/r(\E_{\mathcal F}[\mS])$. A
Gaussian path whose value and derivative have the
covariance $\mS$ crosses zero at the rate $r(\mS)/\pi$,
so a taller ellipse gives more crossings. The exact
density $\rho_{\mathrm{exact}}$ averages the heights,
whereas $\rho_L$ is the height of the averaged
ellipse.

\begin{lemma}\label{lem:cr_mean}
At every $s$ and at every finite width,
\begin{align}\label{eq:cr_mean}
\E_{\mathcal F}\big[\mS\big] \;=\;
\begin{pmatrix} \lambda_0 & 0 \\ 0 & \lambda_2 \end{pmatrix},
\qquad
\lambda_0 = 2\,q^{(L)},
\qquad
\lambda_2 = \frac{4}{p_0}\prod_{l=1}^{L}\frac{\sigma_l^2}{2}
= \frac{\BdComp_L}{2(1 + 1/\pi)\,p_0},
\end{align}
where $q^{(1)} = \sigma_1^2 R^2/p_0 + \sigma_{b,1}^2$
and, for $l = 2, \ldots, L$,
$q^{(l)} = \frac{\sigma_l^2}{2} q^{(l-1)} + \sigma_{b,l}^2$,
which is \eqref{eq:q_recursion} with the per-layer
variances $\sigma_l^2, \sigma_{b,l}^2$.
\end{lemma}

In Rice's notation, $\lambda_0$ and $\lambda_2$ are the
zeroth and second spectral moments of
$s \mapsto g(\gamma(s))$. By
Lemma~\ref{lem:cr_mean},
\begin{align}\label{eq:cr_rhoL}
\rho_L \;=\; \frac{1}{\pi}\sqrt{\frac{\lambda_2}{\lambda_0}}
\;=\; \kappa(p_0)\,\sqrt{\frac{\BdComp_L}{q^{(L)}}},
\qquad
\kappa(p_0) \;:=\;
\frac{1}{2\pi\sqrt{(1 + 1/\pi)\,p_0}},
\end{align}
which is a deterministic number that can be computed at
every finite width.

Multiplying $\mW^{(L-1)}$, $\vb^{(L-1)}$ and $\vb^{(L)}$
by $t > 0$ multiplies every $h_j$, every $h_j'$ and
$\sigma_{b,L}$ by $t$, and therefore, by
\eqref{eq:cr_S}, multiplies $\mS$ by $t^2$. This
multiplies $\BdComp_L$ and $q^{(L)}$ by $t^2$ and leaves
$\rho_{\mathrm{exact}}$ and $\rho_L$ unchanged. When all
biases are zero, multiplying the weights of any one
hidden layer by $t$ has the same effect. So $\BdComp_L$
grows under such a rescaling while the crossing density
stays the same.

When all biases are zero, the recursion gives
$q^{(L)} = \frac{2R^2}{p_0}\prod_{l=1}^{L}\frac{\sigma_l^2}{2}$,
hence $\lambda_0 = R^2\lambda_2$, and
\begin{align}\label{eq:cr_rhoL_zero}
\rho_L \;=\; \frac{1}{\pi R}
\end{align}
holds for every depth, every width and every choice of
the weight variances. This is the crossing density of a
hyperplane through the origin, which meets every great
circle twice in a length of $2\pi R$.

For $l = 1, \ldots, L-1$ and unit $i$ of unit set $l$,
we write its pre-activation as
\begin{align}
y^{(l)}_i \;:=\; \sum_{k=1}^{p_{l-1}} W^{(l)}_{ik}
h^{(l-1)}_k + b^{(l)}_i .
\end{align}
It is a function of $\vx$, and by \eqref{eq:layer},
$h^{(l)}_i = (y^{(l)}_i)^+$.
The proof of Lemma~\ref{lem:cr_mean} uses two facts.

\begin{lemma}\label{lem:cr_signflip}
Let the random pair
$(\boldsymbol\theta, \beta) \in \R^m \times \R$ satisfy
$(\boldsymbol\theta, \beta)
\stackrel{d}{=} (-\boldsymbol\theta, -\beta)$, let
$\boldsymbol v \in \R^m$ be a deterministic vector, and
let
$\zeta := \langle \boldsymbol\theta, \boldsymbol v \rangle
+ \beta$. Let $\varphi$ be an integrable function of
$(\boldsymbol\theta, \beta)$ with real or real-matrix
values that satisfies
$\varphi(-\boldsymbol\theta, -\beta)
= \varphi(\boldsymbol\theta, \beta)$. If $\varphi$
vanishes on $\{\zeta = 0\}$, or if $\zeta \neq 0$ almost
surely, then
\begin{align}
\E\big[\mathbf{1}\{\zeta > 0\}\,
\varphi(\boldsymbol\theta, \beta)\big]
= \frac12\,\E\big[\varphi(\boldsymbol\theta, \beta)\big].
\end{align}
\end{lemma}

\begin{proof}
The map $(\boldsymbol\theta, \beta) \mapsto
(-\boldsymbol\theta, -\beta)$ preserves the
distribution and preserves $\varphi$, and it sends
$\zeta$ to $-\zeta$, hence sends
$\mathbf{1}\{\zeta > 0\}$ to $\mathbf{1}\{\zeta < 0\}$.
Therefore $\E[\mathbf{1}\{\zeta > 0\}\varphi]
= \E[\mathbf{1}\{\zeta < 0\}\varphi]$. Adding the two
gives
$2\E[\mathbf{1}\{\zeta > 0\}\varphi]
= \E[\varphi] - \E[\mathbf{1}\{\zeta = 0\}\varphi]$,
and under either assumption the last term is zero.
\end{proof}

\begin{lemma}\label{lem:cr_iso}
For $\vx \neq 0$ and $\Phi^{(L-2)}_\Cell$ at $\vx$,
\begin{align}\label{eq:cr_iso}
\E\big[\Phi^{(L-2)\top}_\Cell\Phi^{(L-2)}_\Cell\big]
\;=\; \frac{p_{L-2}}{p_0}
\prod_{l=1}^{L-2}\frac{\sigma_l^2}{2}\;\mI,
\end{align}
where $\Phi^{(L-2)}_\Cell = \mI$ when $L = 2$.
\end{lemma}

\begin{proof}
Let $\mD^{(l)}$ be the diagonal matrix formed by the
activation indicators
$\mathbf{1}\{y^{(l)}_i > 0\}$ ($i = 1, \ldots, p_l$) of
unit set $l$ at $\vx$.
Let $\Phi^{(0)} := \mI$ and, for $l \geq 1$,
$\Phi^{(l)} := \mD^{(l)}\mW^{(l)}\Phi^{(l-1)}$, so that
$\Phi^{(l)}$ is $\Phi^{(l)}_\Cell$ at $\vx$. Fix
$l \geq 1$ and condition on layers $1, \ldots, l-1$;
then $\Phi^{(l-1)}$ and $\vh^{(l-1)}$ are deterministic.
Since $\mD^{(l)}$ is diagonal with diagonal entries $0$
or $1$, we have $\mD^{(l)\top}\mD^{(l)} = \mD^{(l)}$,
and $\mW^{(l)\top}\mD^{(l)}\mW^{(l)}$ is the weighted
sum of the outer products
$\mW^{(l)\top}_{i,:}\mW^{(l)}_{i,:}$ of the rows
$\mW^{(l)}_{i,:}$ of $\mW^{(l)}$, where the weight is the
$i$-th diagonal entry of $\mD^{(l)}$.
Therefore
\begin{align}
\Phi^{(l)\top}\Phi^{(l)}
= \Phi^{(l-1)\top}\mW^{(l)\top}\mD^{(l)}\mW^{(l)}\Phi^{(l-1)}
= \Phi^{(l-1)\top}\Big(\sum_{i=1}^{p_l}
\mathbf{1}\{y^{(l)}_i > 0\}\,
\mW^{(l)\top}_{i,:}\mW^{(l)}_{i,:}\Big)\Phi^{(l-1)} .
\end{align}
When $\vh^{(l-1)} \neq 0$, take, for row $i$,
$\boldsymbol\theta = \mW^{(l)\top}_{i,:}$,
$\beta = b^{(l)}_i$ and $\boldsymbol v = \vh^{(l-1)}$.
Then $\zeta = y^{(l)}_i$ is a centered Gaussian variable
with positive variance, and taking
$\varphi(\boldsymbol\theta, \beta)
= \boldsymbol\theta\boldsymbol\theta^{\!\top}$ in
Lemma~\ref{lem:cr_signflip} gives
\begin{align}
\E\big[\mathbf{1}\{y^{(l)}_i > 0\}\,
\mW^{(l)\top}_{i,:}\mW^{(l)}_{i,:}\big]
= \frac12\,\E\big[\mW^{(l)\top}_{i,:}\mW^{(l)}_{i,:}\big]
= \frac{\sigma_l^2}{2p_{l-1}}\,\mI .
\end{align}
Summing over $i$ gives
$\E[\Phi^{(l)\top}\Phi^{(l)} \mid \text{layers } 1,
\ldots, l-1] = \frac{p_l\sigma_l^2}{2p_{l-1}}\,
\Phi^{(l-1)\top}\Phi^{(l-1)}$. When $\vh^{(l-1)} = 0$
and $l \geq 2$, no unit of unit set $l-1$ is active, so
$\mD^{(l-1)} = 0$ and $\Phi^{(l-1)} = 0$, and both sides
of the same identity are zero. When $l = 1$ we have
$\vh^{(0)} = \vx \neq 0$. Taking expectations and
iterating from $l = 1$ to $l = L-2$,
\begin{align}
\E\big[\Phi^{(L-2)\top}\Phi^{(L-2)}\big]
= \prod_{l=1}^{L-2}\frac{p_l\sigma_l^2}{2p_{l-1}}\;\mI
= \frac{p_{L-2}}{p_0}\prod_{l=1}^{L-2}\frac{\sigma_l^2}{2}\;\mI,
\end{align}
where the second equality cancels
$p_1, \ldots, p_{L-3}$.
\end{proof}

\emph{$S_{11}$.} For $l = 1, \ldots, L-1$ and unit $i$
of unit set $l$, condition on layers $1, \ldots, l-1$
and take $\boldsymbol\theta = \mW^{(l)\top}_{i,:}$,
$\beta = b^{(l)}_i$ and $\boldsymbol v = \vh^{(l-1)}$, so
that $\zeta = y^{(l)}_i$. Taking $\varphi = \zeta^2$ in
Lemma~\ref{lem:cr_signflip}, which vanishes on
$\{\zeta = 0\}$, shows that the second moment of
$h^{(l)}_i$ is $\frac12\E[(y^{(l)}_i)^2]$. Since the rows
of $\mW^{(l)}$ are independent of $\vh^{(l-1)}$,
$\E[(y^{(l)}_i)^2] = \frac{\sigma_l^2}{p_{l-1}}
\E\twonorm{\vh^{(l-1)}}^2 + \sigma_{b,l}^2$. This is
the recursion for $q^{(l)}$, and at $l = 1$ the
input satisfies $\twonorm{\vx}^2 = R^2$. In particular
$\E[h_j^2] = \frac12 q^{(L-1)}$. At the output, by
\eqref{eq:cr_S},
\begin{align}
\begin{aligned}
\E[S_{11}]
&= 2\sigma_{b,L}^2 + \frac{2\sigma_L^2}{p_{L-1}}
\sum_{j=1}^{p_{L-1}}\E[h_j^2]
= 2\sigma_{b,L}^2 + \frac{2\sigma_L^2}{p_{L-1}}\cdot
p_{L-1}\cdot\frac12 q^{(L-1)}
\\
&= 2\Big(\frac{\sigma_L^2}{2}q^{(L-1)} + \sigma_{b,L}^2\Big)
= 2q^{(L)}.
\end{aligned}
\end{align}

\emph{$S_{22}$.} Condition on layers
$1, \ldots, L-2$, and let $\gamma(s)$ lie in a cell
$\Cell$ of Section~\ref{sec:result}. With
$\mA = \mW^{(L-1)}$, write $\Phi := \Phi^{(L-2)}_\Cell$.
By the definitions in \S\ref{app:cr_setting},
$\vu_j^{\!\top}$ is the $j$-th row of $\mA\Phi$, and
$\nu_j$ is the constant term of the pre-activation of
unit $j$ in $\Cell$. Let $d_j \in \{0, 1\}$ indicate
whether unit $j$ is active at $\gamma(s)$; then
$h_j = d_j(\langle \vu_j, \gamma \rangle + \nu_j)$.
Since $d_j$ and $\nu_j$ do not depend on $s$ within the
cell, differentiating in $s$ gives
$h_j' = d_j\langle \vu_j, \dot\gamma \rangle$.
From $\langle \vu_j, \dot\gamma \rangle =
\mA_{j,:}\Phi\dot\gamma$ we obtain
$\langle \vu_j, \dot\gamma \rangle^2
= \dot\gamma^{\!\top}\Phi^{\!\top}
(\mA_{j,:}^{\!\top}\mA_{j,:})\,\Phi\dot\gamma$.
When $\vh^{(L-2)}(\gamma(s)) \neq 0$, take
$\boldsymbol\theta = \mA_{j,:}^{\!\top}$,
$\beta = b^{(L-1)}_j$ and
$\boldsymbol v = \vh^{(L-2)}(\gamma(s))$. Then
$\zeta = y^{(L-1)}_j$ is a centered Gaussian variable
with positive variance,
$\mathbf{1}\{\zeta > 0\} = d_j$, and $\Phi$ is
independent of $\mA_{j,:}$. Taking
$\varphi(\boldsymbol\theta, \beta)
= \boldsymbol\theta\boldsymbol\theta^{\!\top}$ in
Lemma~\ref{lem:cr_signflip} gives
$\E[d_j\mA_{j,:}^{\!\top}\mA_{j,:}] = \frac12
\E[\mA_{j,:}^{\!\top}\mA_{j,:}]$, and substituting this
into the expression above gives
$\E[d_j \langle \vu_j, \dot\gamma \rangle^2] = \frac12
\E\langle \vu_j, \dot\gamma \rangle^2$. When
$\vh^{(L-2)} = 0$, both sides are zero because
$\Phi = 0$. The entries of $\mA$ have variance
$\sigma_{L-1}^2/p_{L-2}$ and are independent of $\Phi$,
so by Lemma~\ref{lem:cr_iso},
\begin{align}
\E\big[\vu_j\vu_j^{\!\top}\big]
\;=\; \frac{\sigma_{L-1}^2}{p_{L-2}}\,
\E\big[\Phi^{\!\top}\Phi\big]
\;=\; \frac{2}{p_0}\prod_{l=1}^{L-1}\frac{\sigma_l^2}{2}\;\mI,
\end{align}
and $\twonorm{\dot\gamma} = 1$ gives
$\E\langle \vu_j, \dot\gamma \rangle^2
= \dot\gamma^{\!\top}\E[\vu_j\vu_j^{\!\top}]\dot\gamma
= \frac{2}{p_0}\prod_{l=1}^{L-1}\frac{\sigma_l^2}{2}$.
From $h_j' = d_j\langle \vu_j, \dot\gamma \rangle$ we
obtain
$\E[(h_j')^2] = \E[d_j\langle \vu_j, \dot\gamma
\rangle^2] = \frac{1}{p_0}\prod_{l=1}^{L-1}
\frac{\sigma_l^2}{2}$. Summing over the $p_{L-1}$ units
by \eqref{eq:cr_S},
\begin{align}
\E[S_{22}]
= \frac{2\sigma_L^2}{p_{L-1}}\cdot p_{L-1}\cdot
\frac{1}{p_0}\prod_{l=1}^{L-1}\frac{\sigma_l^2}{2}
= \frac{4}{p_0}\cdot\frac{\sigma_L^2}{2}
\prod_{l=1}^{L-1}\frac{\sigma_l^2}{2}
= \frac{4}{p_0}\prod_{l=1}^{L}\frac{\sigma_l^2}{2}.
\end{align}
Dividing
$\BdComp_L = 8(1 + \frac1\pi)\prod_{l=1}^{L}
\frac{\sigma_l^2}{2}$ \eqref{eq:app_closed} by this
value gives $2(1 + \frac1\pi)p_0$.

\emph{$S_{12}$.} At $s = 0$, the reflection
$\ve_2 \mapsto -\ve_2$ fixes $\gamma(0)$ and maps
$\gamma(s)$ to $\gamma(-s)$. By
Lemma~\ref{lem:cr_rotation},
$(h_1(0), \ldots, h_{p_{L-1}}(0), h_1'(0), \ldots,
h_{p_{L-1}}'(0))$ and $(h_1(0), \ldots, h_{p_{L-1}}(0),
-h_1'(0), \ldots, -h_{p_{L-1}}'(0))$ have the same
distribution, so by \eqref{eq:cr_S},
$\E[S_{12}(0)] = \frac{2\sigma_L^2}{p_{L-1}}
\sum_{j=1}^{p_{L-1}}\E[h_j(0)h_j'(0)] = 0$. By rotation,
the same conclusion holds at every $s$. \qed

\subsection{Error at finite width}%
\label{app:cr_error}

In \S\ref{app:cr_exact} and \S\ref{app:cr_mean} we
obtained the expected number of crossings of the
decision boundary per unit arc length along a great
circle of the input space,
$\rho_{\mathrm{exact}}
= \frac{1}{\pi}\E_{\mathcal F}[r(\mS)]$,
and its estimate
$\rho_L = \frac{1}{\pi} r(\E_{\mathcal F}[\mS])$.
This expected number is taken over (i) $\mathcal F$ and
(ii) $\{\Delta_j\}$. The expectation over
$\{\Delta_j\}$ is already carried out inside $r(\mS)$,
so the expectations in both formulas are over
$\mathcal F$ only.
The randomness of $\mathcal F$ makes $\mS$ a random
matrix. At infinite width, $\mS$ concentrates at
$\E_{\mathcal F}[\mS]$, and then
$\rho_{\mathrm{exact}}/\rho_L \to 1$.

At finite width we study the relative error between
$\rho_{\mathrm{exact}}$ and $\rho_L$,
\begin{align}\label{eq:cr_delta}
\delta := \frac{\rho_{\mathrm{exact}}}{\rho_L} - 1
= \frac{\E_{\mathcal F}[r(\mS)]}{r(\E_{\mathcal F}[\mS])} - 1 .
\end{align}
We show that $\rho_L$ slightly overestimates
$\rho_{\mathrm{exact}}$, and that the overestimate
decreases as the width grows. When all biases are zero,
$\delta$ has an exact product formula in which each
hidden unit set contributes one factor, and this factor
tends to $1$ exponentially in the width of that unit set.
When the biases are nonzero, we regard $\delta$ as a
function of the inverse widths
$1/p_1, \ldots, 1/p_{L-1}$ of the hidden unit sets and
compute its first-order term in these inverses,
$\sum_{l=1}^{L-1} c_l/p_l$, where every coefficient
satisfies $c_l \le 0$.

To compute $\delta$, we compare the random matrix $\mS$
with its expectation under the distribution of
$\mathcal F$. Since handling all of $\mathcal F$ at once
is hard, we start from the input unit set. The matrix
$\mS^{(0)}$ at the input has no randomness at all. With
each additional layer, $\mS$ depends on one more layer
of random weights. We compute how much the deviation
grows when one layer is added, and then combine the
layers.

For $l = 1, \ldots, L-1$ and unit $i$ of unit set $l$,
following the notation $h_j(s)$, we write
$y^{(l)}_i(s) := y^{(l)}_i(\gamma(s))$ and
$h^{(l)}_i(s) := h^{(l)}_i(\gamma(s))$, so that by
\eqref{eq:layer}, $h^{(l)}_i(s) = (y^{(l)}_i(s))^+$. We
also write $y^{(l)\prime}_i(s)$ and $h^{(l)\prime}_i(s)$
for their derivatives in $s$. At every $s$ where unit
$i$ does not change its activation state,
\begin{align}
h^{(l)}_i = \mathbf{1}\{y^{(l)}_i > 0\}\, y^{(l)}_i,
\qquad
h^{(l)\prime}_i = \mathbf{1}\{y^{(l)}_i > 0\}\,
y^{(l)\prime}_i .
\end{align}
For $l = L-1$ this definition is the definition of
$h_j(s)$. By the convention $\vh^{(0)} = \vx$ of
\eqref{eq:layer}, $h^{(0)}_k(s) = \gamma_k(s)$ is the
$k$-th coordinate of the circle and
$h^{(0)\prime}_k(s) = \dot\gamma_k(s)$.
For $l = 0, \ldots, L-1$, the Gram matrix of unit set
$l$ is
\begin{align}\label{eq:cr_layer_gram}
\mS^{(l)} \;:=\; \sum_{i=1}^{p_l}
\begin{bmatrix} (h^{(l)}_i)^2 & h^{(l)}_i h^{(l)\prime}_i \\
h^{(l)}_i h^{(l)\prime}_i & (h^{(l)\prime}_i)^2
\end{bmatrix}.
\end{align}

\begin{proposition}[Layer-wise recursion for $\mS$]%
\label{prop:cr_recursion}
Fix $s$.
\begin{enumerate}
\item[(a)] The starting point is the deterministic
matrix $\mS^{(0)} = \mathrm{diag}(R^2, 1)$.
\item[(b)] The end point satisfies
$\mS = 2\sigma_{b,L}^2\,\mathrm{diag}(1, 0)
+ \frac{2\sigma_L^2}{p_{L-1}}\,\mS^{(L-1)}$.
\item[(c)] For $l = 1, \ldots, L-1$, conditionally on
layers $1, \ldots, l-1$, the two-dimensional vectors
$(y^{(l)}_i, y^{(l)\prime}_i)$, $i = 1, \ldots, p_l$,
are independent and identically distributed as a
centered Gaussian with covariance matrix
\begin{align}\label{eq:cr_layer_cov}
\frac{\sigma_l^2}{p_{l-1}}\,\mS^{(l-1)}
+ \sigma_{b,l}^2\,\mathrm{diag}(1, 0).
\end{align}
When no unit of unit set $l$ changes its activation
state at $\gamma(s)$,
\begin{align}\label{eq:cr_layer_rec}
\mS^{(l)} = \sum_{i=1}^{p_l}
\mathbf{1}\{y^{(l)}_i > 0\}
\begin{bmatrix} y^{(l)}_i \\ y^{(l)\prime}_i \end{bmatrix}
\begin{bmatrix} y^{(l)}_i & y^{(l)\prime}_i \end{bmatrix}.
\end{align}
\end{enumerate}
\end{proposition}

\begin{proof}
(a) At $l = 0$, substitute $h^{(0)}_k = \gamma_k$ and
$h^{(0)\prime}_k = \dot\gamma_k$, and then
$\twonorm{\gamma} = R$, $\langle \gamma, \dot\gamma
\rangle = 0$ and $\twonorm{\dot\gamma} = 1$, to obtain
\begin{align}
\mS^{(0)}
= \begin{bmatrix} \sum_k \gamma_k^2 &
\sum_k \gamma_k\dot\gamma_k \\
\sum_k \gamma_k\dot\gamma_k & \sum_k \dot\gamma_k^2
\end{bmatrix}
= \begin{bmatrix} \twonorm{\gamma}^2 &
\langle \gamma, \dot\gamma \rangle \\
\langle \gamma, \dot\gamma \rangle & \twonorm{\dot\gamma}^2
\end{bmatrix}
= \begin{bmatrix} R^2 & 0 \\ 0 & 1 \end{bmatrix}.
\end{align}
(b) At $l = L-1$, $\mS^{(L-1)}$ equals the sum over $j$
in \eqref{eq:cr_S}, so
\begin{align}\label{eq:cr_S_layer}
\mS \;=\; 2\sigma_{b,L}^2
\begin{bmatrix} 1 & 0 \\ 0 & 0 \end{bmatrix}
+ \frac{2\sigma_L^2}{p_{L-1}}\,\mS^{(L-1)}.
\end{align}

(c) At $\gamma(s)$, substitute the definition of
$y^{(l)}_i$,
$y^{(l)}_i = \sum_{k} W^{(l)}_{ik} h^{(l-1)}_k
+ b^{(l)}_i$, where the sum over $k$ runs from $1$ to
$p_{l-1}$. Since $W^{(l)}_{ik}$ and $b^{(l)}_i$ do not
depend on $s$,
$y^{(l)\prime}_i = \sum_k W^{(l)}_{ik} h^{(l-1)\prime}_k$.
Together,
\begin{align}\label{eq:cr_layer_step}
\begin{bmatrix} y^{(l)}_i \\ y^{(l)\prime}_i \end{bmatrix}
\;=\; \sum_{k=1}^{p_{l-1}} W^{(l)}_{ik}
\begin{bmatrix} h^{(l-1)}_k \\ h^{(l-1)\prime}_k
\end{bmatrix}
\;+\; \begin{bmatrix} b^{(l)}_i \\ 0 \end{bmatrix}.
\end{align}
Conditionally on layers $1, \ldots, l-1$, every
$(h^{(l-1)}_k, h^{(l-1)\prime}_k)$ is deterministic.
Different $i$ use different rows of $\mW^{(l)}$ and
different $b^{(l)}_i$, so the pairs
$(y^{(l)}_i, y^{(l)\prime}_i)$ are independent and
identically distributed. Each pair is a linear
combination of the independent centered Gaussian
variables $W^{(l)}_{ik}$ and $b^{(l)}_i$, hence a
centered Gaussian vector. By
$\mathrm{Var}(W^{(l)}_{ik}) = \sigma_l^2/p_{l-1}$,
$\mathrm{Var}(b^{(l)}_i) = \sigma_{b,l}^2$ and their
independence, its covariance matrix is
\begin{align}
\sum_{k=1}^{p_{l-1}} \frac{\sigma_l^2}{p_{l-1}}
\begin{bmatrix} h^{(l-1)}_k \\ h^{(l-1)\prime}_k
\end{bmatrix}
\begin{bmatrix} h^{(l-1)}_k & h^{(l-1)\prime}_k
\end{bmatrix}
+ \sigma_{b,l}^2
\begin{bmatrix} 1 & 0 \\ 0 & 0 \end{bmatrix}
= \frac{\sigma_l^2}{p_{l-1}}\,\mS^{(l-1)}
+ \sigma_{b,l}^2\,\mathrm{diag}(1, 0),
\end{align}
where the equality substitutes the definition
\eqref{eq:cr_layer_gram} at index $l-1$. Finally,
substituting $h^{(l)}_i = \mathbf{1}\{y^{(l)}_i > 0\}\,
y^{(l)}_i$ and $h^{(l)\prime}_i
= \mathbf{1}\{y^{(l)}_i > 0\}\, y^{(l)\prime}_i$ into the
definition \eqref{eq:cr_layer_gram} at index $l$, and
using $\mathbf{1}\{\cdot\}^2 = \mathbf{1}\{\cdot\}$,
gives \eqref{eq:cr_layer_rec}.
\end{proof}

When $\sigma_{b,L} = 0$, part (b) shows that $\mS$ is
$2\sigma_L^2/p_{L-1}$ times $\mS^{(L-1)}$, so by the
invariance of $r$ under multiplication by a positive
number (stated after \eqref{eq:cr_r}),
$r(\mS) = r(\mS^{(L-1)})$.

With zero biases, conditionally on layers
$1, \ldots, l-1$ and on the number of active units of
unit set $l$, $\mS^{(l)}$ is a Wishart matrix. A Wishart
matrix has the property that its $r$ averages to the
value of $r$ at the scale matrix. We write
$\mathcal{W}_2(n, \mathbf{T})$ for the distribution of
the sum of the outer products of $n$ independent
$\mathcal{N}(0, \mathbf{T})$ vectors, that is, the
$2 \times 2$ Wishart distribution with $n$ degrees of
freedom and scale $\mathbf{T}$ \citep{Muirhead1982}.

\begin{lemma}[$r$ of a Wishart matrix]\label{lem:cr_wishart}
Let $\mathbf{K} \sim \mathcal{W}_2(n, \mathbf{T})$ with
$\mathbf{T} \succ 0$ and $n \geq 2$. Then
\begin{align}\label{eq:cr_wishart}
\E\big[r(\mathbf{K})\big] \;=\; r(\mathbf{T}).
\end{align}
\end{lemma}

\begin{proof}
We first separate out $\mathbf{T}$. Write
$\mathbf{K} = \mathbf{T}^{1/2}\mathbf{K}_0\mathbf{T}^{1/2}$
with $\mathbf{K}_0 \sim \mathcal{W}_2(n, \mI)$. Then
$\det\mathbf{K} = \det\mathbf{T}\,\det\mathbf{K}_0$. Let
$\boldsymbol\iota := (1, 0)^\top$ and
$\boldsymbol u := \mathbf{T}^{1/2}\boldsymbol\iota/
\twonorm{\mathbf{T}^{1/2}\boldsymbol\iota}$. It is a unit vector,
and $\twonorm{\mathbf{T}^{1/2}\boldsymbol\iota}^2
= \boldsymbol\iota^\top\mathbf{T}\boldsymbol\iota = \mathbf{T}_{11}$, so
\begin{align}
\mathbf{K}_{11}
= \boldsymbol\iota^\top\mathbf{T}^{1/2}\mathbf{K}_0\mathbf{T}^{1/2}\boldsymbol\iota
= \mathbf{T}_{11}\,\boldsymbol u^\top\mathbf{K}_0\boldsymbol u .
\end{align}
Take a rotation $\mathbf{Q}$ with
$\mathbf{Q}\boldsymbol u = \boldsymbol\iota$. Since $\mathbf{K}_0$
and $\mathbf{Q}\mathbf{K}_0\mathbf{Q}^\top$ have the
same distribution,
$(\boldsymbol u^\top\mathbf{K}_0\boldsymbol u,
\det\mathbf{K}_0)$ and $((\mathbf{K}_0)_{11},
\det\mathbf{K}_0)$ have the same distribution.
Substituting into \eqref{eq:cr_r},
\begin{align}
r(\mathbf{K})
= \frac{\sqrt{\det\mathbf{T}\,\det\mathbf{K}_0}}
{\mathbf{T}_{11}\,\boldsymbol u^\top\mathbf{K}_0\boldsymbol u}
\;\stackrel{d}{=}\;
\frac{\sqrt{\det\mathbf{T}}}{\mathbf{T}_{11}}\cdot
\frac{\sqrt{\det\mathbf{K}_0}}{(\mathbf{K}_0)_{11}}
= r(\mathbf{T})\, r(\mathbf{K}_0).
\end{align}
It therefore suffices to show $\E[r(\mathbf{K}_0)] = 1$.

Write $\mathbf{K}_0$ as the sum of the outer products of
$n$ independent $\mathcal{N}(0, \mI_2)$ vectors. Collect
the first coordinates of these $n$ vectors into
$\boldsymbol a \in \R^n$ and the second coordinates into
$\boldsymbol c \in \R^n$. Then $\boldsymbol a$ and
$\boldsymbol c$ are independent standard Gaussian
vectors, and
\begin{align}
(\mathbf{K}_0)_{11} = \twonorm{\boldsymbol a}^2,
\qquad
\det\mathbf{K}_0 = \twonorm{\boldsymbol a}^2
\twonorm{\boldsymbol c}^2
- \langle \boldsymbol a, \boldsymbol c \rangle^2 .
\end{align}
The latter is the squared area of the parallelogram
spanned by $\boldsymbol a$ and $\boldsymbol c$. Let
$\boldsymbol c_\perp$ be the component of
$\boldsymbol c$ orthogonal to $\boldsymbol a$. Then
this area equals
$\twonorm{\boldsymbol a}\,\twonorm{\boldsymbol c_\perp}$,
and so
\begin{align}
r(\mathbf{K}_0)
= \frac{\twonorm{\boldsymbol a}\,
\twonorm{\boldsymbol c_\perp}}{\twonorm{\boldsymbol a}^2}
= \frac{\twonorm{\boldsymbol c_\perp}}
{\twonorm{\boldsymbol a}},
\end{align}
which is the height of the parallelogram divided by the
length of its base. Given $\boldsymbol a$,
$\boldsymbol c_\perp$ is a standard Gaussian vector in
the ($n - 1$)-dimensional orthogonal complement of
$\boldsymbol a$, so
$\twonorm{\boldsymbol c_\perp}^2 \sim \chi^2_{n-1}$ and
$\twonorm{\boldsymbol a}^2 \sim \chi^2_n$, and the two
are independent. Using
$\E\sqrt{\chi^2_k} = \sqrt2\,
\EGamma(\frac{k+1}{2})/\EGamma(\frac k2)$ ($k \geq 1$)
and
$\E[1/\sqrt{\chi^2_k}] = \EGamma(\frac{k-1}{2})/
(\sqrt2\,\EGamma(\frac k2))$ ($k \geq 2$), where
$\EGamma$ is the Euler Gamma function,
\begin{align}
\E\big[r(\mathbf{K}_0)\big]
= \E\twonorm{\boldsymbol c_\perp}\;
\E\frac{1}{\twonorm{\boldsymbol a}}
= \sqrt2\,\frac{\EGamma(\frac n2)}{\EGamma(\frac{n-1}2)}
\cdot
\frac{\EGamma(\frac{n-1}2)}{\sqrt2\,\EGamma(\frac n2)}
= 1 .
\end{align}
\end{proof}

For $n = 1$, $\boldsymbol a$ and $\boldsymbol c$ are
collinear, the parallelogram has zero height, and
$r = 0$. The factor $1 - (1 + p_l)/2^{p_l}$ in
Proposition~\ref{prop:cr_zero} is the probability that
remains after this case (and the case of no active
unit) is removed.

\begin{proposition}[Zero bias]\label{prop:cr_zero}
If $\sigma_{b,1} = \cdots = \sigma_{b,L} = 0$, then
\begin{align}\label{eq:cr_zero}
\frac{\rho_{\mathrm{exact}}}{\rho_L}
\;=\; \frac{\E_{\mathcal F}[r(\mS)]}{r(\E_{\mathcal F}[\mS])}
\;=\; \prod_{l=1}^{L-1}
\Big(1 - \frac{1 + p_l}{2^{p_l}}\Big)
\end{align}
for every choice of the weight variances. The $l$-th
factor is the probability, conditionally on
$\vh^{(l-1)}(\gamma(s)) \neq 0$, that at least two units
of unit set $l$ are active at $\gamma(s)$.
\end{proposition}

\begin{proof}
For $l = 0, \ldots, L-1$, let
\begin{align}
t_l \;:=\; \frac{\E_{\mathcal F}[r(\mS^{(l)})]}
{r(\E_{\mathcal F}[\mS^{(l)}])}.
\end{align}
We show that $t_0 = 1$, that $t_{L-1}$ equals the
left-hand side of \eqref{eq:cr_zero}, and that each
added layer multiplies $t_l$ by the factor
$1 - (1 + p_l)/2^{p_l}$.

\emph{The two ends.} By
Proposition~\ref{prop:cr_recursion}(a),
$\mS^{(0)} = \mathrm{diag}(R^2, 1)$ is deterministic,
so $\E_{\mathcal F}[r(\mS^{(0)})] = r(\mS^{(0)})
= r(\E_{\mathcal F}[\mS^{(0)}])$, that is, $t_0 = 1$.
By Proposition~\ref{prop:cr_recursion}(b) and
$\sigma_{b,L} = 0$, $\mS = \alpha\,\mS^{(L-1)}$, where
$\alpha := 2\sigma_L^2/p_{L-1}$ is a deterministic positive
number. Hence
$\E_{\mathcal F}[\mS] = \alpha\,\E_{\mathcal F}[\mS^{(L-1)}]$,
and by the invariance of $r$ under multiplication by a
positive number,
\begin{align}
\frac{\E_{\mathcal F}[r(\mS)]}{r(\E_{\mathcal F}[\mS])}
= \frac{\E_{\mathcal F}[r(\alpha\,\mS^{(L-1)})]}
{r(\alpha\,\E_{\mathcal F}[\mS^{(L-1)}])}
= \frac{\E_{\mathcal F}[r(\mS^{(L-1)})]}
{r(\E_{\mathcal F}[\mS^{(L-1)}])}
= t_{L-1}.
\end{align}

\emph{The denominator.} Fix $l \geq 1$ and condition on
layers $1, \ldots, l-1$. By
Proposition~\ref{prop:cr_recursion}(c) and zero bias,
the pairs $(y^{(l)}_i, y^{(l)\prime}_i)$ are independent
and identically distributed as
$\mathcal{N}(0, \frac{\sigma_l^2}{p_{l-1}}\mS^{(l-1)})$.
When $\vh^{(l-1)} \neq 0$, take
$\boldsymbol\theta = \mW^{(l)\top}_{i,:}$, $\beta = 0$
and $\boldsymbol v = \vh^{(l-1)}$ in
Lemma~\ref{lem:cr_signflip}; then $\zeta = y^{(l)}_i$
has positive variance. Take $\varphi$ to be
$(y^{(l)}_i, y^{(l)\prime}_i)^{\top}
(y^{(l)}_i, y^{(l)\prime}_i)$,
which is an even function of $\boldsymbol\theta$. Then
\begin{align}
\E\Big[\mathbf{1}\{y^{(l)}_i > 0\}
\begin{bmatrix} y^{(l)}_i \\ y^{(l)\prime}_i \end{bmatrix}
\begin{bmatrix} y^{(l)}_i & y^{(l)\prime}_i \end{bmatrix}
\,\Big|\, \text{layers } 1, \ldots, l-1\Big]
= \frac12\cdot\frac{\sigma_l^2}{p_{l-1}}\,\mS^{(l-1)}.
\end{align}
When $\vh^{(l-1)} = 0$, we have $\mS^{(l-1)} = 0$ and
both sides are zero. Summing over $i$ and using
\eqref{eq:cr_layer_rec},
\begin{align}
\E\big[\mS^{(l)} \,\big|\, \text{layers } 1, \ldots, l-1\big]
= \frac{p_l\,\sigma_l^2}{2\,p_{l-1}}\,\mS^{(l-1)}.
\end{align}
Taking the expectation over layers $1, \ldots, l-1$
gives
$\E_{\mathcal F}[\mS^{(l)}] = \frac{p_l\sigma_l^2}{2p_{l-1}}
\E_{\mathcal F}[\mS^{(l-1)}]$. Iterating from $l = 1$,
every $\E_{\mathcal F}[\mS^{(l)}]$ is a positive multiple
of $\mS^{(0)}$, so by the invariance of $r$ under
multiplication by a positive number and
\eqref{eq:cr_r},
\begin{align}
r(\E_{\mathcal F}[\mS^{(l)}]) = r(\mS^{(0)})
= \frac{\sqrt{R^2 \cdot 1 - 0^2}}{R^2} = \frac1R,
\qquad l = 0, \ldots, L-1.
\end{align}

\emph{The numerator.} Fix $l \geq 1$ and condition on
layers $1, \ldots, l-1$, with $\vh^{(l-1)} \neq 0$. As
in the denominator, the pairs
$(y^{(l)}_i, y^{(l)\prime}_i)$ are independent and
identically distributed as
$\mathcal{N}(0, \frac{\sigma_l^2}{p_{l-1}}\mS^{(l-1)})$,
and the distribution of each pair is invariant under
$(y^{(l)}_i, y^{(l)\prime}_i) \mapsto
(-y^{(l)}_i, -y^{(l)\prime}_i)$. This map preserves the
matrix
$(y^{(l)}_i, y^{(l)\prime}_i)^{\top}
(y^{(l)}_i, y^{(l)\prime}_i)$
and reverses the sign of $y^{(l)}_i$. Therefore the
activation indicators $\mathbf{1}\{y^{(l)}_i > 0\}$ are
independent and identically distributed as
Bernoulli$(\frac12)$, and they are independent of these
matrices. By \eqref{eq:cr_layer_rec}, given that $n$
units are active, $\mS^{(l)}$ is the sum of the outer
products of $n$ independent
$\mathcal{N}(0, \frac{\sigma_l^2}{p_{l-1}}\mS^{(l-1)})$
vectors, that is, it follows
$\mathcal{W}_2(n, \frac{\sigma_l^2}{p_{l-1}}\mS^{(l-1)})$.
When $n \geq 2$ and $\mS^{(l-1)}$ has full rank, taking
$\mathbf{T} = \frac{\sigma_l^2}{p_{l-1}}\mS^{(l-1)}$ in
Lemma~\ref{lem:cr_wishart} and using the invariance of
$r$ under multiplication by a positive number gives
$\E[r(\mS^{(l)}) \mid n] = r(\frac{\sigma_l^2}{p_{l-1}}
\mS^{(l-1)}) = r(\mS^{(l-1)})$.
When $n \leq 1$, or when $\mS^{(l-1)}$ has rank one, the
vectors $(h^{(l)}_i, h^{(l)\prime}_i)$ of all active
units lie on a common line through the origin, and
$r(\mS^{(l)}) = 0$; in the latter case
$r(\mS^{(l-1)}) = 0$ as well.
When $\vh^{(l-1)} = 0$, all
$(y^{(l)}_i, y^{(l)\prime}_i)$ are zero, and
$r(\mS^{(l)}) = 0 = r(\mS^{(l-1)})$. In all cases
\begin{align}
\E\big[r(\mS^{(l)}) \,\big|\, \text{layers } 1, \ldots,
l-1\big]
\;=\; \Big(1 - \frac{1 + p_l}{2^{p_l}}\Big)\,
r(\mS^{(l-1)}),
\end{align}
because $1 - (1 + p_l)2^{-p_l}$ is the probability that
a $\mathrm{Bin}(p_l, \frac12)$ random variable is at
least $2$. Taking the expectation over layers
$1, \ldots, l-1$ gives
$\E_{\mathcal F}[r(\mS^{(l)})] = \big(1 - (1 + p_l)2^{-p_l}\big)
\,\E_{\mathcal F}[r(\mS^{(l-1)})]$.

\emph{Combining.} By the result for the denominator,
the denominator of every $t_l$ is $1/R$, so by the
result for the numerator, for $l = 1, \ldots, L-1$,
\begin{align}
t_l = R\,\E_{\mathcal F}[r(\mS^{(l)})]
= \Big(1 - \frac{1 + p_l}{2^{p_l}}\Big)\,
R\,\E_{\mathcal F}[r(\mS^{(l-1)})]
= \Big(1 - \frac{1 + p_l}{2^{p_l}}\Big)\, t_{l-1}.
\end{align}
Iterating from $t_0 = 1$ to $l = L-1$ gives
$t_{L-1} = \prod_{l=1}^{L-1}(1 - (1 + p_l)2^{-p_l})$, and
the result for the two ends then gives
\eqref{eq:cr_zero}.
\end{proof}

With zero biases, the error comes only from the event
that in some unit set at most one unit is active. In
that event the parallelogram in Lemma~\ref{lem:cr_wishart}
degenerates to a segment, $r = 0$, and there is no
crossing at that point. The probability of such an
event decreases exponentially in the width, so
$\delta$ has no term of order $1/p_{\min}$, where
$p_{\min} := \min_{1 \leq l \leq L-1} p_l$. At $L = 4$,
$p_l \equiv 8$ gives $\delta = -10.2\%$, and
$p_l \equiv 16$ gives $\delta = -0.078\%$.

Let $\mathbf{C}^{(l)}$ denote the covariance of the vector
$(y^{(l)}_i, y^{(l)\prime}_i)$ of unit set $l$,
conditioning on layers $1, \ldots, l-1$. By
Proposition~\ref{prop:cr_recursion}(c),
\begin{align}\label{eq:cr_layer_C}
\mathbf{C}^{(l)} = \frac{\sigma_l^2}{p_{l-1}}\,\mS^{(l-1)}
+ \sigma_{b,l}^2\,\mathrm{diag}(1, 0).
\end{align}
In the zero-bias argument, Lemma~\ref{lem:cr_wishart} reduces a
quantity of unit set $l$ to the same quantity of unit
set $l-1$. Conditioning on layers $1, \ldots, l-1$ and on
$n \geq 2$ active units, the lemma gives
$\E[r(\mS^{(l)}) \mid \cdots] = r(\mathbf{C}^{(l)})$.
With zero bias,
$\mathbf{C}^{(l)} = \frac{\sigma_l^2}{p_{l-1}}\mS^{(l-1)}$,
and $r$ is invariant under multiplication by a positive
number, so $r(\mathbf{C}^{(l)}) = r(\mS^{(l-1)})$. Each
application of the lemma therefore lowers the index of
the argument of $r$ by one, until it reaches the
deterministic matrix $\mS^{(0)}$.

With bias, the bias term in \eqref{eq:cr_layer_C} is
added only to the upper-left entry, and the output bias
adds $2\sigma_{b,L}^2$ to the upper-left entry of $\mS$ in
the same way. With zero bias, the upper-left and
lower-right entries of $\mS$ come from the same random
weights and are scaled together, and $r$ is invariant
under a common scale factor. A bias adds a constant
without fluctuation to the upper-left entry, which
reduces the relative fluctuation of that entry, while
the relative fluctuation of the lower-right entry stays
the same. The two entries then fluctuate by different
amounts, $r(\mathbf{C}^{(l)})$ fluctuates as a
consequence, and its expectation over layers
$1, \ldots, l-1$ is again the expectation of a nonlinear
function of a random matrix.

We treat this expectation by an expansion. At large
width, $\mS$ has small relative fluctuations around its
expectation. Expanding $r$ to second order around the
expectation, $\delta$ is determined by the variances and
covariances of the relative fluctuations of the entries
of $\mS$. These quantities can be computed layer by
layer. Each layer produces new fluctuations. Of the
fluctuation coming from the unit sets below, the part in
the lower-right entry is kept in full, and the part in
the upper-left entry is reduced by the bias, by a factor
set by the share of $q^{(l)}$ that comes from unit set
$l-1$. We first define the quantities that describe
these shares and fluctuations. Let
\begin{align}\label{eq:cr_chi}
\chi_l &\;:=\; \frac{\sigma_l^2\, q^{(l-1)}}{2\,q^{(l)}}
\quad (2 \leq l \leq L),
\\
\omega_l &\;:=\; \chi_{l+1}\chi_{l+2}\cdots\chi_L
\;=\; \frac{q^{(l)}}{q^{(L)}}\,
\frac{\sigma_{l+1}^2}{2}\,\frac{\sigma_{l+2}^2}{2}
\cdots\frac{\sigma_L^2}{2}
\quad (1 \leq l \leq L-1), \notag
\end{align}
where the second equality substitutes the definitions of
$\chi_{l+1}, \ldots, \chi_L$, and the factors
$q^{(l+1)}, \ldots, q^{(L-1)}$ in the numerator cancel
the same factors in the denominator.
Thus $\chi_l$ is the fraction of $q^{(l)}$ that comes
from unit set $l-1$ rather than from the bias of
layer $l$, and $\omega_l$ is the fraction of $q^{(L)}$
that comes from unit set $l$. For $l = 0, \ldots, L-1$,
let
\begin{align}
V^{(l)}_{11} &:= \frac{\mathrm{Var}(\mS^{(l)}_{11})}
{(\E\mS^{(l)}_{11})^2},
&
V^{(l)}_{22} &:= \frac{\mathrm{Var}(\mS^{(l)}_{22})}
{(\E\mS^{(l)}_{22})^2},
\\
V^{(l)}_{\times} &:= \frac{\mathrm{Cov}(\mS^{(l)}_{11},
\mS^{(l)}_{22})}{\E\mS^{(l)}_{11}\,\E\mS^{(l)}_{22}},
&
V^{(l)}_{12} &:= \frac{\E[(\mS^{(l)}_{12})^2]}
{\E\mS^{(l)}_{11}\,\E\mS^{(l)}_{22}}.
\end{align}
These are normalized fourth moments of
$(h^{(l)}_i, h^{(l)\prime}_i)$.

\begin{proposition}[Nonzero bias, first order]%
\label{prop:cr_bias}
For Gaussian biases drawn as in \eqref{eq:init}, to first
order in $1/p_{\min}$,
\begin{align}\label{eq:cr_bias}
\delta \;=\; \sum_{l=1}^{L-1}\frac{c_l}{p_l},
\qquad
c_l \;=\; \tfrac58\,(3\omega_l + 1)(\omega_l - 1)
\;\in\; \big[-\tfrac56,\, 0\big].
\end{align}
\end{proposition}

\begin{proof}
By \eqref{eq:cr_S_layer}, the three entries of $\mS$ are
\begin{align}
S_{11} = 2\sigma_{b,L}^2
+ \frac{2\sigma_L^2}{p_{L-1}}\mS^{(L-1)}_{11},
\qquad
S_{22} = \frac{2\sigma_L^2}{p_{L-1}}\mS^{(L-1)}_{22},
\qquad
S_{12} = \frac{2\sigma_L^2}{p_{L-1}}\mS^{(L-1)}_{12}.
\end{align}
Let
\begin{align}
\epsilon_1 := \frac{\mS^{(L-1)}_{11}}{\E\mS^{(L-1)}_{11}} - 1,
\qquad
\epsilon_2 := \frac{\mS^{(L-1)}_{22}}{\E\mS^{(L-1)}_{22}} - 1,
\qquad
\epsilon_{12} := \frac{\mS^{(L-1)}_{12}}
{(\E\mS^{(L-1)}_{11}\,\E\mS^{(L-1)}_{22})^{1/2}}.
\end{align}
All three are of order $p_{\min}^{-1/2}$, because,
conditioning on layers $1, \ldots, L-2$, every entry of
$\mS^{(L-1)}$ is a sum of $p_{L-1}$ independent terms.
By $\E[h_j^2] = \frac12 q^{(L-1)}$ from the proof of
Lemma~\ref{lem:cr_mean},
$\E\mS^{(L-1)}_{11} = \sum_{j=1}^{p_{L-1}}\E[h_j^2]
= \frac12 p_{L-1} q^{(L-1)}$, so
$\frac{2\sigma_L^2}{p_{L-1}}\E\mS^{(L-1)}_{11}
= \sigma_L^2 q^{(L-1)}$. Substituting $\E S_{11} = 2q^{(L)}$
and \eqref{eq:cr_chi} gives
\begin{align}
\frac{\frac{2\sigma_L^2}{p_{L-1}}\E\mS^{(L-1)}_{11}}
{\E S_{11}}
= \frac{\sigma_L^2 q^{(L-1)}}{2q^{(L)}} = \chi_L,
\end{align}
that is, $\chi_L$ is the share of $\E S_{11}$
contributed by the hidden units. Substituting
$\mS^{(L-1)}_{11} = \E\mS^{(L-1)}_{11}(1 + \epsilon_1)$ and
$\E S_{11} = 2\sigma_{b,L}^2
+ \frac{2\sigma_L^2}{p_{L-1}}\E\mS^{(L-1)}_{11}$,
\begin{align}
S_{11}
= \E S_{11}
+ \frac{2\sigma_L^2}{p_{L-1}}\E\mS^{(L-1)}_{11}\,\epsilon_1
= \E S_{11}(1 + \chi_L\epsilon_1).
\end{align}
In $S_{22}$, the factor $2\sigma_L^2/p_{L-1}$ appears in
both $S_{22}$ and $\E S_{22}$ and cancels, so
$S_{22}/\E S_{22} = \mS^{(L-1)}_{22}/\E\mS^{(L-1)}_{22}
= 1 + \epsilon_2$. For $S_{12}$, substituting the three
expressions above,
\begin{align}
\frac{S_{12}^2}{S_{11}S_{22}}
&= \frac{\big(\frac{2\sigma_L^2}{p_{L-1}}\big)^2
(\mS^{(L-1)}_{12})^2}
{\E S_{11}(1 + \chi_L\epsilon_1)\,
\frac{2\sigma_L^2}{p_{L-1}}\E\mS^{(L-1)}_{22}(1 + \epsilon_2)}
\\
&= \frac{\frac{2\sigma_L^2}{p_{L-1}}\E\mS^{(L-1)}_{11}}
{\E S_{11}}\,
\frac{\epsilon_{12}^2}{(1 + \chi_L\epsilon_1)(1 + \epsilon_2)}
= \chi_L\epsilon_{12}^2\big(1 + O(p_{\min}^{-1/2})\big).
\end{align}
By Lemma~\ref{lem:cr_mean}, $\E S_{12} = 0$, so
$r(\E\mS) = (\E S_{22}/\E S_{11})^{1/2}$, and
\eqref{eq:cr_r} gives $r(\mS) = (S_{22}/S_{11})^{1/2}
(1 - S_{12}^2/(S_{11}S_{22}))^{1/2}$. Dividing the
two and substituting the results above,
\begin{align}
\frac{r(\mS)}{r(\E\mS)}
\;=\; (1 + \epsilon_2)^{1/2}\,(1 + \chi_L\epsilon_1)^{-1/2}\,
\big(1 - \chi_L\epsilon_{12}^2(1 + O(p_{\min}^{-1/2}))\big)^{1/2}.
\end{align}
To second order, the three factors are
$1 + \frac12\epsilon_2 - \frac18\epsilon_2^2$,
$1 - \frac{\chi_L}{2}\epsilon_1
+ \frac{3\chi_L^2}{8}\epsilon_1^2$, and
$1 - \frac{\chi_L}{2}\epsilon_{12}^2$, each with error
$O(p_{\min}^{-3/2})$. Multiplying them and keeping the
second-order terms,
\begin{align}
\frac{r(\mS)}{r(\E\mS)}
= 1 + \frac12\epsilon_2 - \frac{\chi_L}{2}\epsilon_1
- \frac18\epsilon_2^2 + \frac{3\chi_L^2}{8}\epsilon_1^2
- \frac{\chi_L}{4}\epsilon_1\epsilon_2 - \frac{\chi_L}{2}\epsilon_{12}^2
+ O(p_{\min}^{-3/2}).
\end{align}
By the definitions of $\epsilon_1, \epsilon_2,
\epsilon_{12}$, we have $\E\epsilon_1 = \E\epsilon_2 = 0$,
$\E\epsilon_1^2 = V^{(L-1)}_{11}$,
$\E\epsilon_2^2 = V^{(L-1)}_{22}$,
$\E[\epsilon_1\epsilon_2] = V^{(L-1)}_{\times}$, and
$\E\epsilon_{12}^2 = V^{(L-1)}_{12}$. Taking the
expectation of the expansion above and using
$\delta = \E[r(\mS)]/r(\E\mS) - 1$ from
\eqref{eq:cr_delta}, we obtain
\begin{align}\label{eq:cr_delta_moments}
\delta \;=\; \frac{3\chi_L^2}{8}V^{(L-1)}_{11}
- \frac18 V^{(L-1)}_{22}
- \frac{\chi_L}{4} V^{(L-1)}_{\times} - \frac{\chi_L}{2} V^{(L-1)}_{12}.
\end{align}

The quantities $V^{(l)}$ satisfy a recursion across
layers. Conditioning on layers $1, \ldots, l-1$, by
\eqref{eq:cr_layer_step}, the pre-activation pair
$(y^{(l)}_i, y^{(l)\prime}_i)$ of unit $i$ of unit set $l$
is a centered Gaussian vector whose two coordinates are
correlated only at relative order $p_{\min}^{-1/2}$, and
this changes the moments below by $O(p_{\min}^{-2})$. The
contributions of this unit to $\mS^{(l)}_{11}$,
$\mS^{(l)}_{22}$, and $\mS^{(l)}_{12}$ are
$(h^{(l)}_i)^2 = ((y^{(l)}_i)^+)^2$,
$(h^{(l)\prime}_i)^2 = (y^{(l)\prime}_i)^2
\mathbf{1}\{y^{(l)}_i > 0\}$, and
$h^{(l)}_i h^{(l)\prime}_i = (y^{(l)}_i)^+ y^{(l)\prime}_i$.
We normalize the first two by their conditional means
$\frac12\E(y^{(l)}_i)^2$ and $\frac12\E(y^{(l)\prime}_i)^2$,
and the third by the geometric mean of these two means.
The half-normal moment
$\E[((y^{(l)}_i)^+)^4] = \frac32(\E(y^{(l)}_i)^2)^2$ then
gives relative variance $5$ for each of the first two,
relative covariance $1$ between them, and relative second
moment $2$ for the third. Summing over the $p_l$
independent units adds these constants divided by $p_l$.
The variance of the conditional means adds the values
from the previous unit set. Because the bias enters only
the first coordinate, the previous value is multiplied by
$\chi_l^2$ when it passes to $V^{(l)}_{11}$, by $\chi_l$
when it passes to $V^{(l)}_{\times}$ and $V^{(l)}_{12}$,
and by $1$ when it passes to $V^{(l)}_{22}$. Starting from
zero at $l = 0$, where the circle is deterministic,
\begin{align}\label{eq:cr_four_moment}
\begin{aligned}
V_{11}^{(l)} &= \frac{5}{p_l} + \chi_l^2 V_{11}^{(l-1)},
&\qquad
V_{22}^{(l)} &= \frac{5}{p_l} + V_{22}^{(l-1)},
\\
V^{(l)}_{\times} &= \frac{1}{p_l} + \chi_l V^{(l-1)}_{\times},
&\qquad
V_{12}^{(l)} &= \frac{2}{p_l} + \chi_l V_{12}^{(l-1)},
\end{aligned}
\end{align}
to first order in $1/p_{\min}$. At $l = 1$, $\chi_1$
multiplies $V^{(0)} = 0$, so its value does not enter.
Substituting the solution into
\eqref{eq:cr_delta_moments}, unit set $l$ contributes
$c_l/p_l$ with $c_l = \frac{15}{8}\omega_l^2
- \frac54\omega_l - \frac58
= \frac58(3\omega_l + 1)(\omega_l - 1)$. On $[0, 1]$, this
quadratic equals $0$ at $\omega_l = 1$, equals
$-\frac58$ at $\omega_l = 0$, and attains its minimum
$-\frac56$ at $\omega_l = \frac13$.
\end{proof}

With zero bias, the part of the random fluctuation that
increases crossings and the part that decreases them
cancel exactly. A bias adds to each small ellipse a
shift that does not scale with the unit sets below, and
the output bias adds the fixed term
$2\sigma_{b,L}^2\,\mathrm{diag}(1, 0)$ to $\mS$. Both
reduce the part of the fluctuation that increases
crossings, so the increase is smaller than the decrease,
and the net result is fewer crossings.

The coefficient $c_l$ is zero exactly when
$\omega_l = 1$, that is, when layers $l+1, \ldots, L$
have no bias. To first order, finite width only lowers
the crossing density, and the relative decrease is at
most $\frac56\sum_l 1/p_l$. For example, take $L = 8$,
$p_0 = 50$, $p_l \equiv 128$, $R = 1$, and
$\sigma_l^2 = 2$, $\sigma_{b,l}^2 = 0.5$ in every layer,
including the output layer. Then
$\omega_l = q^{(l)}/q^{(L)}$, $\sum_l c_l = -4.64$, and
$\delta \approx -4.64/128 = -3.6\%$.

Figure~\ref{fig:main_crossing}(c) compares these
results with Monte Carlo estimates for $p_0 = 50$,
$\sigma_l^2 = 2$, $R = 1$ and all hidden widths equal
to $p$, at $L = 4$ (dashed, open markers) and $L = 8$
(solid, filled markers). Without biases (black), the
estimates from up to $5\times 10^8$ networks per point
follow the exact value \eqref{eq:cr_zero}, which
decays exponentially in $p$. With
$\sigma_{b,l}^2 = 0.5$ in every layer (green), the
estimates from $8\times 10^4$ to $1.2\times 10^6$
networks per point follow the first-order value
$\sum_l c_l/p$ and decay as $1/p$, with corrections of
order $1/p^2$ visible at $p \le 16$ for $L = 8$. In
every case $\delta \le 0$, and at fixed width
$|\delta|$ grows roughly linearly in the number
$L - 1$ of hidden unit sets. The shaded band marks
$|\delta| < 1\%$.

\subsection{A single network}\label{app:cr_single}

Replacing $\BdComp_L$ in $\rho_L$ by the generator energy
$Z_L$ of one network gives the estimate $\hat\rho_L$
computed from that network. The ratio of the two is
$\sqrt{Z_L/\BdComp_L}$, so the fluctuation of
$\hat\rho_L$ is determined by the relative variance of
$Z_L$, which is computed in Appendix~\ref{app:variance}.
The definitions and details follow.

Let $\gamma(s)$ lie in the cell $\Cell$ of
Section~\ref{sec:result}, and let $Z_L$ be the
generator energy \eqref{eq:ZL_def}, that is, the
generator energy of one network at the input
$\gamma(s)$, so $\BdComp_L = \E[Z_L]$. Let
\begin{align}\label{eq:cr_rho_hat}
\hat\rho_L \;:=\; \kappa(p_0)\sqrt{\frac{Z_L}{q^{(L)}}}
\end{align}
be the estimate computed from the generators of that
network. By Corollary~\ref{cor:var_concentration}, if
all widths of unit sets $1, \ldots, L-1$ equal $p$ and
$p_0$ is fixed, then as $L/p \to 0$,
$\hat\rho_L/\rho_L = \sqrt{Z_L/\BdComp_L} \to 1$ in
probability. In this regime, the
numerator of $\rho_L$ equals the generator energy of the
given network with high probability, and the denominator
$q^{(L)}$ is deterministic. The difference between
$\rho_L$ and the crossing density over the population of
networks is the $\delta$ of
\S\ref{app:cr_error}.

The relative variance of $S_{22}$ grows with depth in
the same way as the generator energy. Conditioning on
layers $1, \ldots, l-1$, the contribution of unit $i$ of
unit set $l$ to $\mS^{(l)}_{22}$ is
$(h^{(l)\prime}_i)^2 =
(y^{(l)\prime}_i)^2\mathbf{1}\{y^{(l)}_i > 0\}$, where
$y^{(l)\prime}_i = \langle \boldsymbol\theta,
\vh^{(l-1)\prime} \rangle$ and $\boldsymbol\theta =
\mW^{(l)\top}_{i,:}$. Taking
$\varphi = \langle \boldsymbol\theta,
\vh^{(l-1)\prime} \rangle^2$ and $\varphi = \langle
\boldsymbol\theta, \vh^{(l-1)\prime} \rangle^4$ in
Lemma~\ref{lem:cr_signflip} shows that, for any
correlation between $y^{(l)}_i$ and $y^{(l)\prime}_i$,
the first and second moments of this contribution are
$\frac12\E(y^{(l)\prime}_i)^2$ and
$\frac32(\E(y^{(l)\prime}_i)^2)^2$. Hence
\begin{align}\label{eq:cr_v22_exact}
1 + V_{22}^{(L-1)} \;=\; \prod_{l=1}^{L-1}
\Big(1 + \frac{5}{p_l}\Big)
\end{align}
holds exactly. The factor $(p_l^2 + 5p_l)/4$ behind each
factor is the multiple by which the moment recursion of
Appendix~\ref{app:variance} acts along its direction
$P = Q$, and $1 + 5/p$ is the per-layer growth factor in
Corollary~\ref{cor:var_concentration}. In both cases, the
constant $5$ is the value of
$\mathrm{Var}((h^{(l)}_i)^2)/(\E(h^{(l)}_i)^2)^2$ when
$y^{(l)}_i$ is a centered Gaussian.

\begin{figure}[t]
\centering
\includegraphics[width=\linewidth]{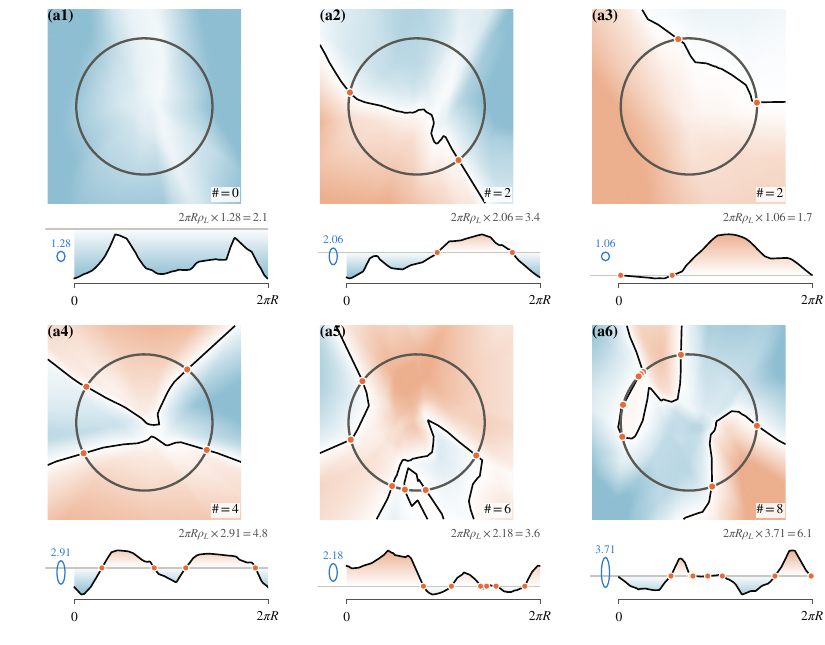}
\caption{Six networks with $p_0 = 2$, $L = 4$, hidden widths
$16$, $\sigma_w^2 = 2$ and $\sigma_b^2 = 0.5$, on a
circle $\gamma$ of radius $R = 2$. Panel (a4) is the
network of Figure~\ref{fig:main_crossing}(a). The
other panels are the first networks with $0$, $2$,
$2$, $6$ and $8$ crossings in a scan of $2000$ random
seeds.
Top: the regions $g > 0$ (peach) and $g < 0$ (blue),
white at $g = 0$, with the colour saturated at the
maximum of $|g|$ on $\gamma$. The boundary
$\{g = 0\}$ (black) cuts the circle (grey) at the
crossings (orange), and $\#$ is their number. Inside a
linear cell $g$ is affine, so the white band along the
boundary is narrow where $g$ changes fast.
Bottom: $g(\gamma(s))$ along the circle, starting at
$(R, 0)$ and running counterclockwise, shaded in the
same way. The blue glyph is the ellipse of the second
moments of $(g, \partial_s g)$ along this circle, drawn
at a common scale, and the number beside it is its
height $x$. The line above the strip is the prediction
$2\pi R\rho_L\, x$ of the number of crossings.}
\label{fig:app_inst_a}
\end{figure}

Figure~\ref{fig:app_inst_a} shows six networks of the
configuration of Figure~\ref{fig:main_crossing}(a). For
one network and one circle, let $\mathbf C$ be the mean
of $(g, \partial_s g)^{\top}(g, \partial_s g)$ over the
circle, and let
$x := r(\mathbf C)/r(\E_{\mathcal F}[\mS])$. This is
the height of the ellipse of $\mathbf C$ in the units
of Figure~\ref{fig:app_inst_b}, and
$2\pi R\rho_L\, x$ is the number of crossings that
Rice's formula gives for a path with these second
moments. The prediction increases with the observed
count, which ranges from $0$ to $8$, and the two differ
by at most about two crossings, because one circle is a
short sample of the path.

\subsection{Crossing density and boundary volume}%
\label{app:cr_volume}

This subsection converts the crossing density into the
size of the decision boundary itself. Let
$\sigma_{b,L} > 0$. With $\rho_L$ in place of
$\rho_{\mathrm{exact}}$, the expected volume of the
decision boundary on the sphere $S_R$, as a fraction of
the area of the sphere, is
\begin{align}\label{eq:cr_volume_rhoL}
\pi\,\frac{\Sph{p_0-2}}{\Sph{p_0-1}}\,\kappa(p_0)
\sqrt{\frac{\BdComp_L}{q^{(L)}}},
\end{align}
with relative error $\delta$. Thus the quantity
$\BdComp_L/q^{(L)}$ in \eqref{eq:rhoL_thm} determines how large
the decision boundary on the sphere is. The derivation
integrates the number of crossings over all great
circles. Every great circle has the same expected
crossing density, so the integral contributes a
constant that depends on $p_0$.

\begin{proposition}[Boundary volume]\label{prop:cr_volume}
Let $\sigma_{b,L} > 0$, let $\mathcal{H}^{p_0-1}$ and
$\mathcal{H}^{p_0-2}$ denote the $(p_0-1)$-dimensional
and $(p_0-2)$-dimensional Hausdorff measures, and let
$\Sph{p_0-1}$ and $\Sph{p_0-2}$ be the areas of the unit
spheres in $\R^{p_0}$ and $\R^{p_0-1}$. Then
\begin{align}\label{eq:cr_volume}
\frac{\E\big[\mathcal{H}^{p_0-2}(\{g = 0\} \cap S_R)\big]}
{\mathcal{H}^{p_0-1}(S_R)}
\;=\; \pi\,\frac{\Sph{p_0-2}}{\Sph{p_0-1}}\,
\rho_{\mathrm{exact}} .
\end{align}
For $p_0 = 2$ the constant equals $1$.
\end{proposition}

\begin{proof}
Given $\mathcal{F}$, there are finitely many linear
regions, and $g$ is affine on each region. An affine
function vanishes on an open set only if it is
identically zero. On each region, the constant term of
$g$ equals $\Delta_0$ plus a term independent of it, and
$\Delta_0$ has a density, so with probability one $g$ is
not identically zero on any region. Since $g$ is
piecewise affine with finitely many pieces,
$M := \{g = 0\} \cap S_R$ is a finite union of
$(p_0-2)$-dimensional spherical patches, and almost every
great circle meets it transversally, with the
intersection points being the crossings. Let $\mu$ be the
rotation-invariant probability measure on the set of
great circles, and let $\Lambda$ denote a great circle.
The spherical Crofton formula on $S_R$
\citep{Santalo1976}, with its constant fixed by a great
$(p_0-2)$-dimensional sphere (which almost every great
circle meets twice), reads
\begin{align}
\int \#(M \cap \Lambda)\, d\mu(\Lambda)
\;=\; \frac{2\,\mathcal{H}^{p_0-2}(M)}
{R^{p_0-2}\,\Sph{p_0-2}} .
\end{align}
Each great circle has length $2\pi R$, and by
Proposition~\ref{prop:cr_exact} its expected number of
crossings is $2\pi R\, \rho_{\mathrm{exact}}$. Taking
the expectation and exchanging it with the integral over
$\mu$, which is permitted because the integrand is
nonnegative, gives $\E\mathcal{H}^{p_0-2}(M) = \pi
R^{p_0-1}\Sph{p_0-2}\,\rho_{\mathrm{exact}}$, and
$\mathcal{H}^{p_0-1}(S_R) = R^{p_0-1}\Sph{p_0-1}$.
\end{proof}

The assumption $\sigma_{b,L} > 0$ is needed. When all
biases are zero, with positive probability every unit of
unit set $L-1$ is inactive on some open subset of the
sphere. Then $g$ is zero there,
$\mathcal{H}^{p_0-2}(\{g = 0\} \cap S_R)$ is infinite with
positive probability, and the left side of
\eqref{eq:cr_volume} is infinite, while by
Proposition~\ref{prop:cr_zero}, $\rho_{\mathrm{exact}}$
is finite.

\newpage

\end{document}